\documentclass[times, review, 10pt]{elsarticle}

\usepackage{amssymb}
\usepackage{amsmath}
\newcommand{\tabincell}[2]{\begin{tabular}{@{}#1@{}}#2\end{tabular}}
\usepackage{multirow}
\usepackage{multicol}
\usepackage{booktabs}
\usepackage{url}
\usepackage{arydshln}
\usepackage{xcolor}
\usepackage{footnote} % used by the Supplementary Material

\newif\ifcleanversion
\cleanversiontrue   % set to \cleanversiontrue to print the clean (black) version
\definecolor{color1}{rgb}{0.8,0.1,0.9}  % Reviewer 1
\definecolor{color2}{rgb}{0.9,0.4,0.1}  % Reviewer 2
\definecolor{color3}{rgb}{0.1,0.6,0.15} % Reviewer 3
\definecolor{color4}{rgb}{0.0,0.45,0.9} % Editors
\ifcleanversion
  \newcommand{\rA}[1]{#1}\newcommand{\rB}[1]{#1}\newcommand{\rC}[1]{#1}\newcommand{\rE}[1]{#1}
\else
  \newcommand{\rA}[1]{{\color{color1}#1}}
  \newcommand{\rB}[1]{{\color{color2}#1}}
  \newcommand{\rC}[1]{{\color{color3}#1}}
  \newcommand{\rE}[1]{{\color{color4}#1}}
\fi

\newcommand{\etal}{\textit{et al.}}
\makeatletter\g@addto@macro\elsauthors{\footnotesize}\makeatother % author names in 8 pt (journal format)

\journal{Pattern Recognition}

\begin{document}

\begin{frontmatter}

\title{Benchmarking the Transferability of Vision Foundation Models to Medical Image Classification}

\author[1]{Fuping Wu\fnref{label2}}
% \ead{f.wu1@imperial.ac.uk}
\author[1]{Xi Jia\corref{cor1}}
\author[1]{Rima  Mustafa}
\author[3]{Mateusz C Florkow}
\author[5]{Tobias H Dovmark}
\author[1]{Jiahua  Li\corref{cor1}}
\author[1]{David  Preiss}
\author[6,7]{Katherine R  Bull}
\author[1]{Jemma C Hopewell}
\author[4]{Joanna MM Howson}
\author[1,2]{Thomas E. Nichols}
\author[1]{Bart\l omiej W.  Papie\.z\corref{cor1}}
\fntext[label2]{This author is now at Imperial College London}
\cortext[cor1]{Corresponding author: Bart\l omiej W.  Papie\.z (Email: bartlomiej.papiez@bdi.ox.ac.uk), Xi Jia (Email: xi.jia@psych.ox.ac.uk), Jiahua Li (Email: Jiahua.Li@ndph.ox.ac.uk)}

\affiliation[1]{organization={Big Data Institute, Li Ka Shing Centre for Health Information and Discovery, Nuffield Department of Population Health, University of Oxford},
            addressline={Old Road Campus}, city={Oxford}, postcode={OX3 7LF}, country={UK}}
\affiliation[2]{organization={Centre for Integrative Neuroimaging, FMRIB, Nuffield Department of Clinical Neurosciences, University of Oxford},
            addressline={Old Road Campus}, city={Oxford}, postcode={OX3 7LF}, country={UK}}
\affiliation[3]{organization={Novo Nordisk R$\&$D Digital Hub London, Novo Nordisk},
            addressline={Pancras Road}, city={London}, postcode={N1C 4AG}, country={UK}}
\affiliation[4]{organization={Novo Nordisk Research Centre Oxford},
            addressline={Roosevelt, Dr}, city={Oxford}, postcode={OX3 7FZ}, country={UK}}
\affiliation[5]{organization={Computational Real-World Evidence, Novo Nordisk},
            addressline={Kay Fiskers PI}, city={Copenhagen}, postcode={2300}, country={Denmark}}
\affiliation[6]{organization={Nuffield Department of Medicine, University of Oxford},
            addressline={Old Road Campus}, city={Oxford}, postcode={OX3 7BN}, country={UK}}
\affiliation[7]{organization={Oxford Kidney Unit, Churchill Hospital},
            addressline={Old Road Campus}, city={Oxford}, postcode={OX3 7LE}, country={UK}}

\begin{abstract}
Vision foundation models (VFMs) pre-trained on large-scale natural image datasets have shown remarkable transferability across visual domains, yet their systematic evaluation for medical imaging remains limited.
In this work, we benchmark 16 non-medical VFMs, both convolutional and transformer-based, on 20 medical image classification datasets from the MedMNIST and MedIMeta collections and on retinal fundus images from the UK Biobank (UKBB).
We assess their performance under three learning paradigms, supervised fine-tuning, semi-supervised learning, and multi-task learning, to examine how pre-training objectives, model families, and data scales affect transfer efficiency.
\rB{Under linear probing, vision transformers (ViTs) outperform convolutional networks (CNNs) on all 20 datasets ($+4.1$ accuracy and $+6.7$ Cohen's Kappa points for the family means). Fine-tuning the encoder narrows the architecture gap to about one point, and its benefit over linear probing grows with the size of the target dataset. Pseudo-labeling raises the accuracy of fine-tuned models in about three quarters of the label-limited settings but their balanced accuracy in fewer than half, as it favors the frequent classes. On UKBB, DINOv2 adapted with LoRA matches full fine-tuning, whereas multi-task models are less accurate than independently trained models for sex and age.}
We further analyze the effects of input resolution, resizing strategies, and learning-rate schedules\rB{, and derive scenario-specific recommendations for small-sample, limited-label, multi-task, and class-imbalanced settings}.
All code and evaluation pipelines are publicly available at \url{https://github.com/FupingWu90/FMMIC}.
\end{abstract}


\end{frontmatter}

%% main text
\section{Introduction}

Foundation models (FMs), pre-trained on large-scale, diverse datasets, have driven major advances in computer vision \citep{awais2023foundational}.

For medical image classification (MIC), \rC{the gains of vision foundation models (VFMs) over ImageNet pre-training have been promising but inconsistent} \citep{huix2024natural}.
While medical-domain FMs such as BiomedGPT \citep{zhang2024generalist}, BiomedCLIP \citep{zhang2023biomedclip}, and MedSAM \citep{MedSAM} have progressed through large-scale medical pre-training, \rC{it is unclear whether they transfer better than non-medical VFMs adapted with the same protocol: in our pipeline, the image encoders of BiomedCLIP and MedSAM did not exceed the best non-medical VFM of a dataset on more than four of 20 datasets (Section~XV of the Supplementary Material, SM; Section~\ref{sec:disc_medical}).}
However, comprehensive comparisons between non-medical VFMs across learning paradigms remain limited; most prior studies covered few models or datasets \citep{woerner2024navigating}.

\begin{figure}[!t]
\begin{center}
  \includegraphics[width=0.92\textwidth]{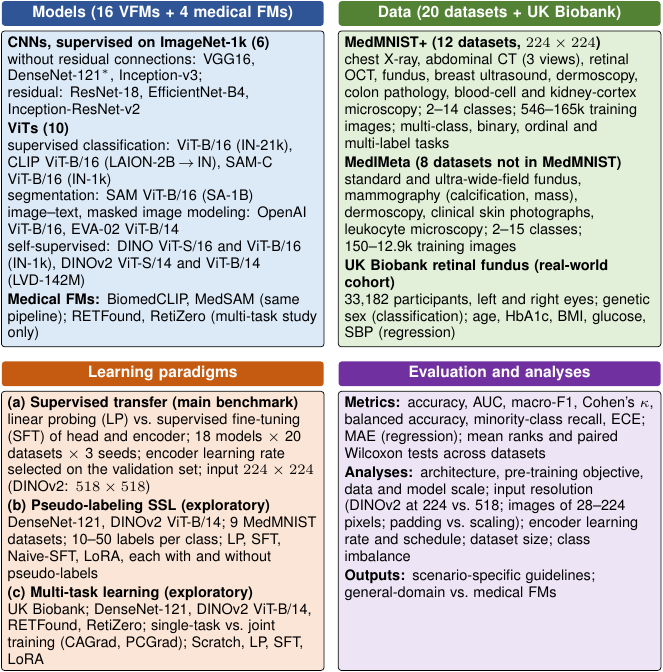}
  \caption{\rB{Benchmark map: the 16 non-medical VFMs grouped by architecture and pre-training objective, the two medical FMs evaluated with the same pipeline and the two retinal FMs used only in the multi-task study; the 20 datasets and the UK Biobank cohort; the three learning paradigms (a)--(c) with the adaptation strategies compared in each; and the metrics and analyses. IN: ImageNet; LAION-2B, SA-1B and LVD-142M are the pre-training datasets of CLIP ViT-B/16, SAM ViT-B/16 and DINOv2; ECE: expected calibration error; $^{\ast}$DenseNet-121 uses concatenative (dense) connections instead of residual additions. The supervised benchmark (a) is the core of the study; (b) and (c) are exploratory extensions (Section~\ref{sec:pipeline}).}}
  \label{fig:map}
  \end{center}
\end{figure}

In this work, we systematically benchmark the transferability of 16 non-medical VFMs, six convolutional neural networks (CNNs) and ten vision transformers (ViTs) pre-trained for classification or feature extraction, under supervised fine-tuning (SFT), semi-supervised learning (SSL) and multi-task learning (MTL), on 20 datasets from the MedMNIST \citep{yang2023medmnist} and MedIMeta \citep{woerner2024comprehensive} collections and on retinal fundus images from the UK Biobank (UKBB)\rB{; Fig.~\ref{fig:map} maps the scope of the study}.

\rB{The main findings are as follows.
(1)~Under linear probing, ViT-based VFMs outperform CNNs on every one of the 20 datasets ($+4.1$ accuracy and $+6.7$ Kappa points for the family means).
(2)~Among ViTs, the pre-training objective matters for frozen features mainly through the segmentation-pre-trained SAM encoder, which transfers poorly even at its native $1024\times1024$ input; at matched architecture and data, self-supervised DINO features exceed supervised features by only $0.7$ accuracy and $2.1$ Kappa points (not significant after adjustment for multiple comparisons), and supervised pre-training on ImageNet-21k gives the same accuracy as DINO.
(3)~Fine-tuning the encoder narrows the architecture gap to about one accuracy point; its gain over linear probing grows with the target dataset size and is absent for DINOv2 below 2,000 training images.
(4)~The larger DINOv2 model (ViT-B/14 versus ViT-S/14) was significantly more accurate only under linear probing ($+2.1$ points), and DINOv2, which was pre-trained on a much larger dataset than DINO, was more accurate than DINO at the same input resolution only after fine-tuning ($+1.2$ points).
(5)~With an encoder learning rate tuned per model, our mean fine-tuning accuracies over the 12 MedMNIST datasets exceed those of the most closely related published benchmark (Section~\ref{sec:related_vfm}) for all eight models evaluated in both studies, and the ViTs are slightly ahead of the CNNs, whereas that benchmark concluded that CNNs outperform ViTs under fine-tuning.
(6)~With pseudo-labeling, fine-tuned DenseNet-121 and DINOv2 are more accurate than with labeled data alone in 32 and 34 of 45 label-limited settings but have a higher balanced accuracy in 21 and 20, as pseudo-labeling favors the frequent classes; on UKBB, LoRA matches SFT for DINOv2 ViT-B/14, and multi-task models are less accurate than independently trained models for sex and age.}

Our contributions are (i) a benchmark of 16 non-medical VFMs on 20 datasets spanning ten modalities, with three seeds per experiment, extended to a real-world retinal cohort; (ii) \rB{a systematic analysis of the factors behind transfer performance (architecture, pre-training objective and scale, learning rate, input resolution, resizing, dataset size, class imbalance and calibration)}; and (iii) a comparison of linear probing, full fine-tuning and parameter-efficient fine-tuning across SFT, SSL and MTL, \rB{from which we derive scenario-specific guidelines}.

\section{Related Works}\label{sec:related}

\subsection{\rB{Benchmarks of non-medical VFMs for MIC}}\label{sec:related_vfm}
VFMs offer powerful representations transferable from natural images to MIC, but most studies of this transfer were constrained in \textbf{scope, diversity, or experimental design}.
Wang \etal\ \cite{wang2023real} introduced a dataset with five classification tasks but compared only three models under few-shot and SFT settings.
Woerner and Baumgartner \cite{woerner2024navigating} benchmarked few- and zero-shot MIC with linear probing against fine-tuned ResNets \cite{he2016deep}.
Baharoon \etal\ \cite{baharoon2023towards} compared DINOv2 with nine other models on four MIC tasks under SFT and \rC{linear} probing.
\rB{Huix \etal\ \cite{huix2024natural} evaluated five FMs on four datasets and found that only DINOv2 consistently beat ImageNet pre-training.
Hosseinzadeh Taher \etal\ \cite{taher2025benchmarking} benchmarked ImageNet-pre-trained CNNs and ViTs on medical classification and segmentation and reported that ConvNets are more annotation-efficient than ViTs under fine-tuning, but did not cover self-supervised VFMs such as DINOv2, nor semi-supervised or multi-task adaptation.
Liu \etal\ \cite{liu2025dinov3medical} benchmarked frozen DINOv3 features on medical tasks and observed that performance did not increase consistently with model size or input resolution.}
The most relevant work is that of Doerrich \etal\ \cite{doerrich2024rethinking}, who fine-tuned VFMs on MedMNIST+, the higher-resolution version of MedMNIST, with a fixed learning-rate schedule; with a \rC{tuned} encoder learning rate, we obtained better SFT results for all eight common models and a different conclusion about CNNs versus ViTs (Section~XI of the SM).

\subsection{\rB{Benchmarks of medical and ophthalmic FMs}}
\rB{A parallel line of work benchmarks FMs trained on medical data, mostly in ophthalmology. RetBench \cite{zou2026retbench} compared RETFound, VisionFM, RetiZero and DINORET on ophthalmic and systemic prediction from fundus photographs and found the strongest models similar on most tasks, with RetiZero generalizing best to external cohorts; FusionFM \cite{zou2025fusionfm} extended this suite with gating- and router-based fusion of several ophthalmic FMs and reported modest, consistent gains. Zhou \etal\ \cite{zhou2025generalist} compared generalist DINOv2 and DINOv3 models with the specialist RETFound-MAE and RETFound-DINOv2 for ocular disease detection and oculomics: RETFound-DINOv2, which continues DINOv2 pre-training on retinal images, was the most accurate model on average.
Our study is complementary: it asks how far natural-image pre-training alone transfers to MIC across ten modalities and 20 datasets, compares adaptation strategies under three learning paradigms, and analyzes practical factors (learning rate, input resolution, dataset size) that these benchmarks do not address; RETFound and RetiZero serve as in-domain references in our multi-task study (Section~\ref{exp:mtl}).}

\subsection{VFMs in semi-supervised classification}
Semi-supervised learning (SSL) leverages unlabeled medical images \citep{wu2022minimizing}, but its synergy with VFMs remains underexplored and existing studies focus on natural images.
Wang \etal\ \cite{wang2022usb} proposed a unified SSL benchmark with a pre-trained ViT but evaluated a single medical dataset (TissueMNIST).
Zhang \etal\ \cite{zhang2025revisiting} evaluated two ViT-based VFMs with parameter-efficient fine-tuning (PEFT) across six datasets, one of them medical\rB{, and observed that PEFT with labeled data alone often matches classical SSL methods, which motivates the simple self-training baseline used here}.
We compare representative CNN- and ViT-based VFMs on nine medical datasets under linear probing, SFT and PEFT.

\subsection{VFMs for MTL}
MTL learns several prediction objectives with shared representations, improving data efficiency and generalization; in medical imaging it has leveraged related diagnostic or physiological tasks \citep{wu2024mt}, mostly for dense prediction.
The transferability of VFMs under multi-task fine-tuning, particularly for joint regression and classification, remains largely unexamined; we assess it together with the effect of multi-task optimization algorithms.

\section{Evaluation Pipeline}\label{sec:pipeline}

Our evaluation framework covers three learning paradigms, SFT, SSL and MTL, which target full supervision, limited-label learning and joint prediction across related tasks, respectively; Fig.~\ref{fig:map} summarizes the models, datasets, paradigms and analyses\rE{, and Fig.~1 of the SM illustrates the workflow of each paradigm}.
\rB{The supervised benchmark (16 models, 20 datasets) is the core of the study. The SSL and MTL experiments are exploratory extensions on the best CNN and ViT of the supervised benchmark on MedMNIST, a subset of datasets and one representative algorithm per paradigm, because a full factorial design would multiply the cost of the supervised benchmark by more than an order of magnitude; their conclusions are scoped accordingly (Sections~\ref{sec:method_ssl} and~\ref{sec:method_mtl}).}

\subsection{Transfer via SFT}\label{sec:sft}

\subsubsection{Pre-trained Model Selection for SFT}\label{method:SFT:model}
We selected 16 representative backbones covering CNN and ViT architectures pre-trained for classification\rB{, segmentation} or feature extraction (Fig.~\ref{fig:map}).
The six CNNs comprise three without \rB{residual} connections, VGG16 \citep{simonyan2014very}, DenseNet-121 \citep{huang2017densely} and Inception-v3 \citep{szegedy2016rethinking} \rB{(DenseNet-121 uses concatenative dense connections instead)}, and three with \rB{residual} connections, EfficientNet-B4 \citep{tan2019efficientnet}, ResNet-18 \citep{he2016deep} and \rC{Inception-ResNet-v2} \citep{szegedy2017inception}, all trained for ImageNet-1k classification.
The ten ViTs form \rB{three} groups.
(1) Classification-oriented pre-training: ViT-B/16 \citep{steiner2021train}, trained on ImageNet-21k and fine-tuned on ImageNet-1k with augmentation and regularization; CLIP ViT-B/16, pre-trained on LAION-2B image–text pairs with OpenCLIP and fine-tuned on ImageNet-12k and -1k; SAM-C ViT-B/16 \citep{chen2021vision}, trained on ImageNet-1k with sharpness-aware minimization (all three from the timm library).
\rB{(2) Segmentation pre-training:} SAM ViT-B/16, the Segment Anything encoder pre-trained on SA-1B\footnote{\url{https://segment-anything.com}} for segmentation, included to assess representations learned for a non-classification task.
\rB{(3)} Feature-extraction-oriented pre-training: OpenAI ViT-B/16 \citep{radford2021learning} (image–text alignment); EVA-02 ViT-B/14 \citep{fang2024eva} (language-aligned masked image modeling); DINO ViT-B/16 and ViT-S/16 \citep{caron2021emerging} (self-supervised, ImageNet-1k); and DINOv2 ViT-B/14 and ViT-S/14 \citep{oquab2023dinov2}, which extend DINO with improved losses and the larger LVD-142M dataset.
Parameter counts and sources are listed in Table~1 of the SM. \rC{As references, the image encoders of two medical FMs, BiomedCLIP \citep{zhang2023biomedclip} and MedSAM \citep{MedSAM}, were evaluated with the same pipeline (Section~XV of the SM).} \rB{The models therefore differ in architecture, parameter count (8 to 138~M), pre-training objective, pre-training data (1.3~M to 2~B images) and native input resolution. All models were evaluated at $224\times224$ input except the two DINOv2 models, for which the $224\times224$ images were bilinearly upsampled to the $518\times518$ resolution of the released checkpoints; SAM ViT-B/16, whose checkpoint was trained at $1024\times1024$, was also run at $224\times224$, with its position embeddings resampled to the smaller token grid. The grouped analysis of Section~\ref{sec:grouped} compares models that differ in a single factor, as far as the evaluated models allow; the remaining confounders are discussed in Section~\ref{sec:limitations}.}

\subsubsection{Datasets}\label{method:SFT:datasets}
We used 20 datasets from the MedMNIST \citep{yang2023medmnist} and MedIMeta \citep{woerner2024comprehensive} collections: the 12 2D MedMNIST datasets, which span nine modalities including X-ray, ultrasound, computed tomography (CT) and electron microscopy, and the eight MedIMeta datasets that do not overlap with MedMNIST (fundus imaging, dermoscopy, mammography and others).
Dataset composition, class structure and train/validation/test splits are given in \rE{Table~2 of the SM}.
\rC{We used the $224\times224$ versions (MedMNIST+ and MedIMeta); these curated collections enable a controlled comparison but do not reproduce the heterogeneity of clinical acquisitions (Section~\ref{sec:limitations}).}

\subsubsection{Training Pipeline}\label{method:SFT:pipeline}
Each VFM was adapted by appending a linear layer to the pre-trained encoder and trained with AdamW \citep{loshchilov2017decoupled} under two strategies\rC{, for $5,000$ iterations on the 15 smaller datasets and $15,000$ iterations on the five largest (TissueMNIST, OCTMNIST, PathMNIST, ChestMNIST and OrganAMNIST, each with more than 34,000 training images), on which $5,000$ iterations amount to fewer than ten epochs (Table~32 of the SM)}.
In linear probing (LP), the encoder was frozen and only the classifier was optimized, with an initial learning rate of $10^{-3}$ decayed by 0.9 every 200 iterations\rC{; the batch-normalization layers of the CNNs remained in training mode, so that their running statistics were re-estimated on the target data}.
In SFT, \rC{the encoder was updated with a constant learning rate, denoted $lr_e$, and the linear head was trained jointly with the schedule used in LP}; a low encoder learning rate is standard practice for adapting pre-trained models \citep{baharoon2023towards}.
Given the differing transfer characteristics of CNNs and ViTs, $lr_e$ was tuned over \rC{$\{10^{-3}, 10^{-4}, 10^{-5}\}$ for CNNs and $\{10^{-4}, 10^{-5}, 10^{-6}\}$ for ViTs} (Section~\ref{sec:sft:lr}).
\rC{The remaining hyper-parameters were identical for all models and datasets: batch size 64 (32 for fine-tuning DINOv2 ViT-B/14 at $518\times518$ owing to memory), AdamW weight decay $0.01$, no data augmentation, input normalization with the mean and standard deviation released with each checkpoint, and bilinear resizing to the model input size. The validation set was evaluated every $10\%$ of the iteration budget, and the checkpoint with the highest validation accuracy was tested. $lr_e$ was selected per model and dataset by the validation accuracy of the first seed (on ties, the larger value), and the second and third seeds were run at the selected value, so that the test set was not used for any selection. The selected $lr_e$ values are listed in Table~3 of the SM.}

Following established protocols \citep{doerrich2024rethinking}, we used the cross-entropy loss for multi-class classification and ordinal regression tasks and the binary cross-entropy loss for multi-label classification (ChestMNIST).
Every \rC{supervised} experiment was run \rC{with three seeds on a single NVIDIA Quadro RTX 6000 GPU (24~GB)}, and performance is reported as the mean $\pm$ standard deviation of accuracy (Acc), area under the ROC curve (AUC), F1 score and Cohen's Kappa.
\rC{We aggregate the scores in two steps. Each metric is first averaged over the three seeds of a model--dataset pair (seed-level standard deviations average 0.4 accuracy points under LP and 1.0 under SFT; Tables~4 to 23 of the SM). Collection-level and overall scores in Table~\ref{tab:SFT_overall_results} are then unweighted means over the datasets of a collection, and their $\pm$ values are standard deviations \emph{across datasets}, which describe the spread of task difficulty rather than the uncertainty of a score. Because the datasets differ in modality, number of classes, label type, imbalance and size, we complement the means with mean ranks, win counts and paired Wilcoxon signed-rank tests across datasets (Section~\ref{sec:grouped}; Tables~24 and~25 of the SM).}

\subsection{Transfer via \rC{pseudo-labeling} SSL}\label{sec:method_ssl}

SSL reduces the dependence on labeled data, a common limitation in MIC, and VFMs can benefit from SSL strategies designed for natural images \citep{zhang2025revisiting}; however, the priors embedded by natural-image pre-training may bias pseudo-labels on medical data.
We therefore perform \rC{an exploratory} evaluation of representative VFMs with \rC{pseudo-labeling, a simple and widely used SSL baseline. The study characterizes how pseudo-labeling interacts with pre-trained backbones and adaptation strategies; it is not a benchmark of SSL algorithms.}

\subsubsection{Datasets and Pre-trained Model Selection for SSL}
We used nine datasets covering all modalities of MedMNIST and two backbones chosen by their SFT performance (Section~\ref{results:sft}): DenseNet-121 and DINOv2 ViT-B/14, the most accurate CNN and ViT on MedMNIST (Table~\ref{tab:SFT_overall_results}).
\rB{The eight strategies below, five label budgets, the learning-rate grid and three seeds already amount to 4,320 training runs for these two backbones. The two backbones represent the two architecture families; the conclusions of Section~\ref{sec:results_ssl} are specific to them and to pseudo-labeling.}

\subsubsection{Algorithms for SSL} \label{sec:semi_algorithm}
We compared eight approaches under limited labels.
(1) Four baselines that use labeled data only: LP, SFT, \rA{Naive-SFT (one optimizer updates all parameters, including the head, at a learning rate of $10^{-3}$ with the schedule of LP, i.e., without a separate encoder learning rate)} and LoRA \citep{hu2022lora}, a PEFT method that updates only inserted low-rank adapters\rC{; LoRA modules (rank 8, scaling factor 16, dropout 0.1) were inserted into the query--key--value and output projections and the two MLP layers of every transformer block and into the patch embedding of DINOv2 ViT-B/14, and into every convolutional layer of the feature extractor of DenseNet-121}.
(2) Four counterparts that additionally use unlabeled data through \rC{the pseudo-labeling (PL)} algorithm \citep{arazo2020pseudo}: PL$_{\mathrm{LP}}$, PL$_{\mathrm{SFT}}$, \rA{PL$_{\text{Naive-SFT}}$} and PL$_{\mathrm{LoRA}}$, which update the same parameters as their supervised counterparts.
We adopted PL because it is simple and memory-efficient\rC{: it needs neither the dual-model framework of Mean Teacher nor the weak-to-strong augmentation of consistency-based methods such as FixMatch \citep{sohn2020fixmatch}}.
\rC{In each iteration, the current model predicts the unlabeled batch; predictions with maximum probability above $0.9$ (for binary tasks, above $0.9$ or below $0.1$) become hard pseudo-labels and contribute a cross-entropy term whose weight ramps up linearly from $0$ at iteration 1,000 to $1$ at iteration 2,000.}
\rA{Because the training loss of LP, SFT and LoRA converged quickly}, the four supervised baselines were trained for 1,000 iterations \rC{with a batch size of 64 (32 for DINOv2 ViT-B/14 under SFT, \rA{Naive-SFT} and LoRA)}, and the PL methods for \rC{up to about 10,000 iterations with a batch size of 32 (16 for DINOv2 ViT-B/14 under PL$_{\mathrm{SFT}}$\rA{, PL$_{\text{Naive-SFT}}$} and PL$_{\mathrm{LoRA}}$)}.
For SFT, LoRA, PL$_{\mathrm{SFT}}$ and PL$_{\mathrm{LoRA}}$, the learning rate was selected from $\{10^{-4}, 10^{-5}, 10^{-6}\}$ \rC{by validation accuracy}; LoRA parameters used an exponential learning-rate decay and SFT a constant encoder learning rate, as in Section~\ref{sec:sft}. \rC{In the SSL study, unlike in the supervised benchmark (Section~\ref{method:SFT:pipeline}), the linear head of SFT and PL$_{\mathrm{SFT}}$ was kept at its random initialization, whereas the heads of LoRA and PL$_{\mathrm{LoRA}}$ were trained with the adapter learning rate and those of LP, PL$_{\mathrm{LP}}$\rA{, Naive-SFT and PL$_{\text{Naive-SFT}}$} as usual. The head treatment is therefore the same within the pairs PL$_{\mathrm{SFT}}$--SFT and PL$_{\mathrm{LoRA}}$--LoRA, whereas comparisons of SFT with \rA{Naive-SFT}, LP or LoRA mix the adaptation strategy with the head treatment. \rA{In a control with the head trained (one seed, 10 and 50 labels per class), the mean accuracy of SFT and of PL$_{\mathrm{SFT}}$ changed by less than two points for either backbone.}}

\subsection{Transfer via MTL}\label{sec:method_mtl}

MTL leverages related tasks and has proven effective for dense prediction in natural and medical images \citep{wu2024mt}, but image-level MTL is underexplored because most public medical datasets provide a single target attribute.
We therefore evaluated non-medical VFMs and in-domain FMs with shared encoders that jointly predict several clinical attributes.
\rB{As for SSL, this is an exploratory study on one cohort with four backbones and two gradient-based MTL algorithms; UKBB was chosen because it pairs fundus images of tens of thousands of participants with several clinical targets.}

\subsubsection{Dataset}
Retinal images predict clinical indices such as age, sex and blood pressure, which previous studies modeled independently \citep{poplin2018prediction} although they are physiologically correlated.
We curated fundus images of \rC{33,182} UKBB participants after standardized quality control and pre-processing \citep{zhou2022automorph}; each participant contributed left and right images paired with genetic sex, age, HbA1c, glucose, body mass index (BMI) and systolic blood pressure (SBP).
Participants were split into training (\rC{19,909}), validation (\rC{3,318}) and test (\rC{9,955}) sets \rC{in a 6:1:3 ratio}.
Models were trained on left-eye images with \rC{random rotations by multiples of $90^\circ$ and} random horizontal and vertical flipping, and evaluated on both eyes to assess generalization.
The distributions of the six indices are given in \rE{Section~IV of the SM}.

\subsubsection{Backbones and Training Pipelines}
Besides DenseNet-121 and DINOv2 ViT-B/14, we included two in-domain FMs: RETFound \citep{zhou2023foundation}, pre-trained with a masked autoencoder on large-scale retinal fundus images, and RetiZero \citep{wang2025enhancing}, fine-tuned from RETFound with LoRA and contrastive learning.
RetiZero was adapted with LoRA only, following its original protocol; the other three models were compared under training from scratch, LP, SFT and LoRA.
\rC{All models were trained once for 15,000 iterations with AdamW and a batch size of 64 on $224\times224$ images; DINOv2 ViT-B/14 used $518\times518$ images, with a batch size of 32 except for LP and for LoRA under independent learning. The task heads (one linear layer per target) used a learning rate of $10^{-3}$ decayed by 0.9 every 200 iterations, and the LoRA parameters (rank 8, scaling factor 16, dropout 0.1; inserted into the query--key--value projections of the ViTs and into the convolutional layers of DenseNet-121) a learning rate of $10^{-3}$. For SFT, the encoder learning rate was selected on the validation set from $\{10^{-3},10^{-4},10^{-5},10^{-6}\}$ for DenseNet-121 and from $\{10^{-4},10^{-5},10^{-6},10^{-7}\}$ for the ViTs. Genetic sex was trained with the binary cross-entropy loss and the five regression targets with the smooth-$\ell_1$ loss on the raw target values (years, mmol/mol, kg/m$^2$, mmol/L and mmHg); in the multi-task setting the six losses were summed with equal weights. Model selection used the validation set: a checkpoint replaced the current one when the sum over the tasks of the relative improvements of the validation metric (macro-F1 for sex, mean absolute error (MAE) for regression) was positive; under MTL, the encoder learning rate was selected by the same criterion. Regression performance is reported as the test-set MAE. As a reference, a trivial predictor outputs the majority class for sex and, for each regression target, the training-set median, which minimizes the absolute error of a constant prediction.}

\subsubsection{MTL Algorithms for Comparison}
We compared single-task baselines, in which each model was trained independently per target, with two well-established gradient-based MTL algorithms, CAGrad \citep{liu2021conflict} and PCGrad \citep{pcgrad_yu2020gradient}, which compute a local update direction at each iteration that mitigates inter-task gradient conflicts.
\rC{CAGrad was run with its conflict-aversion coefficient $c=0.2$ and PCGrad with random task ordering, following the reference implementations.}

\section{Results of SFT}\label{results:sft}

\begin{table}[h!]
\centering
  \caption{Overall results of VFMs on MedMNIST and MedIMeta under SFT and LP (Acc, AUC, F1 and Cohen's Kappa). \rC{Each entry is the unweighted mean over the datasets of the collection of the seed-averaged score, and $\pm$ is the standard deviation across datasets (Section~\ref{method:SFT:pipeline}); seed-level standard deviations and mean ranks are reported in the SM. All entries follow the protocol of Section~\ref{method:SFT:pipeline}: under SFT the head is trained together with the encoder and $lr_e$ is selected on the validation set; DINOv2 models use $518\times518$ input and all other models $224\times224$.}
  Bold and underlined values mark the best and second-best model per column.
  }%
  {\scalebox{0.495}{
  \begin{tabular}{lcccccccccccc}
  \hline
   & \multicolumn{4}{c}{MedMNIST (12 datasets) ($\%$)}& \multicolumn{4}{c}{MedIMeta (8 datasets) ($\%$)}& \multicolumn{4}{c}{Overall (20 datasets) ($\%$)}\\
   \cmidrule(r){2-5}
   \cmidrule(r){6-9}
   \cmidrule(r){10-13}
   Backbones &  Acc&  AUC& F1 &  \tabincell{l}{Cohen's\\ Kappa} &  Acc&  AUC& F1 &\tabincell{l}{Cohen's \\Kappa} & Acc &AUC& F1 & \tabincell{l}{Cohen's \\Kappa} \\
   \hline
   \multicolumn{13}{c}{Supervised Fine-tuning}\\
   \hline
    VGG16 & 87.40\tiny{$\pm$9.68} & 94.54\tiny{$\pm$6.34} & 79.68\tiny{$\pm$15.84} & 73.68\tiny{$\pm$24.22} & 69.41\tiny{$\pm$19.00} & 80.47\tiny{$\pm$10.88} & 53.58\tiny{$\pm$21.16} & 44.74\tiny{$\pm$24.41} & 80.20\tiny{$\pm$16.68} & 88.91\tiny{$\pm$10.91} & 69.24\tiny{$\pm$22.21} & 62.10\tiny{$\pm$28.14} \\
    DenseNet-121 & 88.36\tiny{$\pm$10.06} & 95.01\tiny{$\pm$6.52} & 81.25\tiny{$\pm$16.16} & 75.17\tiny{$\pm$24.68} & 69.99\tiny{$\pm$19.15} & 80.45\tiny{$\pm$11.02} & 53.24\tiny{$\pm$21.27} & 43.05\tiny{$\pm$26.92} & 81.01\tiny{$\pm$16.98} & 89.18\tiny{$\pm$11.18} & 70.04\tiny{$\pm$22.93} & 62.32\tiny{$\pm$30.05} \\
    Inception-v3 & 87.14\tiny{$\pm$9.90} & 94.80\tiny{$\pm$6.74} & 79.64\tiny{$\pm$15.96} & 73.47\tiny{$\pm$24.46} & 68.34\tiny{$\pm$19.90} & 79.38\tiny{$\pm$11.08} & 52.12\tiny{$\pm$21.14} & 41.79\tiny{$\pm$24.97} & 79.62\tiny{$\pm$17.38} & 88.63\tiny{$\pm$11.55} & 68.63\tiny{$\pm$22.66} & 60.79\tiny{$\pm$29.14} \\
    \hdashline
    ResNet-18 & 87.16\tiny{$\pm$10.61} & 94.72\tiny{$\pm$6.90} & 79.94\tiny{$\pm$16.23} & 73.44\tiny{$\pm$24.75} & 70.20\tiny{$\pm$18.51} & 79.45\tiny{$\pm$11.47} & 53.06\tiny{$\pm$21.22} & 43.61\tiny{$\pm$25.41} & 80.37\tiny{$\pm$16.54} & 88.62\tiny{$\pm$11.71} & 69.19\tiny{$\pm$22.62} & 61.51\tiny{$\pm$28.97} \\
    EfficientNet-B4 & 88.03\tiny{$\pm$9.62} & 94.18\tiny{$\pm$8.68} & 80.59\tiny{$\pm$16.08} & 73.88\tiny{$\pm$26.07} & 69.91\tiny{$\pm$19.56} & 80.37\tiny{$\pm$10.48} & 50.12\tiny{$\pm$24.29} & 42.36\tiny{$\pm$26.97} & 80.79\tiny{$\pm$16.95} & 88.66\tiny{$\pm$11.62} & 68.40\tiny{$\pm$24.78} & 61.27\tiny{$\pm$30.61} \\
     \rC{Inception-ResNet-v2} & 88.19\tiny{$\pm$9.47} & 95.61\tiny{$\pm$6.00} & 81.26\tiny{$\pm$15.15} & 75.54\tiny{$\pm$23.56} & 70.79\tiny{$\pm$18.52} & 81.68\tiny{$\pm$10.46} & 54.88\tiny{$\pm$19.73} & 45.24\tiny{$\pm$24.68} & 81.23\tiny{$\pm$16.24} & 90.04\tiny{$\pm$10.58} & 70.70\tiny{$\pm$21.46} & 63.42\tiny{$\pm$28.23} \\
    \hdashline
    ViT-B/16 & 88.45\tiny{$\pm$9.83} & 95.56\tiny{$\pm$5.76} & 81.40\tiny{$\pm$15.87} & 74.92\tiny{$\pm$24.98} & 71.44\tiny{$\pm$18.80} & 82.43\tiny{$\pm$11.51} & 56.35\tiny{$\pm$18.90} & 46.02\tiny{$\pm$26.90} & 81.64\tiny{$\pm$16.39} & 90.31\tiny{$\pm$10.69} & 71.38\tiny{$\pm$21.09} & 63.36\tiny{$\pm$29.40} \\
    CLIP ViT-B/16 & 88.82\tiny{$\pm$10.17} & 95.61\tiny{$\pm$6.04} & 82.37\tiny{$\pm$15.61} & 75.73\tiny{$\pm$25.12} & 71.69\tiny{$\pm$18.78} & \textbf{84.53\tiny{$\pm$9.34}} & 56.10\tiny{$\pm$21.20} & 47.36\tiny{$\pm$25.02} & 81.97\tiny{$\pm$16.54} & \textbf{91.18\tiny{$\pm$9.29}} & 71.86\tiny{$\pm$22.17} & 64.38\tiny{$\pm$28.67} \\
    SAM-C ViT-B/16 & 88.77\tiny{$\pm$10.50} & 95.69\tiny{$\pm$6.11} & 82.34\tiny{$\pm$16.20} & 75.94\tiny{$\pm$25.08} & 70.74\tiny{$\pm$19.67} & 82.44\tiny{$\pm$11.14} & \underline{56.99\tiny{$\pm$20.16}} & 46.47\tiny{$\pm$25.59} & 81.55\tiny{$\pm$17.29} & 90.39\tiny{$\pm$10.68} & 72.20\tiny{$\pm$21.78} & 64.15\tiny{$\pm$29.12} \\
    SAM ViT-B/16 & 86.59\tiny{$\pm$11.23} & 93.68\tiny{$\pm$8.15} & 78.23\tiny{$\pm$18.40} & 71.38\tiny{$\pm$26.91} & 66.34\tiny{$\pm$20.86} & 74.33\tiny{$\pm$14.16} & 48.96\tiny{$\pm$23.08} & 38.66\tiny{$\pm$27.23} & 78.49\tiny{$\pm$18.66} & 85.94\tiny{$\pm$14.49} & 66.52\tiny{$\pm$24.94} & 58.30\tiny{$\pm$31.43} \\
    \hdashline
    EVA-02 ViT-B/14 & 89.26\tiny{$\pm$9.48} & \underline{95.98\tiny{$\pm$5.83}} & 82.67\tiny{$\pm$15.35} & 76.65\tiny{$\pm$24.21} & \underline{71.91\tiny{$\pm$18.16}} & 81.95\tiny{$\pm$12.50} & \textbf{57.08\tiny{$\pm$19.77}} & 46.72\tiny{$\pm$26.08} & \underline{82.32\tiny{$\pm$16.06}} & 90.37\tiny{$\pm$11.41} & \underline{72.43\tiny{$\pm$21.33}} & \underline{64.68\tiny{$\pm$28.96}} \\
    OpenAI ViT-B/16 & 88.63\tiny{$\pm$9.39} & 95.66\tiny{$\pm$6.22} & 81.93\tiny{$\pm$15.45} & 75.61\tiny{$\pm$24.77} & 71.11\tiny{$\pm$18.94} & 79.60\tiny{$\pm$15.58} & 53.31\tiny{$\pm$22.08} & 44.88\tiny{$\pm$27.61} & 81.62\tiny{$\pm$16.43} & 89.24\tiny{$\pm$13.50} & 70.49\tiny{$\pm$23.13} & 63.32\tiny{$\pm$29.99} \\
    DINO ViT-B/16 & 88.64\tiny{$\pm$10.28} & 95.71\tiny{$\pm$6.23} & 81.77\tiny{$\pm$16.47} & 75.57\tiny{$\pm$25.10} & 70.97\tiny{$\pm$20.22} & \underline{82.49\tiny{$\pm$14.20}} & 56.01\tiny{$\pm$21.05} & 47.08\tiny{$\pm$25.87} & 81.57\tiny{$\pm$17.37} & 90.42\tiny{$\pm$12.08} & 71.46\tiny{$\pm$22.34} & 64.17\tiny{$\pm$28.99} \\
    DINO ViT-S/16 & 88.23\tiny{$\pm$10.70} & 95.60\tiny{$\pm$6.30} & 81.48\tiny{$\pm$16.40} & 74.90\tiny{$\pm$25.35} & 70.83\tiny{$\pm$20.72} & 81.48\tiny{$\pm$15.47} & 56.15\tiny{$\pm$22.57} & \underline{47.38\tiny{$\pm$26.14}} & 81.27\tiny{$\pm$17.69} & 89.95\tiny{$\pm$12.94} & 71.35\tiny{$\pm$22.79} & 63.89\tiny{$\pm$28.99} \\
    DINOv2 ViT-B/14 & \textbf{89.40\tiny{$\pm$9.30}} & \textbf{96.36\tiny{$\pm$5.09}} & \textbf{82.98\tiny{$\pm$14.98}} & \textbf{77.02\tiny{$\pm$23.60}} & \textbf{72.49\tiny{$\pm$17.59}} & 82.13\tiny{$\pm$12.83} & 56.84\tiny{$\pm$18.83} & \textbf{48.59\tiny{$\pm$23.94}} & \textbf{82.64\tiny{$\pm$15.63}} & \underline{90.67\tiny{$\pm$11.40}} & \textbf{72.53\tiny{$\pm$20.99}} & \textbf{65.65\tiny{$\pm$27.52}} \\
    DINOv2 ViT-S/14 & \underline{89.36\tiny{$\pm$8.92}} & 95.97\tiny{$\pm$5.52} & \underline{82.94\tiny{$\pm$14.69}} & \underline{76.87\tiny{$\pm$23.56}} & 69.05\tiny{$\pm$19.06} & 78.33\tiny{$\pm$14.08} & 52.28\tiny{$\pm$18.63} & 39.68\tiny{$\pm$30.60} & 81.24\tiny{$\pm$17.09} & 88.91\tiny{$\pm$13.12} & 70.68\tiny{$\pm$22.22} & 61.99\tiny{$\pm$32.24} \\
   \hline
   \multicolumn{13}{c}{LINEAR PROBING}\\
   \hline
    VGG16 & 79.84\tiny{$\pm$11.90} & 92.75\tiny{$\pm$7.56} & 69.52\tiny{$\pm$17.60} & 62.06\tiny{$\pm$24.56} & 65.52\tiny{$\pm$18.68} & 76.86\tiny{$\pm$9.96} & 46.52\tiny{$\pm$21.86} & 34.28\tiny{$\pm$25.14} & 74.11\tiny{$\pm$16.55} & 86.40\tiny{$\pm$11.60} & 60.32\tiny{$\pm$22.45} & 50.95\tiny{$\pm$28.28} \\
    DenseNet-121 & 80.68\tiny{$\pm$13.09} & 92.08\tiny{$\pm$8.43} & 70.74\tiny{$\pm$18.27} & 63.07\tiny{$\pm$25.92} & 65.65\tiny{$\pm$20.46} & 76.70\tiny{$\pm$11.77} & 45.83\tiny{$\pm$23.88} & 34.84\tiny{$\pm$27.48} & 74.67\tiny{$\pm$18.01} & 85.93\tiny{$\pm$12.44} & 60.78\tiny{$\pm$24.02} & 51.78\tiny{$\pm$29.94} \\
    Inception-v3 & 74.85\tiny{$\pm$13.78} & 88.16\tiny{$\pm$10.70} & 63.28\tiny{$\pm$18.27} & 53.68\tiny{$\pm$26.18} & 63.08\tiny{$\pm$19.03} & 71.56\tiny{$\pm$11.23} & 43.24\tiny{$\pm$22.19} & 29.68\tiny{$\pm$22.69} & 70.14\tiny{$\pm$17.09} & 81.52\tiny{$\pm$13.61} & 55.26\tiny{$\pm$22.22} & 44.08\tiny{$\pm$27.49} \\
    \hdashline
    ResNet-18 & 77.14\tiny{$\pm$14.01} & 90.10\tiny{$\pm$9.54} & 64.55\tiny{$\pm$19.74} & 56.94\tiny{$\pm$26.04} & 65.07\tiny{$\pm$20.94} & 75.67\tiny{$\pm$10.64} & 43.74\tiny{$\pm$25.21} & 32.07\tiny{$\pm$27.67} & 72.31\tiny{$\pm$18.12} & 84.33\tiny{$\pm$12.24} & 56.22\tiny{$\pm$24.33} & 46.99\tiny{$\pm$29.35} \\
    EfficientNet-B4 & 76.51\tiny{$\pm$13.91} & 88.93\tiny{$\pm$10.55} & 65.71\tiny{$\pm$18.94} & 56.83\tiny{$\pm$26.00} & 64.27\tiny{$\pm$16.60} & 73.80\tiny{$\pm$9.24} & 45.41\tiny{$\pm$21.31} & 32.50\tiny{$\pm$21.25} & 71.61\tiny{$\pm$16.19} & 82.88\tiny{$\pm$12.49} & 57.59\tiny{$\pm$22.26} & 47.10\tiny{$\pm$26.99} \\
     \rC{Inception-ResNet-v2} & 75.70\tiny{$\pm$13.27} & 89.68\tiny{$\pm$9.59} & 64.69\tiny{$\pm$17.41} & 55.88\tiny{$\pm$24.01} & 67.66\tiny{$\pm$16.58} & 77.27\tiny{$\pm$9.23} & 48.12\tiny{$\pm$22.43} & 37.97\tiny{$\pm$20.93} & 72.48\tiny{$\pm$15.20} & 84.71\tiny{$\pm$11.24} & 58.06\tiny{$\pm$21.19} & 48.71\tiny{$\pm$24.46} \\
    \hdashline
    ViT-B/16 & 84.46\tiny{$\pm$11.47} & 94.32\tiny{$\pm$7.40} & 76.02\tiny{$\pm$17.52} & 69.31\tiny{$\pm$25.60} & 71.15\tiny{$\pm$18.29} & 83.76\tiny{$\pm$10.72} & 54.91\tiny{$\pm$19.11} & \underline{46.12\tiny{$\pm$24.05}} & 79.14\tiny{$\pm$15.97} & 90.10\tiny{$\pm$10.28} & 67.58\tiny{$\pm$20.91} & 60.03\tiny{$\pm$27.45} \\
    CLIP ViT-B/16 & 82.56\tiny{$\pm$11.16} & 93.90\tiny{$\pm$7.20} & 73.85\tiny{$\pm$16.30} & 66.40\tiny{$\pm$24.79} & \underline{71.16\tiny{$\pm$16.58}} & 83.65\tiny{$\pm$9.02} & 54.30\tiny{$\pm$20.23} & 45.12\tiny{$\pm$24.10} & 78.00\tiny{$\pm$14.69} & 89.80\tiny{$\pm$9.43} & 66.03\tiny{$\pm$20.37} & 57.89\tiny{$\pm$26.64} \\
    SAM-C ViT-B/16 & 83.70\tiny{$\pm$11.77} & 94.41\tiny{$\pm$7.06} & 75.07\tiny{$\pm$17.15} & 67.71\tiny{$\pm$25.67} & 69.99\tiny{$\pm$19.04} & 83.70\tiny{$\pm$10.07} & 53.37\tiny{$\pm$19.74} & 43.73\tiny{$\pm$24.96} & 78.21\tiny{$\pm$16.53} & 90.13\tiny{$\pm$9.90} & 66.39\tiny{$\pm$21.10} & 58.12\tiny{$\pm$27.98} \\
    SAM ViT-B/16 & 62.12\tiny{$\pm$15.85} & 80.20\tiny{$\pm$13.50} & 41.53\tiny{$\pm$20.04} & 31.05\tiny{$\pm$23.93} & 56.45\tiny{$\pm$18.18} & 64.08\tiny{$\pm$13.14} & 30.14\tiny{$\pm$21.24} & 7.03\tiny{$\pm$7.05} & 59.85\tiny{$\pm$17.05} & 73.75\tiny{$\pm$15.52} & 36.97\tiny{$\pm$21.27} & 21.44\tiny{$\pm$22.40} \\
    \hdashline
    EVA-02 ViT-B/14 & 82.03\tiny{$\pm$12.39} & 93.60\tiny{$\pm$7.80} & 72.80\tiny{$\pm$16.98} & 65.60\tiny{$\pm$25.46} & 69.46\tiny{$\pm$17.84} & 82.75\tiny{$\pm$9.42} & 51.01\tiny{$\pm$19.16} & 40.64\tiny{$\pm$26.70} & 77.00\tiny{$\pm$16.04} & 89.26\tiny{$\pm$10.01} & 64.08\tiny{$\pm$20.83} & 55.61\tiny{$\pm$28.70} \\
    OpenAI ViT-B/16 & 81.06\tiny{$\pm$11.48} & 93.10\tiny{$\pm$8.12} & 71.23\tiny{$\pm$16.21} & 63.82\tiny{$\pm$24.65} & 69.74\tiny{$\pm$17.58} & 82.10\tiny{$\pm$9.68} & 50.48\tiny{$\pm$20.32} & 41.61\tiny{$\pm$26.08} & 76.53\tiny{$\pm$15.28} & 88.70\tiny{$\pm$10.30} & 62.93\tiny{$\pm$20.64} & 54.93\tiny{$\pm$27.48} \\
    DINO ViT-B/16 & \textbf{84.98\tiny{$\pm$12.10}} & \textbf{94.90\tiny{$\pm$6.53}} & \textbf{77.39\tiny{$\pm$17.29}} & \underline{70.50\tiny{$\pm$25.57}} & 69.79\tiny{$\pm$20.06} & 84.03\tiny{$\pm$10.60} & 55.51\tiny{$\pm$17.80} & 44.67\tiny{$\pm$26.10} & 78.90\tiny{$\pm$17.44} & \underline{90.55\tiny{$\pm$9.94}} & \underline{68.64\tiny{$\pm$20.52}} & 60.17\tiny{$\pm$28.72} \\
    DINO ViT-S/16 & \underline{84.92\tiny{$\pm$12.16}} & 94.62\tiny{$\pm$6.91} & \underline{77.11\tiny{$\pm$17.59}} & \textbf{70.61\tiny{$\pm$25.76}} & 71.11\tiny{$\pm$17.94} & 84.07\tiny{$\pm$9.99} & \underline{55.57\tiny{$\pm$18.92}} & 45.66\tiny{$\pm$24.43} & \underline{79.40\tiny{$\pm$16.22}} & 90.40\tiny{$\pm$9.76} & 68.49\tiny{$\pm$20.98} & \underline{60.63\tiny{$\pm$28.04}} \\
    DINOv2 ViT-B/14 & 84.85\tiny{$\pm$10.37} & \underline{94.75\tiny{$\pm$6.59}} & 76.63\tiny{$\pm$16.26} & 69.95\tiny{$\pm$24.84} & \textbf{74.17\tiny{$\pm$14.13}} & \textbf{85.53\tiny{$\pm$7.48}} & \textbf{57.81\tiny{$\pm$17.69}} & \textbf{50.26\tiny{$\pm$22.18}} & \textbf{80.58\tiny{$\pm$13.11}} & \textbf{91.06\tiny{$\pm$8.30}} & \textbf{69.10\tiny{$\pm$19.20}} & \textbf{62.07\tiny{$\pm$25.69}} \\
    DINOv2 ViT-S/14 & 83.84\tiny{$\pm$11.05} & 94.52\tiny{$\pm$6.87} & 75.69\tiny{$\pm$16.35} & 68.12\tiny{$\pm$25.15} & 70.34\tiny{$\pm$18.23} & \underline{84.20\tiny{$\pm$10.16}} & 53.31\tiny{$\pm$19.35} & 44.01\tiny{$\pm$24.92} & 78.44\tiny{$\pm$15.81} & 90.39\tiny{$\pm$9.75} & 66.74\tiny{$\pm$20.74} & 58.48\tiny{$\pm$27.70} \\
   \hline
  \end{tabular}
  }
  }
 \label{tab:SFT_overall_results}
\end{table}

We evaluated the 16 pre-trained models on the 20 datasets with linear probing (LP) and supervised fine-tuning (SFT); dataset-level results are given in Tables~\rE{4--23} of the SM.

\subsection{Results from LP}

The lower part of Table~\ref{tab:SFT_overall_results} shows that ViT-based FMs substantially outperformed CNNs under LP, with the four DINO and DINOv2 models and ViT-B/16 on top, which underscores their capacity to extract discriminative representations directly from medical images.
\rC{The advantage holds on every dataset: the mean over the ten ViTs exceeded the mean over the six CNNs on all 20 datasets, by $4.1$ accuracy, $4.1$ AUC and $6.7$ Kappa points on average (paired Wilcoxon signed-rank test across datasets, $p<0.001$). When the best model of each family is chosen per dataset by validation accuracy, the ViT wins on 19 of 20 datasets ($+3.9$ accuracy points), and the six CNNs occupy the six lowest mean ranks after SAM ViT-B/16 (Table~25 of the SM).}
\rC{The best CNN, DenseNet-121 ($74.67\%$ accuracy), remained $5.9$ points below the best ViT, DINOv2 ViT-B/14.}
Within the ViT group, models pre-trained for feature extraction \rB{and those pre-trained for classification were indistinguishable on average ($78.5\%$ versus $78.4\%$ accuracy, $p=0.65$), whereas the segmentation-pre-trained SAM ViT-B/16 transferred poorly to image-level classification ($59.9\%$ accuracy, $21.4\%$ Kappa). The effect of the objective at matched architecture and data is analyzed in Section~\ref{sec:grouped}.}
F1 and Kappa penalize errors on infrequent classes more than accuracy does, and MedIMeta's difficulty shows mostly in these metrics: \rC{for DINOv2 ViT-B/14, MedIMeta trails MedMNIST by $10.7$ accuracy and $9.2$ AUC points but by $18.8$ F1 and $19.7$ Kappa points} (Section~\ref{sec:imbalance}).

\subsection{Results from SFT}\label{sec:sft:lr}

The upper part of Table~\ref{tab:SFT_overall_results} gives the SFT result of each model at the validation-selected $lr_e$.
All models transferred strongly to MIC; ViTs remained ahead of CNNs on average, and DINOv2 ViT-B/14 had the highest overall accuracy, F1 and Kappa, and CLIP ViT-B/16 the highest AUC.
\rC{The best CNN, Inception-ResNet-v2, trailed it by only $1.41$ accuracy points, far less than the $8.09$-point gap between the same two models under LP,} so fine-tuning narrows the disparity between CNNs and transformers.
\rC{At the dataset level (Table~24 of the SM), with the best model of each family chosen by validation accuracy, the ViT still exceeded the CNN on 15 of 20 datasets, but by only $1.4$ accuracy points on average ($p=0.036$), and DINOv2 ViT-B/14 alone exceeded the best CNN on 13 datasets ($+1.4$ points, $p=0.064$). The remaining advantage of ViTs concentrates on the two dermatology datasets of MedIMeta, OCTMNIST, DermaMNIST and TissueMNIST (skinl\_derm $+8.7$, skinl\_photo $+6.9$, OCTMNIST $+3.9$, DermaMNIST $+3.5$, TissueMNIST $+3.2$ accuracy points); the two families were within half a point on OrganCMNIST, OrganAMNIST, ChestMNIST, BloodMNIST, fundus and mammo\_calc, and CNNs were better on dr\_uwf ($-4.7$), PneumoniaMNIST ($-1.6$), PathMNIST ($-1.5$) and RetinaMNIST ($-1.0$).}

\rC{All models improved over LP on average, CNNs most ($+6.1$ to $+9.5$ accuracy points, versus $+1.9$ to $+5.3$ for the ViTs other than SAM ViT-B/16).} \rC{SFT did not raise the AUC of every ViT: the mean AUC of the four DINO and DINOv2 models, whose frozen features gave the four highest LP AUCs ($90.4$ to $91.1$), changed by $-1.5$ to $-0.1$ points, whereas that of the other six ViTs rose by $0.2$ to $12.2$ points.}
\rA{The size of the gain depends on the amount of labeled data: for the ViT group the SFT-over-LP accuracy gain correlates with the training-set size (Spearman $\rho=0.66$, $p=0.002$), and for DINOv2 ViT-B/14 it averaged $-2.0$ points on the nine datasets with fewer than 2,000 training images (negative on five of them), $+4.5$ on datasets with 2,000 to 20,000 images and $+6.5$ on the five datasets with more than 20,000 images. CNNs gained $+4.7$ points even on the smallest datasets.}
Gains were also larger on MedMNIST than on MedIMeta (\rC{DINOv2 ViT-B/14: $+7.1$ versus $-1.7$ Kappa points}), in line with the small size of most MedIMeta datasets, which motivates parameter-efficient fine-tuning (PEFT) \citep{hu2022lora}.

\textbf{Remark on learning rate selection:}
\rC{For CNNs, $lr_e$ of $10^{-3}$ or $10^{-4}$ was selected on 114 of the 120 model--dataset pairs, and for ViTs $10^{-5}$ or $10^{-6}$ on 170 of the 200 pairs (SAM-C ViT-B/16 and SAM ViT-B/16 chose $10^{-4}$ on 10 and 6 of the 20 datasets),} which narrows the search space for future fine-tuning. Accuracy curves over $lr_e$ \rC{and the selected $lr_e$ per model and dataset} are given in \rE{Figs.~8--23 and Table~3 of the SM}.

\subsubsection{\rB{Grouped analysis: architecture, pre-training objective, and scale}}\label{sec:grouped}

\begin{table}[!t]
\centering
\caption{\rB{Grouped analysis of the supervised benchmark: differences in accuracy and Cohen's Kappa (B minus A, points) between groups of models that differ in one factor, averaged over the 20 datasets, with the $p$-value of a paired Wilcoxon signed-rank test across datasets in parentheses. Win counts, group means and further comparisons are given in Table~26 of the SM. IN: ImageNet; sup.: supervised. The $p$-values are unadjusted; after Holm adjustment for the multiple comparisons of a column (Table~26 of the SM), the differences between CNNs and ViTs and between the two DINOv2 models remain significant at the $0.05$ level under LP only, and that between SAM and SAM-C under both LP and SFT. $^{\dagger}$Confounded by patch size and input resolution ($224$ versus $518$). $^{\ddagger}$The best model of each family is chosen per dataset by validation accuracy.}}
\label{tab:grouped}
{\scalebox{0.6}{
\begin{tabular}{lcccc}
\toprule
 & \multicolumn{2}{c}{Linear probing} & \multicolumn{2}{c}{Supervised fine-tuning}\\
\cmidrule(lr){2-3}\cmidrule(lr){4-5}
A vs.\ B & $\Delta$Acc ($p$) & $\Delta$Kappa ($p$) & $\Delta$Acc ($p$) & $\Delta$Kappa ($p$)\\
\midrule
\multicolumn{5}{l}{\emph{Architecture}}\\
CNNs (6) vs.\ ViTs (10), group means & +4.1 ($<$0.001) & +6.7 ($<$0.001) & +0.9 (0.070) & +1.5 (0.036) \\
Best CNN vs.\ best ViT per dataset$^{\ddagger}$ & +3.9 ($<$0.001) & +7.1 ($<$0.001) & +1.4 (0.036) & +3.0 (0.015) \\
\midrule
\multicolumn{5}{l}{\emph{Pre-training objective}}\\
SAM-C (sup., IN-1k) vs.\ DINO (self-sup., IN-1k), both ViT-B/16 & +0.7 (0.133) & +2.1 (0.030) & 0.0 (0.898) & 0.0 (0.812) \\
ViT-B/16 (sup., IN-21k$\rightarrow$1k) vs.\ DINO ViT-B/16 (IN-1k) & $-$0.2 (0.668) & +0.1 (0.622) & $-$0.1 (0.674) & +0.8 (0.522) \\
Classification ViTs excl.\ SAM (3) vs.\ feature-extraction ViTs (6) & 0.0 (0.648) & 0.0 (0.729) & +0.1 (0.898) & 0.0 (1.000) \\
SAM (segmentation) vs.\ SAM-C (classification), both ViT-B/16 & +18.4 ($<$0.001) & +36.7 ($<$0.001) & +3.1 ($<$0.001) & +5.9 ($<$0.001) \\
\midrule
\multicolumn{5}{l}{\emph{Pre-training data scale}}\\
DINO ViT-B/16 (IN-1k) vs.\ DINOv2 ViT-B/14 (LVD-142M)$^{\dagger}$ & +1.7 (0.784) & +1.9 (0.898) & +1.1 (0.084) & +1.5 (0.097) \\
\midrule
\multicolumn{5}{l}{\emph{Model scale}}\\
DINOv2 ViT-S/14 vs.\ DINOv2 ViT-B/14 & +2.1 (0.003) & +3.6 (0.002) & +1.4 (0.097) & +3.7 (0.040) \\
\bottomrule
\end{tabular}}}
\end{table}

\rB{The 16 models differ in several factors at once, so a ranking alone cannot tell which factor causes a difference; Table~\ref{tab:grouped} therefore compares groups of models that differ in one factor, as far as the evaluated models allow.
(1)~\emph{Architecture.} ViTs beat CNNs decisively when the encoder is frozen but only marginally after full fine-tuning; within the CNN group, residual connections had no effect that remained significant after adjustment for multiple comparisons (Holm method; Table~26 of the SM). All CNNs were pre-trained with ImageNet-1k classification, whereas most ViT checkpoints were pre-trained with other objectives or on larger datasets, so this comparison does not separate the architecture from the pre-training strategy.
(2)~\emph{Pre-training objective.} At matched architecture, data and resolution (SAM-C versus DINO), self-supervision gave slightly more transferable frozen features ($+0.7$ accuracy and $+2.1$ Kappa points, not significant after adjustment), and the difference vanished after fine-tuning; supervised pre-training on ImageNet-21k was as transferable as self-supervision under both LP and SFT ($-0.2$ and $-0.1$ accuracy points), and image--text pre-training with and without ImageNet fine-tuning, a comparison also confounded by the pre-training data (WIT-400M versus LAION-2B), did not differ significantly after adjustment. The one objective that transferred poorly in all settings is segmentation pre-training (SAM), whose patch features are optimized for mask decoding rather than for a global image representation\rE{; under LP, its deficit persisted at its native $1024\times1024$ input (Table~27 of the SM)}.
(3)~\emph{Pre-training data scale.} DINOv2 ViT-B/14 (142~M curated images) exceeded DINO ViT-B/16 (1.3~M images) by $1.7$ accuracy points under LP and $1.1$ after fine-tuning, but neither difference was significant ($p=0.78$ and $0.084$); this comparison is confounded by the patch size and the $518\times518$ input of DINOv2. At $224\times224$, DINOv2 ViT-B/14 was $2.1$ accuracy points below its own result at $518\times518$ under LP ($p=0.002$) but not after fine-tuning ($+0.1$, $p=0.52$; Table~27 of the SM), and at this input size it was $0.4$ points below DINO ViT-B/16 under LP ($p=0.35$) and $1.2$ points above it after fine-tuning ($p=0.005$). The frozen-feature advantage of DINOv2 at $518\times518$ is therefore attributable to its input resolution, whereas its advantage after fine-tuning persists at matched resolution.
(4)~\emph{Model scale.} Within the DINOv2 family, the base model exceeded the small model by $2.1$ accuracy and $3.6$ Kappa points under LP ($p=0.003$ and $0.002$) and by $1.4$ accuracy and $3.7$ Kappa points after fine-tuning ($p=0.10$ and $0.040$); within the DINO family the differences were below one point. After adjustment for multiple comparisons, the difference between the two DINOv2 models remained significant under LP only.
Together, these comparisons show that the models differ most in their frozen features, where the pre-training objective, the model size and the input resolution matter, and that fine-tuning largely equalizes architectures and pre-training strategies, with SAM ViT-B/16 as the exception.}

\subsubsection{\rB{Class imbalance, minority-class performance and calibration}}\label{sec:imbalance}
Under SFT, performance varies substantially across classes (Fig.~24 of the SM), a persistent challenge in heterogeneous or imbalanced MIC datasets.
\rB{Cohen's Kappa discounts the agreement expected by chance given the class frequencies, so a large gap between accuracy and Kappa indicates that much of the accuracy comes from the majority classes: for DINOv2 ViT-B/14 under SFT this gap exceeds 25 points on glaucoma ($87.3\%$ accuracy, $29.1\%$ Kappa), mammo\_calc ($71.0\%$ / $39.7\%$), mammo\_mass ($69.8\%$ / $38.2\%$) and the multi-label ChestMNIST ($94.9\%$ / $12.8\%$), and is below three points on the balanced BloodMNIST, OrganAMNIST and PathMNIST. On several imbalanced datasets, such as glaucoma, the minority class is the clinically relevant one, so an accuracy of $87\%$ on glaucoma hides a minority-class recall of $22.9\%$ (balanced accuracy $60.9\%$). Across the 16 models (Table~28 of the SM), fine-tuning raised the mean balanced accuracy from $39.7$--$68.7\%$ under LP to $66.5$--$72.1\%$ and the mean minority-class recall, over the 16 datasets whose minority class has at least 20 test images, from $12.9$--$62.4\%$ to $60.1$--$68.5\%$, but it also raised the expected calibration error (ECE, 15 bins) of every model, from $6.3$--$12.3$ to $10.8$--$15.8$ points, in line with the over-confidence of fine-tuned networks \citep{guo2017calibration}.}

\rE{\subsection{Further analyses}\label{sec:further}}
\textbf{Activation maps:}
GradCAM \citep{selvaraju2017grad} visualizations (Fig.~25 of the SM\rC{, from SFT runs in which only the encoder was trained}) show that CNNs focus on localized patches whereas ViTs produce spatially dispersed activations; both occasionally highlight anatomically irrelevant regions, as in the OrganAMNIST example.

\rE{\textbf{Training pipeline:} Doerrich \etal\ \citep{doerrich2024rethinking} fine-tuned FMs on MedMNIST with a single learning rate of $10^{-4}$ and a cosine schedule and concluded that CNNs outperform ViTs under SFT, whereas with an encoder learning rate tuned per model the ViTs were slightly ahead in our pipeline (Table~\ref{tab:grouped}); on DermaMNIST, their learning rate rather than their schedule accounts for this difference (Section~XI of the SM).}

\rE{\textbf{Image size and resizing strategy:} For small images, scaling (bilinear interpolation) was generally more effective than zero-padding at $28\times28$ and $64\times64$ pixels, and accuracy changed little beyond $64\times64$ (Section~XII of the SM; runs in which only the encoder was trained under SFT).}

\section{Results of \rC{pseudo-labeling} SSL}\label{sec:results_ssl}

We compared the eight methods of Section~\ref{sec:semi_algorithm} with $\{10,20,30,40,50\}$ labeled samples per class (five label budgets) and three seeds\rA{, i.e., 45 dataset--budget combinations per backbone}.
\rE{Mean accuracies of DenseNet-121 and DINOv2 ViT-B/14 are shown in Figs.~28 and~29 of the SM}; AUC, F1 and Cohen's Kappa are given in Figs.~\rE{30--35} of the SM.

\subsection{\rA{Learning Rate of SFT and Effect of Pseudo-labeling}}
With labeled data only, \rA{Naive-SFT was more accurate than SFT for DenseNet-121 in 33 of the 45 dataset--budget combinations ($+2.8$ accuracy points on average;} \rE{Fig.~28 of the SM}\rA{) and less accurate for DINOv2 ViT-B/14 in 44 ($-17.2$ points;} \rE{Fig.~29 of the SM}\rA{).}
\rA{Naive-SFT differs from SFT in the encoder learning rate and in the trained head (Section~\ref{sec:semi_algorithm}). SFT selected the largest value of its grid, $10^{-4}$, in 44 of 45 combinations for DenseNet-121 and $10^{-5}$ in 41 for DINOv2 ViT-B/14. Training from scratch, with a random initialization and otherwise the settings of Naive-SFT (three seeds, 10 and 50 labels per class), was on average $7.2$ accuracy points below Naive-SFT for DenseNet-121 (lower in all 18 settings) and $1.8$ points below it for DINOv2 ViT-B/14 (lower in 13). It was $4.2$ and $19.9$ points below SFT on average (lower in 12 and 18 settings).}

\rA{With unlabeled data, PL$_{\mathrm{SFT}}$ was more accurate than SFT in 32 of the 45 combinations for DenseNet-121 and in 34 for DINOv2 ViT-B/14 ($+2.2$ and $+1.7$ points on average), but less accurate for both backbones on PneumoniaMNIST (\rE{Figs.~28(g) and~29(g) of the SM}) and for DINOv2 ViT-B/14 on OCTMNIST ($-7.1$ points on average).}
\rA{The accuracy difference between PL$_{\mathrm{SFT}}$ and SFT was not significantly associated with the LP accuracy on the full training set, the SFT accuracy at 10 labels per class (Spearman $\rho=0.00$ and $-0.24$ across the 18 dataset--backbone pairs) or the precision of the pseudo-labels, which were recorded in separate runs with one seed ($\rho=-0.14$ across 36 settings; all $p>0.33$; Table~29 of the SM). Instead, pseudo-labeling shifted the predictions toward the frequent classes of the unlabeled data: the recall of the largest training class rose in 35 and 37 of the 45 combinations, whereas balanced accuracy rose in 21 and 20 ($-3.0$ and $-2.5$ points on average) and the AUC in 14 and 8. Accuracy thus rose at the expense of balanced accuracy on DermaMNIST and RetinaMNIST, whose test sets share the class imbalance of the training sets (DenseNet-121 on DermaMNIST: $+11.9$ versus $-15.2$ points on average). The losses on PneumoniaMNIST and OCTMNIST, whose test sets are more balanced than their training sets, are consistent with this shift.}

\subsection{Comparison between SFT and LP}
\rA{LP was the weakest or second-weakest supervised strategy for both backbones (in 43 and 37 of the 45 combinations for DenseNet-121 and DINOv2 ViT-B/14).}
\rA{PL$_{\mathrm{LP}}$ exceeded LP in 37 of the 45 combinations for each backbone, falling below it mainly on OCTMNIST and, for DenseNet-121, PneumoniaMNIST, but stayed below PL$_{\mathrm{SFT}}$ on most datasets, the exceptions being TissueMNIST for DenseNet-121 and PneumoniaMNIST for DINOv2 ViT-B/14.}
Adapting the encoder is thus important for semi-supervised performance in MIC\rA{; a possible reason, which we did not test, is that a frozen encoder cannot correct the errors of its features, so that the pseudo-labels of a linear head repeat them}.

\subsection{Utility of LoRA}
\rA{LoRA lay between LP and SFT in 32 of the 45 dataset--budget combinations for DINOv2 ViT-B/14 but in only 19 for DenseNet-121, for which it exceeded SFT in 17 (\rE{Figs.~28 and~29 of the SM}); because the head of LoRA was trained and that of SFT was not, this comparison mixes the two factors (Section~\ref{sec:semi_algorithm}).}
Whether SFT beats LoRA therefore remains inconclusive: \cite{dutt2023parameter} found LoRA superior with limited labels on HAM10000, \rA{and in the comparable DermaMNIST setting LoRA was $1.3$ points below SFT on average for DINOv2 ViT-B/14 (\rE{Fig.~29(c) of the SM}) and $1.4$ points above it for DenseNet-121.}
\rA{With unlabeled data, PL$_{\mathrm{LoRA}}$ exceeded LoRA in 33 and 34 of the 45 combinations for DenseNet-121 and DINOv2 ViT-B/14; it was below LoRA for DenseNet-121 on OCTMNIST ($-16.0$ points on average) and for both backbones on PneumoniaMNIST, where it nevertheless surpassed PL$_{\mathrm{SFT}}$ in three of the five budgets.}

\subsection{Summary of SSL Findings}
\rC{With 50 labels per class, the best pseudo-labeling variant came within two points of the fully supervised upper bound on BloodMNIST and, for DINOv2 ViT-B/14, on PathMNIST and PneumoniaMNIST, but remained 8 to 37 points below it on RetinaMNIST, OCTMNIST, DermaMNIST and TissueMNIST.}
\rC{These conclusions are specific to pseudo-labeling with two backbones; consistency-based methods with weak-to-strong augmentation \citep{sohn2020fixmatch} or PEFT ensembles \citep{zhang2025revisiting} may be more robust to noisy pseudo-labels, and a benchmark of SSL algorithms with VFMs is left to future work.}

\section{Results of MTL} \label{exp:mtl}
Table~\ref{tab:UKBB} summarizes SFT, LP, \rC{training} from scratch and LoRA under both independent and multi-task learning\rC{, together with the trivial predictor; the comparisons refer to the left-eye images unless stated otherwise}.

\subsection{Independent Learning versus MTL with VFMs}
\rC{\textbf{Comparison with the trivial predictor.} The best configuration per target lowered the MAE of the trivial predictor by $60\%$ for age (from $7.12$ to $2.88$ years) and by $22\%$ for SBP (from $16.13$ to $12.63$ mmHg). The reduction was only about $5\%$ for HbA1c and BMI and $1\%$ for glucose. Differences between models on the latter three targets are therefore not interpreted, and the comparisons below concern sex, age and SBP. Under LP, DenseNet-121 and RETFound did not improve on the trivial predictor for HbA1c, BMI, glucose and SBP.}

\rC{\textbf{Adaptation strategies.} Under independent learning, SFT and LoRA exceeded LP and training from scratch for all three backbones, by $16$ to $30$ points in sex accuracy. SFT and LoRA were within $0.4$ points of each other in sex accuracy for DenseNet-121 and DINOv2 ViT-B/14, whereas for RETFound SFT was $1.5$ points more accurate than LoRA, with an SBP MAE lower by $1.6$ mmHg.}

\rC{\textbf{Independent learning versus MTL.} Each multi-task model was compared with the independently trained models of the same backbone and strategy (SFT or LoRA, with either MTL algorithm; 14 comparisons). Under MTL, sex accuracy was lower in all 14 comparisons, by $5.0$ to $19.1$ points, and the age MAE was higher in all 14, by up to $0.45$ years, whereas the SBP MAE changed by $-0.71$ to $+0.39$ mmHg. The decrease in sex accuracy was $5.0$ to $7.2$ points for DINOv2 ViT-B/14 and largest for LoRA on DenseNet-121 and RETFound ($16.8$ to $19.1$ points). Under MTL, LoRA stayed within $2.2$ points of SFT in sex accuracy for DINOv2 ViT-B/14 but was $6.7$ to $14.7$ points below SFT for DenseNet-121 and RETFound. One multi-task model thus replaced six independently trained models at a cost in accuracy for sex and age. Two features of the protocol may contribute, which we did not isolate. First, the six losses were weighted equally, although for HbA1c, BMI and glucose no model lowered the MAE of the trivial predictor by more than about $5\%$. Second, the checkpoint and the learning rate of a multi-task model were selected by a criterion that also weights the six targets equally, whereas each independent model was selected for its own target.}

\begin{table}[!tp]
\centering
  \caption{Prediction of six clinical indices from UKBB retinal images under independent (single-task) learning and MTL. \rC{The first row gives the trivial predictor (majority class for sex, training-set median for the regression targets).} Bold and underlined values mark the best and second-best result per column \rC{for sex, age and SBP. HbA1c, BMI and glucose are not marked because no model lowered the MAE of the trivial predictor by more than $5.2\%$.}
  }%
  {\scalebox{0.46}{
  \begin{tabular}{lccccccccccccccc}
  \hline
  \multirow{3}{*}{Backbones } & \multirow{3}{*}{Algorithms } &\multicolumn{7}{c}{Left Eyes} & \multicolumn{7}{c}{\rC{Right Eyes}} \\
  \cmidrule(r){3-9}
  \cmidrule(r){10-16}
& & \multicolumn{2}{c}{Genetic Sex}& Age & HbA1c & BMI & glucose & SBP & \multicolumn{2}{c}{Genetic Sex}& Age & HbA1c & BMI & glucose & SBP \\
\cmidrule(r){3-4}
\cmidrule(r){5-5}
\cmidrule(r){6-6}
\cmidrule(r){7-7}
\cmidrule(r){8-8}
\cmidrule(r){9-9}
\cmidrule(r){10-11}
\cmidrule(r){12-12}
\cmidrule(r){13-13}
\cmidrule(r){14-14}
\cmidrule(r){15-15}
\cmidrule(r){16-16}
& & \tabincell{l}{Acc \\(\%)($\uparrow$)} & \tabincell{l}{F1 \\($\uparrow$)} & \tabincell{l}{MAE \\($\downarrow$)}& \tabincell{l}{MAE \\($\downarrow$)}& \tabincell{l}{MAE \\($\downarrow$)}& \tabincell{l}{MAE \\($\downarrow$)}& \tabincell{l}{MAE \\($\downarrow$)}& \tabincell{l}{Acc \\(\%)($\uparrow$)} & \tabincell{l}{F1 \\($\uparrow$)} & \tabincell{l}{MAE \\($\downarrow$)}& \tabincell{l}{MAE \\($\downarrow$)}& \tabincell{l}{MAE \\($\downarrow$)}& \tabincell{l}{MAE \\($\downarrow$)}&\tabincell{l}{MAE \\($\downarrow$)}\\
\hline
   \multicolumn{16}{c}{\rC{Trivial baseline (majority class / training-set median)}}\\
   \hline
   \rC{Trivial predictor} & \rC{-} & \rC{54.00} & \rC{0.35} & \rC{7.12} & \rC{3.69} & \rC{3.46} & \rC{0.49} & \rC{16.13} & \rC{54.00} & \rC{0.35} & \rC{7.12} & \rC{3.69} & \rC{3.46} & \rC{0.49} & \rC{16.13} \\
   \hline
   \multicolumn{16}{c}{Linear Probing for Independent Learning}\\
   \hline
   DenseNet-121 & - & 64.52 & 0.64 & 5.53 & 3.87 & 3.57 & 0.51 & 16.92 & 64.87 & 0.64 & 5.59 & 3.89 & 3.60 & 0.52 & \rC{17.09} \\
   DINOv2 ViT-B/14 & - & 69.68 & 0.69 & 4.48 & 3.57 & 3.38 & 0.49 & 14.99 & 68.98 & 0.68 & 4.55 & 3.58 & 3.38 & 0.49 & 14.96 \\
   RETFound (In-Domain) & - & 62.52 & 0.63 & 7.09 & 3.77 & 3.52 & 0.49 & 16.88 & 61.14 & 0.61 & 7.10 & 3.76 & 3.51 & 0.49 & 16.91 \\
   \hline
   \multicolumn{16}{c}{Supervised Fine-tuning for Independent Learning}\\
   \hline
   DenseNet-121 & - & \rC{81.58} & \rC{0.81} & \rC{3.30} & \rC{3.54} & \rC{3.37} & \rC{0.48} & \rC{13.88} & \rC{79.15} & \rC{0.79} & \rC{3.31} & \rC{3.55} & \rC{3.43} & \rC{0.48} & \rC{14.30} \\
   DINOv2 ViT-B/14 & - & \rC{\textbf{85.98}} & \rC{\textbf{0.86}} & \rC{\underline{2.94}} & \rC{3.52} & \rC{3.28} & \rC{0.48} & \rC{12.70} & \rC{\underline{85.21}} & \rC{\textbf{0.85}} & \rC{\underline{3.11}} & \rC{3.51} & \rC{3.29} & \rC{0.48} & \rC{12.81} \\
   RETFound (In-Domain) & - & \rC{84.57} & \rC{\underline{0.85}} & \rC{3.10} & \rC{3.51} & \rC{3.33} & \rC{0.48} & \rC{13.89} & \rC{80.36} & \rC{0.80} & \rC{3.12} & \rC{3.53} & \rC{3.42} & \rC{0.48} & \rC{13.99} \\
   \hline
   \multicolumn{16}{c}{Training From Scratch for Independent Learning}\\
   \hline
   DenseNet-121 & - & 64.50 & 0.64 & 3.97 & 3.57 & 3.44 & 0.49 & 14.96 & 63.01 & 0.62 & 3.95 & 3.57 & 3.45 & 0.49 & 14.98 \\
   DINOv2 ViT-B/14 & - & 61.13 & 0.60 & 5.43 & 3.62 & 3.45 & 0.49 & 15.94 & 60.89 & 0.60 & 5.34 & 3.62 & 3.45 & 0.49 & 15.90 \\
   RETFound & - & 54.67 & 0.48 & 6.47 & 3.64 & 3.46 & 0.49 & 16.10 & 54.48 & 0.49 & 6.35 & 3.63 & 3.46 & 0.49 & 16.11 \\
   \hline
   \multicolumn{16}{c}{Training with LoRA for Independent Learning}\\
   \hline
   DenseNet-121 & - & 81.93 & 0.82 & 3.37 & 3.53 & 3.35 & 0.48 & 13.64 & 81.21 & \underline{0.81} & 3.40 & 3.54 & 3.36 & 0.49 & 13.84 \\
   DINOv2 ViT-B/14 & - & \underline{85.96} & \textbf{0.86} & \textbf{2.88} & 3.51 & 3.29 & 0.49 & \underline{12.66} & \textbf{85.35} & \textbf{0.85} & \textbf{2.96} & 3.53 & 3.29 & 0.49 & 12.73 \\
   RETFound (In-Domain) & - & 83.05 & 0.83 & 3.55 & 3.55 & 3.32 & 0.48 & 15.52 & 78.86 & 0.79 & 3.84 & 3.55 & 3.37 & 0.48 & 15.46 \\
   RetiZero (In-Domain) & - & 83.54 & 0.83 & 3.13 & 3.52 & 3.34 & 0.48 & 14.30 & 76.06 & 0.76 & 3.20 & 3.53 & 3.36 & 0.49 & 14.33 \\
   \hline
   \hline
   \multicolumn{16}{c}{Multi-task Supervised Fine-tuning}\\
   \hline
   DenseNet-121 & CAGrad & \rC{71.43} & \rC{0.71} & \rC{3.48} & \rC{3.52} & 3.38 & \rC{0.49} & \rC{13.71} & \rC{71.14} & \rC{0.71} & \rC{3.49} & \rC{3.53} & 3.37 & 0.50 & \rC{13.86} \\
   DenseNet-121 & PCGrad & 74.72 & 0.75 & 3.45 & 3.55 & 3.37 & 0.49 & 14.27 & 72.01 & 0.72 & 3.45 & 3.54 & 3.39 & 0.49 & 14.18 \\
   DINOv2 ViT-B/14 & CAGrad & 78.95 & 0.79 & 3.17 & 3.52 & 3.30 & 0.49 & 12.72 & 79.25 & 0.79 & 3.14 & 3.55 & 3.31 & 0.49 & 12.75 \\
   DINOv2 ViT-B/14 & PCGrad & 80.94 & 0.81 & 3.09 & 3.51 & 3.34 & 0.49 & 12.81 & 80.44 & 0.80 & 3.15 & 3.52 & 3.32 & 0.49 & 12.89 \\
   RETFound (In-Domain) & CAGrad & 78.31 & 0.78 & 3.17 & 3.51 & 3.31 & 0.49 & 13.96 & 75.61 & 0.76 & 3.27 & 3.52 & 3.33 & 0.49 & 14.01 \\
   RETFound (In-Domain) & PCGrad & 78.69 & 0.79 & 3.17 & 3.52 & 3.32 & 0.51 & 13.83 & 76.16 & 0.76 & 3.28 & 3.53 & 3.36 & 0.51 & 14.11 \\
   \hline
   \multicolumn{16}{c}{Multi-task Learning From Scratch}\\
   \hline
   DenseNet-121 & CAGrad & 60.08 & 0.58 & 4.28 & 3.56 & 3.43 & 0.48 & 14.91 & 59.64 & 0.58 & 4.22 & 3.57 & 3.43 & 0.48 & 14.90 \\
   DenseNet-121 & PCGrad & 61.22 & 0.60 & 4.38 & 3.57 & 3.44 & 0.48 & 15.00 & 60.35 & 0.59 & 4.33 & 3.57 & 3.44 & 0.49 & 14.97 \\
   DINOv2 ViT-B/14 & CAGrad & 57.20 & 0.54 & 5.51 & 3.62 & 3.46 & 0.49 & 15.65 & 56.96 & 0.54 & 5.34 & 3.61 & 3.45 & 0.49 & 15.60 \\
   DINOv2 ViT-B/14 & PCGrad & 57.90 & 0.56 & 5.49 & 3.61 & 3.45 & 0.49 & 15.63 & 56.59 & 0.54 & 5.36 & 3.61 & 3.45 & 0.49 & 15.63 \\
   RETFound & CAGrad & 53.29 & 0.52 & 5.96 & 3.64 & 3.46 & 0.49 & 15.84 & 52.99 & 0.53 & 5.82 & 3.63 & 3.46 & 0.49 & 15.76 \\
   RETFound & PCGrad & 55.71 & 0.52 & 5.96 & 3.64 & 3.46 & 0.49 & 15.84 & 54.64 & 0.48 & 5.79 & 3.63 & 3.46 & 0.49 & 15.76 \\
   \hline
   \multicolumn{16}{c}{Multi-task Learning with LoRA}\\
   \hline
   DenseNet-121 & CAGrad & \rC{64.72} & \rC{0.63} & \rC{3.65} & \rC{3.54} & \rC{3.38} & \rC{0.48} & \rC{13.67} & \rC{65.35} & \rC{0.64} & \rC{3.61} & \rC{3.55} & \rC{3.40} & \rC{0.48} & \rC{13.73} \\
   DenseNet-121 & PCGrad & \rC{62.84} & \rC{0.60} & \rC{3.60} & \rC{3.53} & \rC{3.39} & \rC{0.48} & \rC{13.70} & \rC{62.33} & \rC{0.59} & \rC{3.59} & \rC{3.54} & \rC{3.39} & \rC{0.48} & \rC{13.85} \\
   DINOv2 ViT-B/14 & CAGrad & \rC{79.13} & \rC{0.79} & \rC{3.17} & \rC{3.52} & \rC{3.30} & \rC{0.49} & \rC{\textbf{12.63}} & \rC{78.17} & \rC{0.78} & \rC{3.20} & \rC{3.52} & \rC{3.30} & \rC{0.49} & \rC{\underline{12.69}} \\
   DINOv2 ViT-B/14 & PCGrad & \rC{78.72} & \rC{0.78} & \rC{3.19} & \rC{3.51} & \rC{3.30} & \rC{0.49} & \rC{\underline{12.66}} & \rC{77.71} & \rC{0.78} & \rC{3.25} & \rC{3.51} & \rC{3.31} & \rC{0.49} & \rC{\textbf{12.62}} \\
   RETFound (In-Domain) & CAGrad & \rC{66.27} & \rC{0.65} & \rC{4.00} & \rC{3.59} & \rC{3.41} & \rC{0.50} & \rC{14.81} & \rC{64.72} & \rC{0.64} & \rC{4.15} & \rC{3.61} & \rC{3.44} & \rC{0.50} & \rC{15.03} \\
   RETFound (In-Domain) & PCGrad & \rC{63.95} & \rC{0.62} & \rC{3.99} & \rC{3.57} & \rC{3.44} & \rC{0.49} & \rC{15.02} & \rC{63.02} & \rC{0.62} & \rC{4.01} & \rC{3.58} & \rC{3.44} & \rC{0.49} & \rC{15.10} \\
   RetiZero (In-Domain) & CAGrad & 74.62 & 0.74 & 3.43 & 3.52 & 3.35 & 0.49 & 14.01 & 73.70 & 0.74 & 3.52 & 3.53 & 3.37 & 0.49 & 14.15 \\
   RetiZero (In-Domain) & PCGrad & 75.72 & 0.75 & 3.35 & \rC{3.51} & 3.33 & 0.49 & 13.85 & 73.27 & 0.73 & 3.37 & 3.52 & 3.35 & 0.49 & 14.09 \\
   \hline
  \end{tabular}
  }
  }
 \label{tab:UKBB}
\end{table}

\subsection{In-Domain Medical VFMs versus General VFMs}
Although RETFound \citep{zhou2023foundation} is an in-domain VFM \rB{pre-trained on about 0.9 million color fundus photographs}, \rC{it was not more accurate than DINOv2 ViT-B/14 for sex, age or SBP under any adaptation strategy. In the seven comparisons under the same strategy (LP, SFT and LoRA under independent learning; SFT and LoRA under MTL with either algorithm), its sex accuracy was $0.6$ to $14.8$ points lower and its SBP MAE $1.0$ to $2.9$ mmHg higher. RetiZero \citep{wang2025enhancing}, adapted with LoRA, was $2.4$ to $4.5$ points below DINOv2 ViT-B/14 in sex accuracy.}
DINOv2 ViT-B/14 \rC{with LoRA under independent learning had the lowest age MAE of all configurations ($2.88$ years).}
\rB{This comparison covers one modality, six targets and two in-domain models; RETFound was adapted with our protocol rather than its own\rC{, and DINOv2 ViT-B/14 received larger input images than the other models (Section~\ref{sec:method_mtl})}; Section~\ref{sec:disc_medical} gives a balanced discussion of generalist and specialist FMs.}

\rE{On the right-eye images (right half of Table~\ref{tab:UKBB}), which were not used for training, \rC{sex accuracy was lower than on the left-eye images in 30 of the 33 rows, by $1.3$ points on average over all rows. The largest decrease was $7.5$ points (RetiZero with LoRA), and the MAE of each regression target changed by less than $0.07$ on average}. Results for DINOv3 \citep{simeoni2025dinov3} are given in Section~XIV of the SM.}

\rB{\section{Discussion}\label{sec:discussion}

\subsection{Why do some VFMs transfer better than others?}\label{sec:disc_why}
% compact list (no extra space between items) to keep the main text at 35 pages
{\setlength{\leftmargini}{1em}
\begin{itemize}\setlength{\itemsep}{0pt}\setlength{\parskip}{0pt}
\item \emph{Architecture versus pre-training strategy.} The large advantage of ViTs under linear probing is a property of frozen features: once fine-tuned, the best CNN of each dataset was within $1.4$ accuracy points of DINOv2 ViT-B/14 on average and ahead of it on seven datasets, as also found by Hosseinzadeh Taher \etal\ \citep{taher2025benchmarking}. Because most ViT checkpoints also differ from the CNNs in pre-training strategy (self-supervision, image--text alignment, or supervised training on larger datasets), the frozen-feature gap cannot be attributed to the architecture alone.
\item \emph{Local texture versus global context.} The Grad-CAM maps of the CNNs concentrate on local patches, whereas those of the ViTs are spatially dispersed (Section~\ref{sec:further}), and the two families converge after fine-tuning. Both observations are compatible with a reliance of MIC on local texture and intensity cues, which our experiments do not test directly. Under LP, the advantage of the best ViT over the best CNN was largest on the three dermatology datasets ($5.9$ to $12.5$ points) and below one point on RetinaMNIST, BreastMNIST, ChestMNIST and fundus (Table~24 of the SM).
\item \emph{Dataset size and domain shift.} The benefit of fine-tuning grew with the training-set size for ViTs and was absent for DINOv2 below 2,000 images ($-2.0$ points on average), whereas the CNNs gained $4.7$ points on average on these datasets. Modality and dataset size are confounded in our collections: all fundus, mammography, ultrasound and clinical-photograph datasets have fewer than 2,000 training images, so the two factors cannot be separated in general. Dermoscopy is the only modality with datasets below and above this size; there, fine-tuning DINOv2 ViT-B/14 gained $1.8$ points on skinl\_derm (413 training images) and $7.5$ points on DermaMNIST (7,007).
\item \emph{Class imbalance.} Under LP, the difference between the two families was larger in Kappa ($6.7$ points) than in accuracy ($4.1$), and the mean minority-class recall was $42.6$ to $52.0\%$ for the CNNs and $51.3$ to $62.4\%$ for the ViTs other than SAM ViT-B/16 (Table~28 of the SM). After fine-tuning, the difference in Kappa shrank to $1.5$ points, but the gap between accuracy and Kappa of DINOv2 ViT-B/14 still exceeded 25 points on glaucoma, the two mammography datasets and ChestMNIST (Section~\ref{sec:imbalance}).
\item \emph{Scale.} The larger DINOv2 model was more accurate than the smaller one by $2.1$ points under LP and by $1.4$ points after fine-tuning, a difference that remained significant after adjustment for multiple comparisons under LP only. DINOv2, which was pre-trained on a much larger dataset than DINO, was more accurate than DINO after fine-tuning but not with frozen features when both were run at the same input resolution (Section~\ref{sec:grouped}).
\end{itemize}}

\subsection{Implications for training VFMs for medical imaging}\label{sec:disc_training}
Three observations are relevant here. First, the two segmentation-pre-trained encoders, SAM and MedSAM, had the two lowest mean accuracies among the 18 models under both LP and SFT, whereas the models pre-trained with an image-level objective (supervised, image--text or self-supervised) transferred well; this suggests that a medical VFM intended for classification should include an image-level objective. Second, medical pre-training helped mainly the frozen features: MedSAM exceeded SAM by $2.0$ accuracy points under LP and by $0.7$ after fine-tuning, and BiomedCLIP exceeded the OpenAI CLIP encoder of the same architecture by $1.6$ points under LP ($p=0.053$) but trailed it by $1.4$ points after fine-tuning (Section~\ref{sec:disc_medical}). Third, in the study of Zhou \etal\ \citep{zhou2025generalist} the most accurate model on average was RETFound-DINOv2, which continues the pre-training of a general VFM on retinal images, and DINOv2 ViT-B/14 was the most accurate model in our benchmark; continued pre-training of a strong general VFM on medical data therefore appears to be a promising route.

\subsection{General-domain versus medical-specific FMs}\label{sec:disc_medical}
Our own evidence on this comparison comes from UKBB, where \rC{the retinal FMs RETFound and RetiZero were not more accurate than DINOv2 ViT-B/14 under any adaptation strategy (Section~\ref{exp:mtl})}, and from the image encoders of BiomedCLIP and MedSAM evaluated with our pipeline on the 20 datasets (Table~31 of the SM). BiomedCLIP reached a higher LP accuracy than the OpenAI CLIP encoder of the same architecture ($78.1\%$ versus $76.5\%$, $p=0.053$) but a lower SFT accuracy ($80.2\%$ versus $81.6\%$, $p=0.048$); MedSAM improved on SAM under LP ($61.9\%$ versus $59.9\%$, $p=0.006$) but remained far below the classification-oriented VFMs; and neither medical FM exceeded the best non-medical VFM of a dataset on more than four of the 20 datasets. The literature is mixed (Section~\ref{sec:related}): the specialist RETFound-DINOv2 was the most accurate model on average for ocular disease detection and oculomics, ahead of DINOv2 and DINOv3 \citep{zhou2025generalist}; several ophthalmic FMs were similar on internal data but differed in external generalization \citep{zou2026retbench,zou2025fusionfm}; and frozen DINOv3 was competitive with BiomedCLIP on several classification tasks but inferior on whole-slide pathology, electron microscopy and PET \citep{liu2025dinov3medical}. Taken together, the evidence gives a conditional answer: in our experiments, which cover 2D image classification with adaptation on the target data, the best general-domain VFM was on average at least as accurate as the medical FMs evaluated, whereas the cited studies include tasks on which a specialist model was more accurate \citep{zhou2025generalist} or a general VFM fell behind \citep{liu2025dinov3medical}. The two choices are not exclusive, since RETFound-DINOv2 is itself initialized from a general VFM.

\subsection{Clinical relevance and deployment risks}\label{sec:clinical}
Discriminative performance on a held-out split is only one requirement for clinical use; three risks follow from our analyses. First, minority-class failure: on the imbalanced datasets the accuracy--Kappa gap shows that much of the accuracy comes from the majority class, so a model may appear accurate while missing the clinically relevant class. Second, calibration: fine-tuned networks tend to be over-confident \citep{guo2017calibration}; in our benchmark fine-tuning raised the expected calibration error of all 16 models (Section~\ref{sec:imbalance}). Third, distribution shift: our test splits mostly share the distribution of the training splits, so the results do not capture the drop caused by scanner, protocol or population shifts, nor out-of-distribution inputs that a classifier silently misclassifies \citep{wei2025finegrained}; the left-to-right-eye generalization on UKBB is our only cross-distribution test. The Grad-CAM maps add a fourth caution: both CNNs and ViTs occasionally attend to anatomically irrelevant regions, so high accuracy does not imply clinically meaningful evidence. Before deployment we therefore recommend class-balanced evaluation, post-hoc calibration, external validation at another institution, and an abstention or out-of-distribution detection mechanism.

\subsection{Limitations}\label{sec:limitations}
First, the supervised benchmark uses curated, standardized $224\times224$ datasets, which permit a controlled comparison of 16 models but are lighter, cleaner and lower-resolution than clinical data; rankings may change on high-resolution, heterogeneous images, and the UKBB cohort is the only real-world dataset in the study. Second, the models differ in several factors at once (input resolution of DINOv2 and SAM, patch size, pre-training data), which the grouped analysis mitigates but does not remove; a $224\times224$ control for DINOv2 ViT-B/14 showed that its input resolution affects frozen but not fine-tuned features (Section~\ref{sec:grouped}). Third, the SSL and MTL studies are exploratory: the SSL study covers one algorithm (pseudo-labeling), two backbones and nine datasets, and the MTL study covers one cohort (UKBB), four backbones and two MTL algorithms. Fourth, on the 20 datasets only two medical FMs, BiomedCLIP and MedSAM, were evaluated with our pipeline, and the multi-task study did not include RETFound-DINOv2, the most accurate model in \citep{zhou2025generalist}. Fifth, we did not evaluate robustness to distribution shift or out-of-distribution detection.}

\section{Conclusion}
We conducted a \rC{systematic} benchmark of 16 non-medical VFMs, CNNs and ViTs, for MIC under SFT, SSL and MTL.
\rC{On the curated 2D classification datasets of this benchmark, VFMs pre-trained on natural images transferred well to medical images, with the caveats of Section~\ref{sec:discussion}.}

\subsection{Practical guidelines}
We propose the following recommendations for deploying VFMs in MIC.
\begin{itemize}\emergencystretch=1.5em
    \item[] \rA{\textit{General recommendations}}
    \item[(1)] \textbf{Fine-tuning Strategy}: SFT generally outperforms LP\rA{, with gains that grow with the size of the labeled dataset}.
    \item[(2)] \textbf{Pre-training Targets}: \rB{For frozen features the pre-training objective matters: segmentation pre-training (SAM) transfers poorly, whereas self-supervised and supervised pre-training on the same data differ little; the objective matters little once the encoder is fine-tuned}.
    \item[(3)] \textbf{Model Architecture}: Under LP, ViTs consistently outperform CNNs; under SFT the gap is \rC{about one accuracy point}. \rC{DINOv2 ViT-B/14} is a strong initial candidate in both settings.
    \item[(4)] \textbf{Learning Rate Selection}: For SFT with AdamW, use an encoder learning rate of $10^{-5}$ to $10^{-6}$ for ViTs and $10^{-3}$ to $10^{-4}$ for CNNs.
    \item[(5)] \textbf{Image Preprocessing}: When small images must match the model input size, interpolation is more effective than zero-padding.
    \item[] \rA{\textit{Scenario-specific recommendations}}
    \item[(6)] \textbf{\rA{Small-sample and} Limited Label Settings}: \rA{With fewer than about 2,000 labeled images, LP on DINOv2 ViT-B/14 was more accurate than SFT on five of nine datasets and by $2.0$ points on average, so it is a cheap first choice; CNNs gained $4.7$ points from fine-tuning on these datasets and should be fine-tuned.}
    \item[(7)] \textbf{Semi-Supervised Learning}: With scarce labels and abundant unlabeled data, \rC{pseudo-labeling} on a fine-tuned or LoRA-adapted VFM such as DINOv2 ViT-B/14 \rA{is, in most settings, more accurate than the same strategy with labeled data alone}\rC{; because \rA{it favors the frequent classes}, its benefit should be confirmed \rA{with a class-balanced metric} on a labeled validation set}.
    \item[(8)] \textbf{\rA{Multi-target} Prediction Tasks}: For \rC{several clinical indices of different scales}, as in UKBB, \rC{SFT and LoRA on DINOv2 ViT-B/14 were equally accurate and well ahead of LP; report the error of a trivial predictor for each target, since for HbA1c, BMI and glucose no model reduced it by more than about $5\%$}.
    \item[(9)] \textbf{Domain-Specific Models}: \rC{On UKBB, the in-domain retinal FMs were not more accurate than DINOv2 ViT-B/14 under any adaptation strategy; the choice depends on the modality, the task and the labeled data available (Section~\ref{sec:disc_medical})}.
    \item[(10)] \textbf{Multi-Task Learning}: \rC{On UKBB, one multi-task model (SFT or LoRA on DINOv2 ViT-B/14) reached the errors of independently trained models for SBP, HbA1c, BMI and glucose, with a sex accuracy 5 to 7 points lower and an age MAE up to $0.3$ years higher}.
    \item[(11)] \rB{\textbf{Imbalanced Datasets}: Fine-tune rather than probe, which raised the balanced accuracy and minority-class recall of every model; report Kappa, F1 or balanced accuracy and minority-class recall in addition to accuracy; calibrate the model before deployment, because fine-tuning also raised its calibration error; and consider re-balancing or representation-level remedies \citep{yang2026revisiting}, since the choice of backbone does not resolve imbalance once the encoder is fine-tuned.}
\end{itemize}

\subsection{Open challenges}
Many challenges to the clinical adoption of FMs persist, including data bias, scale, privacy and evaluation gaps \citep{jiao2025foundation}.
\rE{Promising directions include ensembles that balance performance across classes, federated learning with pre-trained backbones for privacy-restricted settings, and multi-modal integration through vision–language models.}
Transferred VFMs also remain hard to interpret, and algorithms developed for from-scratch training remain underexplored with pre-trained models: \rC{pseudo-labeling gave modest gains in accuracy, and multi-task training was less accurate than independent training for sex and age,} so more principled transfer strategies are needed.

\section{CRediT authorship contribution statement}
\textbf{Fuping Wu:} Conceptualization, Data curation, Formal analysis, Methodology, Project administration, Validation, Visualization, Writing – original draft;
\textbf{Xi Jia:} Conceptualization, Formal analysis, Writing – review \& editing;
\textbf{Rima Mustafa:} Data curation, Formal analysis, Writing – review \& editing;
\textbf{Mateusz C Florkow:} Formal analysis, Methodology, Writing – review \& editing;
\textbf{Tobias H Dovmark:} Formal analysis, Writing – review \& editing;
\textbf{Jiahua Li:} Formal analysis, Software, Validation, Writing – review \& editing;
\textbf{David Preiss:} Formal analysis, Writing – review \& editing;
\textbf{Katherine R Bull:} Formal analysis, Writing – review \& editing;
\textbf{Jemma C Hopewell:} Formal analysis, Writing – review \& editing;
\textbf{Joanna MM Howson:} Conceptualization, Formal analysis, Writing – review \& editing;
\textbf{Thomas E. Nichols:} Conceptualization, Formal analysis, Supervision, Writing – review \& editing;
\textbf{Bartlomiej W Papiez:} Conceptualization, Formal analysis, Funding acquisition, Resources, Supervision, Writing – original draft.

\rE{\section{Declarations}}
\textbf{Acknowledgement.} This work was supported by funding from Novo Nordisk.

\rE{\textbf{Data availability.} The MedMNIST and MedIMeta datasets used in this study are publicly available; the authors are not permitted to share the UK Biobank data.}

\rE{\textbf{Declaration of generative AI and AI-assisted technologies in the writing process.} During the preparation of this work the authors used Claude Opus 5.5 (Anthropic) to check grammar, spelling and formatting. After using this tool, the authors reviewed and edited the content as needed and take full responsibility for the content of the publication.}

\bibliographystyle{elsarticle-num}
\bibliography{refs_revised}

%% ===================== Supplementary Material =====================
\clearpage
% the SM was laid out for the two-column 5p page (text width 522pt), so use that page here
\setlength{\textwidth}{522pt}
\setlength{\oddsidemargin}{\dimexpr(\paperwidth-522pt)/2-1in\relax}
\setlength{\evensidemargin}{\oddsidemargin}
\setlength{\columnsep}{18pt}
\linespread{1}\selectfont
\sloppy\emergencystretch=1.5em % narrow SM columns: avoid lines running into the margin
\setcounter{section}{0}\setcounter{subsection}{0}\setcounter{table}{0}\setcounter{figure}{0}\setcounter{equation}{0}
\renewcommand{\thesection}{\Roman{section}}
\twocolumn[\begin{center}{\Large\bfseries Supplementary Material}\end{center}\vspace{1em}]

In this supplementary material (SM), we provide (I) the details of the evaluated models; \rE{(II) the details of the datasets; (III) the workflow of the three learning paradigms;} (IV) the distributions of the six indices of the UK Biobank (UKBB) data; (V) the performance change with different learning rates \rC{and the selected learning rates}; (VI) the detailed supervised fine-tuning (SFT) and linear-probing (LP) results of all models on each dataset of MedMNIST and MedIMeta; \rC{(VII) the dataset-level comparison of the best CNN and the best ViT and the mean ranks of all models;} \rB{(VIII) the grouped analysis of architecture, pre-training objective and scale, including the DINOv2 control experiment at $224\times224$;} (IX) the performance disparity across classes \rB{and the minority-class and calibration analysis}; (X) the GradCAM maps; \rE{(XI) the comparison of training pipelines with Doerrich \etal\ \cite{doerrich2024rethinking};} (XII) the plots of the average accuracy across datasets for varying image sizes; (XIII) the comparison plots of the semi-supervised experiments \rA{and the pseudo-label analysis}; (XIV) the performance of DINOv3 on retinal images from UKBB; \rC{(XV) the evaluation of medical FMs under our pipeline; and (XVI) the iteration budget of the supervised benchmark}.

\section{Details of the Evaluated Models} \label{appendix:models}
Table \ref{tab:model details} provides the details of the 16 models used in this work, including the number of model parameters, the task categories and the data used during their pre-training, \rB{the input resolution at which each released checkpoint was evaluated,} and their sources.

\begin{savenotes}
\begin{table*}[h!]
  \centering
  \caption{Details of the 16 evaluated models. `\checkmark' means the model was also validated in the work of \cite{doerrich2024rethinking}. \rB{Input: side length of the square input image in pixels used in our experiments. The $224\times224$ dataset images were bilinearly upsampled to $518\times518$ for the two DINOv2 models; SAM ViT-B/16, whose checkpoint was trained at $1024\times1024$, was run at $224\times224$ with its position embeddings resampled.}}\label{tab:model details}%
  {\scalebox{0.85}{
  \begin{tabular}{|l|c|c|c|c|c|}
  \hline
  \bfseries Model & \bfseries \tabincell{l}{Params\\ \quad (M)}  & \bfseries \tabincell{l}{Pre-train\\ \ Task} & \bfseries \tabincell{l}{Training\\ \quad Data} & \rB{\bfseries Input} & \bfseries Source\\
  \hline
   \multicolumn{6}{c}{CNN-based Models} \\
   \hline
   VGG16 (\checkmark) & $138.4$  & \tabincell{l}{\quad Image\\ classification} & ImageNet-1k & \rB{224} & \tabincell{l}{timm\footnote{
timm at Hugging Face: \url{https://huggingface.co/timm}} with identifier:\\ \textit{vgg16.tv\_in1k}}\\
   \hline

   DenseNet-121 (\checkmark)&8.0 &\tabincell{l}{\quad Image\\ classification} &ImageNet-1k & \rB{224} &\tabincell{l}{timm with identifier:\\ \textit{densenet121.ra\_in1k}}  \\
   \hline
    Inception-v3 &23.8  &\tabincell{l}{\quad Image\\ classification} & ImageNet-1k& \rB{224} & \tabincell{l}{timm with identifier:\\ \textit{inception\_v3.tv\_in1k}}\\
      \hline
      ResNet-18 (\checkmark)& 11.7 &\tabincell{l}{\quad Image\\ classification} &ImageNet-1k & \rB{224} & \tabincell{l}{timm with identifier:\\ \textit{resnet18.a1\_in1k}}\\
      \hline
      EfficientNet-B4 (\checkmark) &19.3 &\tabincell{l}{\quad Image\\ classification} &ImageNet-1k & \rB{224} &\tabincell{l}{timm with identifier:\\ \textit{efficientnet\_b4.ra2\_in1k}} \\
      \hline
          \rC{Inception-ResNet-v2} &55.8  &\tabincell{l}{\quad Image\\ classification} & ImageNet-1k& \rB{224} & \tabincell{l}{timm with identifier:\\ \textit{inception\_resnet\_v2.tf\_in1k}}\\
      \hline
         \multicolumn{6}{c}{Transformer-based Models} \\
   \hline
         ViT-B/16 (\checkmark)&86.6 &\tabincell{l}{\quad Image\\ classification} &\tabincell{l}{ImageNet-21k,\\ImageNet-1k} & \rB{224} &\tabincell{l}{timm with identifier:\\ \textit{vit\_base\_patch16\_224.}\\\textit{augreg2\_in21k\_ft\_in1k}} \\
      \hline

           CLIP ViT-B/16 (\checkmark)    &86.6 &\tabincell{l}{\quad Image\\ classification} &\tabincell{l}{LAION-2B\\ImageNet-1k\\ImageNet-12k} & \rB{224} &\tabincell{l}{timm with identifier:\\ \textit{vit\_base\_patch16\_clip\_224.}\\\textit{laion2b\_ft\_in12k\_in1k}} \\
                 \hline
              SAM-C ViT-B/16 &86.6 &\tabincell{l}{\quad Image\\ classification} &ImageNet-1k & \rB{224} &\tabincell{l}{timm with identifier:\\ \textit{vit\_base\_patch16\_224.}\\\textit{sam\_in1k}} \\
           \hline
                    SAM ViT-B/16 (\checkmark) &89.7 &\tabincell{l}{ Image\\ segmentation} &SA-1B & \rB{224} &\tabincell{l}{timm with identifier:\\ \textit{samvit\_base\_patch16.sa1b}} \\

      \hline
      
            EVA-02 ViT-B/14   &85.8  &\tabincell{l}{Feature\\ extraction} &ImageNet-22k & \rB{224} &\tabincell{l}{timm with identifier:\\ \textit{eva02\_base\_patch14\_224.}\\\textit{mim\_in22k}} \\
      \hline
             OpenAI ViT-B/16  & 86.6 &\tabincell{l}{ Feature\\ extraction} &\tabincell{l}{\rB{WIT-400M}\\ \rB{(image--text)}} & \rB{224} & \tabincell{l}{timm with identifier:\\ \textit{\rC{vit\_base\_patch16\_clip\_quickgelu\_224.}}\\\textit{openai}}\\
      \hline
              DINO ViT-B/16 (\checkmark) &85.8 &\tabincell{l}{ Feature\\ extraction} &ImageNet-1k & \rB{224} &\tabincell{l}{timm with identifier:\\ \textit{vit\_base\_patch16\_224.}\\\textit{dino}} \\
      \hline
              DINO ViT-S/16 &21.7 &\tabincell{l}{ Feature\\ extraction} &ImageNet-1k & \rB{224} &\tabincell{l}{timm with identifier:\\ \textit{vit\_small\_patch16\_224.}\\ \textit{dino}}  \\
      \hline
               DINOv2 ViT-B/14&86.6 &\tabincell{l}{ Feature\\ extraction} &LVD-142M & \rB{518} &\tabincell{l}{timm with identifier:\\ \textit{vit\_base\_patch14\_dinov2.}\\\textit{lvd142m}} \\
      \hline
              DINOv2 ViT-S/14 &22.1 &\tabincell{l}{ Feature\\ extraction} &LVD-142M & \rB{518} &\tabincell{l}{timm with identifier:\\ \textit{vit\_small\_patch14\_dinov2.}\\ \textit{lvd142m}} \\
      
      \hline

      %         MedSAM ViT-B/16&89.7 &\tabincell{l}{\quad Image\\ segmentation} &\tabincell{l}{ ImageNet-1k, \\ Medical image \\open source} & Github repository \footnote{\url{https://github.com/bowang-lab/MedSAM}} \\
      % \hline
  \end{tabular}}
  }
\end{table*}
\end{savenotes}

\newpage

\rE{\section{Details of the Datasets}\label{appendix:datasets}
Table~\ref{tab:data details} summarizes the 20 classification datasets (12 from MedMNIST and 8 from MedIMeta) and the UKBB cohort used in the main text.}

\begin{table*}[h!]
\centering
\caption{\rE{Summary of the datasets used in this study, including 12 datasets from MedMNIST, 8 from MedIMeta, and retinal fundus images from the UK Biobank (UKBB).}}\label{tab:data details}
  {\scalebox{0.9}{
  \begin{tabular}{lllrrr}
  \toprule
Dataset & Modality & Classes & \tabincell{l}{\# Training} &  \tabincell{l}{\# Validation} &  \tabincell{l}{\# Test}\\
        \midrule
\multicolumn{6}{l}{(a) Datasets from MedMNIST} \\
        \midrule
PathMNIST &	\tabincell{l}{Colon Pathology}&	Multi-Class (9)	&89,996 & 10,004 & 7,180 \\
ChestMNIST 	&\tabincell{l}{Chest X-Ray}&	Multi-Label (14) &		78,468 & 11,219 & 22,433\\
DermaMNIST &	Dermatoscope&	Multi-Class (7)	&	7,007 & 1,003& 2,005\\
OCTMNIST &	Retinal OCT&	Multi-Class (4)	&	97,477 & 10,832 & 1,000\\
PneumoniaMNIST &	Chest X-Ray&	Binary-Class (2)	&	4,708 & 524 & 624\\
RetinaMNIST &	\tabincell{l}{Fundus Camera}&	Ordinal Regression (5)	&	1,080 & 120 & 400\\
BreastMNIST &	\tabincell{l}{Breast Ultrasound}	&Binary-Class (2)	&	546 & 78 & 156\\
BloodMNIST &	\tabincell{l}{Blood Cell Microscope}&	Multi-Class (8)	&	11,959 &1,712& 3,421\\
TissueMNIST	&\tabincell{l}{Kidney Cortex Microscope}&	Multi-Class (8)	&	165,466 & 23,640 & 47,280\\
OrganAMNIST &	\tabincell{l}{Abdominal CT}&	Multi-Class (11)	&	34,561 & 6,491 & 17,778\\
OrganCMNIST &	\tabincell{l}{Abdominal CT}&	Multi-Class (11)	&	12,975 & 2,392 & 8,216\\
OrganSMNIST &	\tabincell{l}{Abdominal CT}&	Multi-Class (11)	&	13,932 & 2,452 & 8,827\\
\midrule
\multicolumn{6}{l}{(b) Datasets from MedIMeta} \\
        \midrule
aml &  Microscopy &  Multi-Class (15) & 12,855  & 1,836  & 3,674  \\
dr\_uwf  &  Retinal fundus & Ordinal Regression (5)  & 150  & 50  & 50  \\
fundus &  Retinal fundus & Binary-Class (2)  & 1,920  & 640  & 640  \\
glaucoma &  Retinal fundus & Binary-Class (2)  & 857  &  152 & 336  \\
mammo\_calc  & Mammography  & Binary-Class (2)  & 1,332  & 214  & 326  \\
mammo\_mass  & Mammography  &  Binary-Class (2) &  1,126 & 192  &  378 \\
skinl\_derm & Dermatoscopy  & Multi-Class (15)  &  413 & 203  &  395 \\
skinl\_photo &  Clinical skin photography & Multi-Class (15)  & 413  &  203 & 395  \\
        \midrule
        \multicolumn{6}{l}{(c) Retinal images from UKBB} \\
        \midrule
        Retinal images from UKBB & Retinal fundus & \tabincell{l}{ Binary-Class (2)\\\& Regression} & \rC{19,909} & \rC{3,318}  & \rC{9,955}\\
        \bottomrule
  \end{tabular}}
  }
\end{table*}

\begin{figure}[h!]
\begin{center}
  \includegraphics[width=0.95\linewidth]{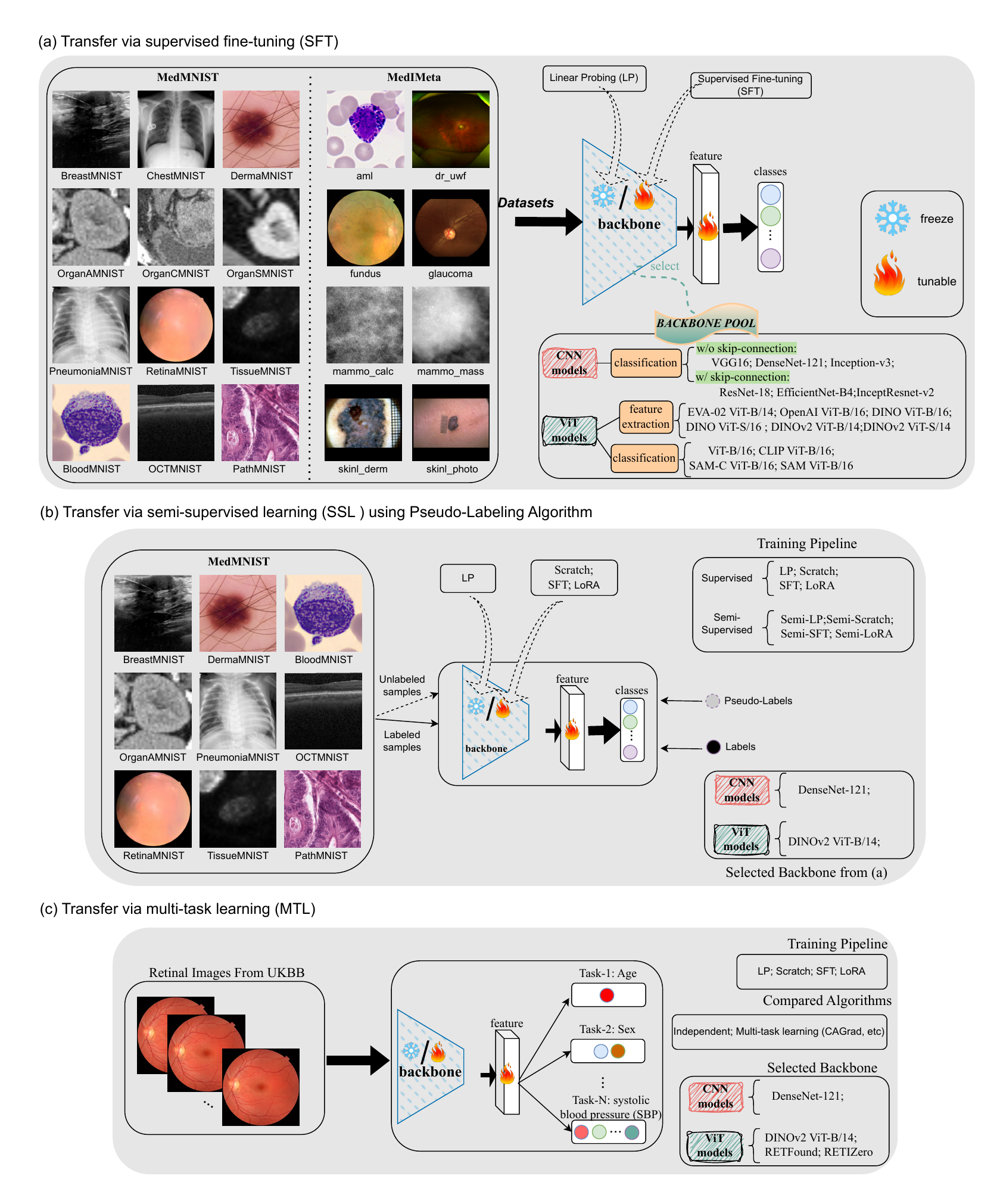}
  \caption{Overview of the experimental workflow.
  (a) Supervised fine-tuning (SFT) of multiple vision foundation models (VFMs) on 20 medical image classification datasets to assess cross-domain transferability.
(b) Semi-supervised learning (SSL) evaluation using representative backbones: DenseNet-121 and DINOv2 ViT-B/14.
(c) Multi-task learning (MTL) experiments on retinal fundus images from the UK Biobank.
Dataset specifications are summarized in Table \ref{tab:data details}.
  }
  \label{fig:framework}
  \end{center}
\end{figure}

\rE{\section{Workflow of the Three Learning Paradigms}\label{appendix:workflow}
Fig.~\ref{fig:framework} illustrates the workflow of the supervised, semi-supervised and multi-task experiments; the benchmark map of Fig.~1 in the main text summarizes the models, datasets, paradigms and analyses.}

\clearpage
\section{Histograms of Indices from UK Biobank Data}\label{appendix:ukbb}

\begin{figure}[h!]
  
  \includegraphics[width=1.0\linewidth]{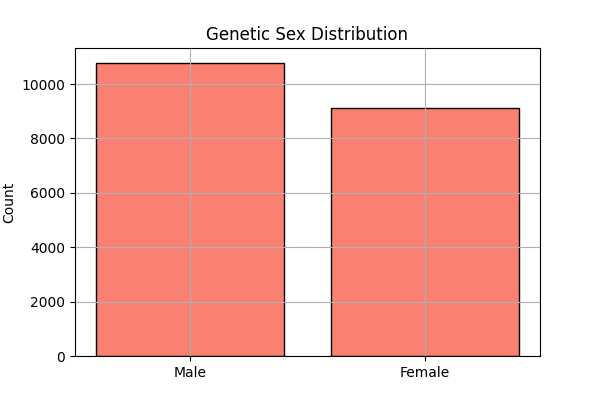}%
  \caption{Histogram of Genetic Sex.}\label{fig:sex}
\end{figure}

\begin{figure}[h!]

  \includegraphics[width=1.0\linewidth]{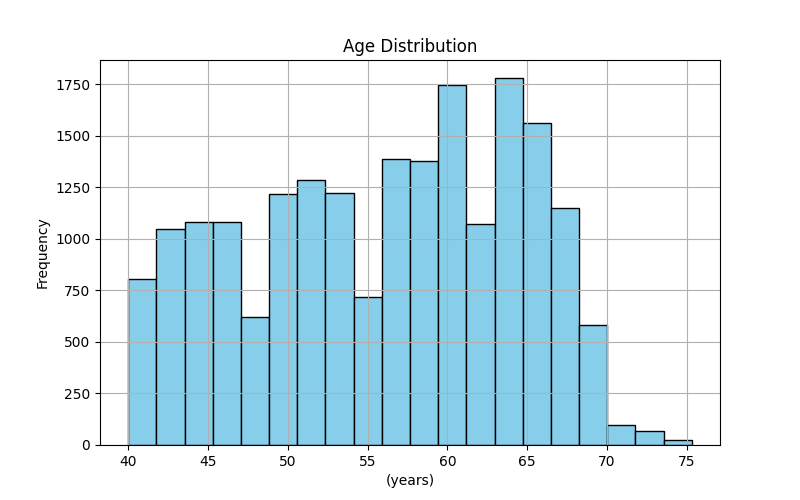}%
  \caption{Histogram of Age.} \label{fig:AGE}
\end{figure}

\begin{figure}[h!]
  \label{fig:BMI}
  
  \includegraphics[width=1.0\linewidth]{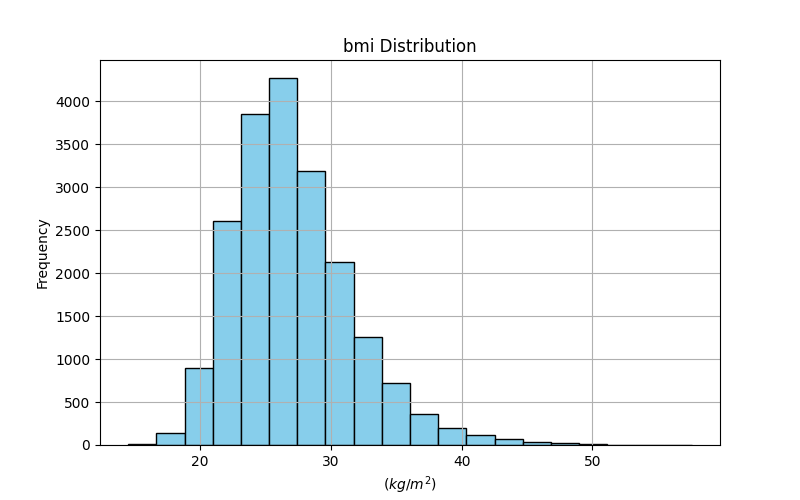}%
  \caption{Histogram of \rC{BMI}.}
\end{figure}

\begin{figure}[h!]
  \label{fig:glucose}
  
  \includegraphics[width=1.0\linewidth]{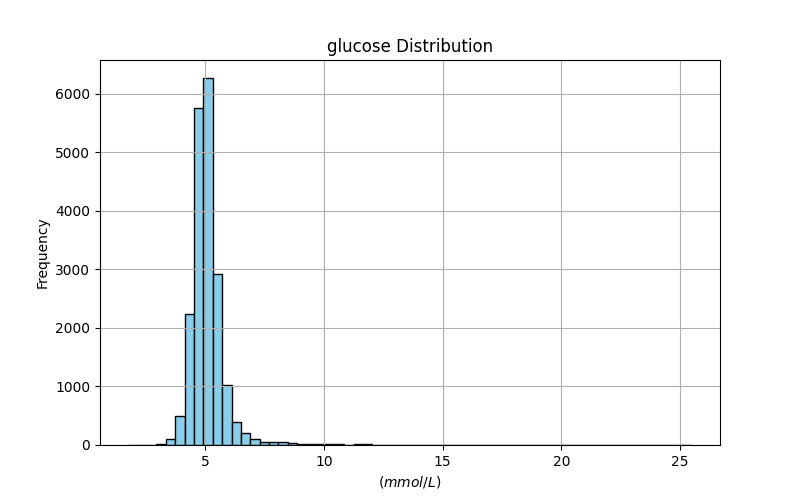}%
  \caption{Histogram of \rC{glucose}.}
\end{figure}

\begin{figure}[h!]
  \label{fig:HbA1c}
  
  \includegraphics[width=1.0\linewidth]{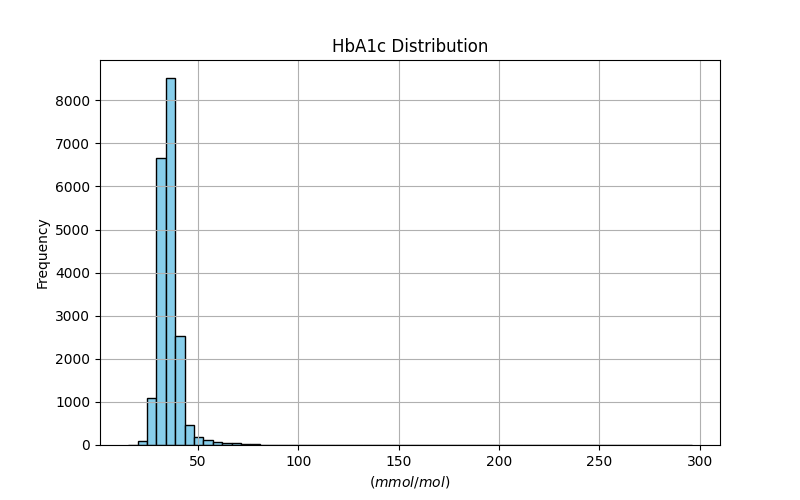}%
  \caption{Histogram of HbA1c.}
\end{figure}

\begin{figure}[h!]

  \includegraphics[width=1.0\linewidth]{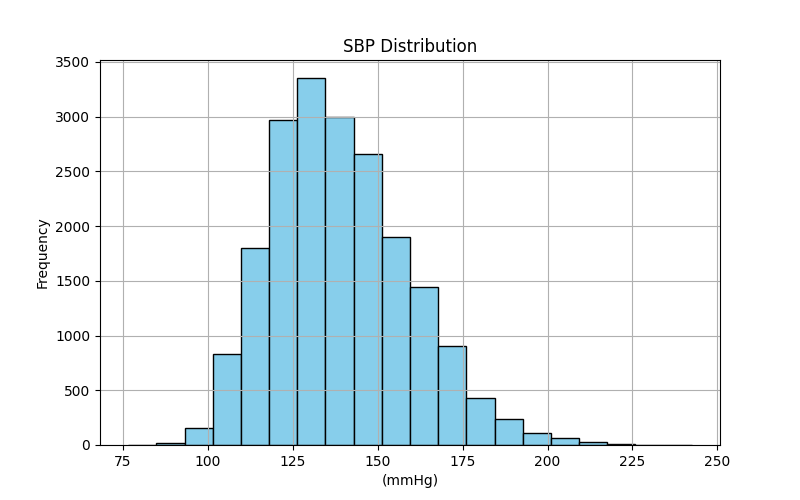}%
  \caption{Histogram of SBP.}\label{fig:SBP}
\end{figure}

Figs. \ref{fig:sex}-\ref{fig:SBP} illustrate the distributions of six indices from UK Biobank Data. \rC{The trivial predictor reported in Table~3 of the main text outputs the majority class for genetic sex ($54.2\%$ of the training and $54.0\%$ of the test participants) and the training-set median for each regression target. The training-set mean, median and standard deviation are $55.93$, $57.0$ and $8.30$ years for age; $35.67$, $35.0$ and $6.17$ mmol/mol for HbA1c; $27.11$, $26.5$ and $4.59$ kg/m$^2$ for BMI; $5.12$, $5.00$ and $0.94$ mmol/L for glucose; and $139.06$, $137.0$ and $20.25$ mmHg for SBP. A predictor that outputs the training-set mean instead has test MAEs of $7.15$, $3.74$, $3.50$, $0.50$ and $16.25$ in these units.}

\newpage
\clearpage
\section{Tuning Learning Rate for Foundation Models}\label{appendix:tuning lr}
\begin{figure}[h!]
 % Caption and label go in the first argument and the figure contents
 % go in the second argument

  \includegraphics[width=1.0\linewidth]{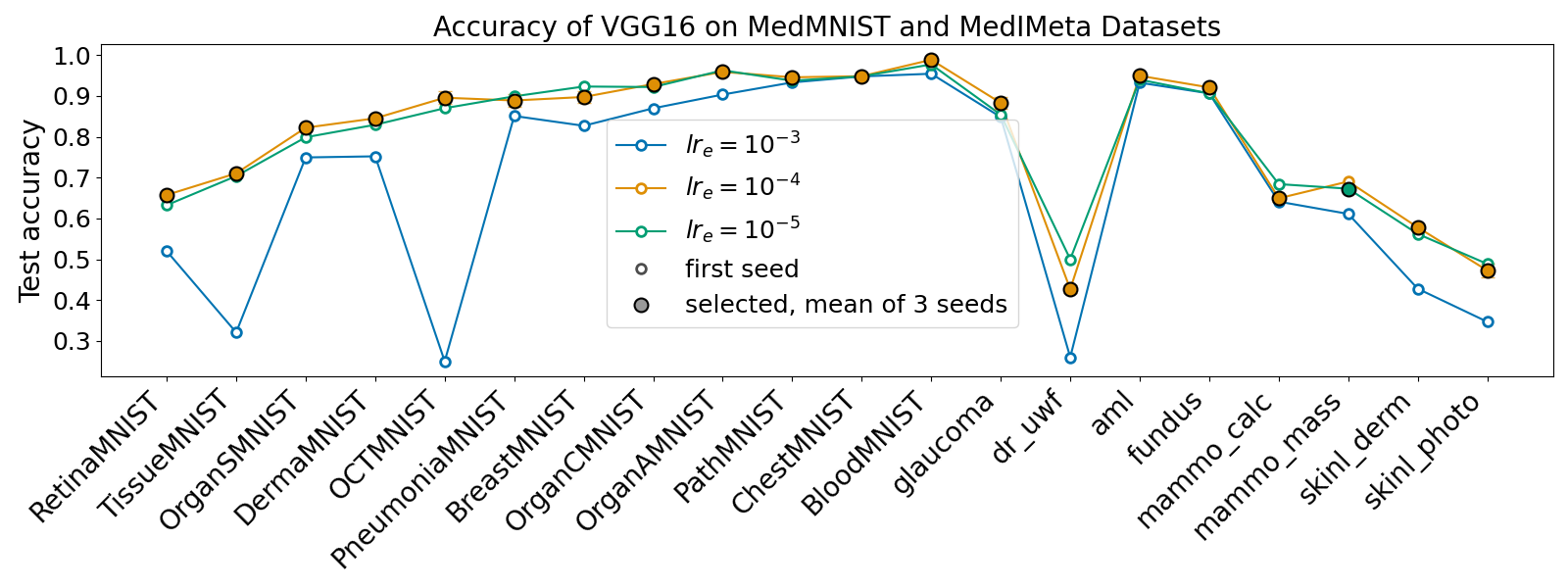}%
\caption{\rC{Test accuracy of VGG16 under SFT for each candidate encoder learning rate $lr_e\in\{10^{-3},10^{-4},10^{-5}\}$ on the 20 datasets. Open markers show the first seed. Filled markers with a black edge show the $lr_e$ selected on the validation accuracy of the first seed, as the mean over three seeds with the standard deviation as error bars.}}\label{fig:lr1}
\end{figure}

\begin{figure}[h!]
 % Caption and label go in the first argument and the figure contents
 % go in the second argument
  \label{fig:lr1b}

\includegraphics[width=1.0\linewidth]{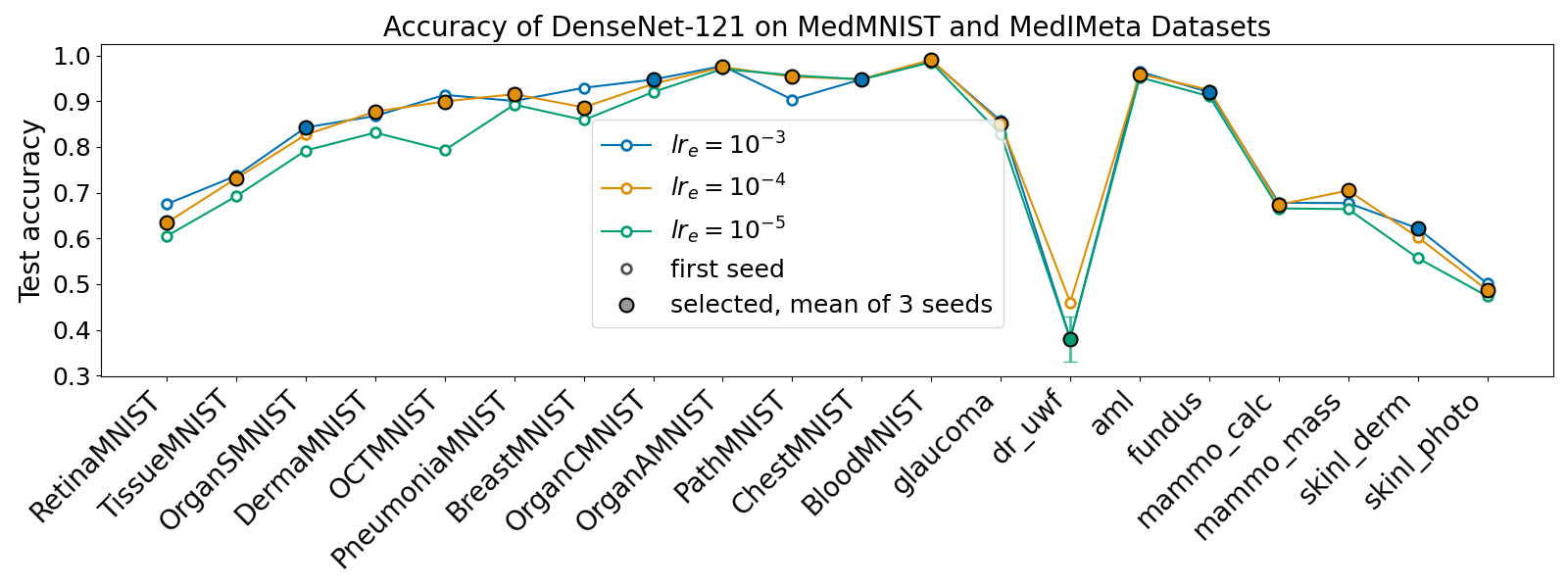}%
  \caption{\rC{Test accuracy of DenseNet-121 under SFT for each candidate encoder learning rate $lr_e\in\{10^{-3},10^{-4},10^{-5}\}$ on the 20 datasets. Open markers show the first seed. Filled markers with a black edge show the $lr_e$ selected on the validation accuracy of the first seed, as the mean over three seeds with the standard deviation as error bars.}}
\end{figure}

\begin{figure}[h!]
 % Caption and label go in the first argument and the figure contents
 % go in the second argument
  \label{fig:lr4}

\includegraphics[width=1.0\linewidth]{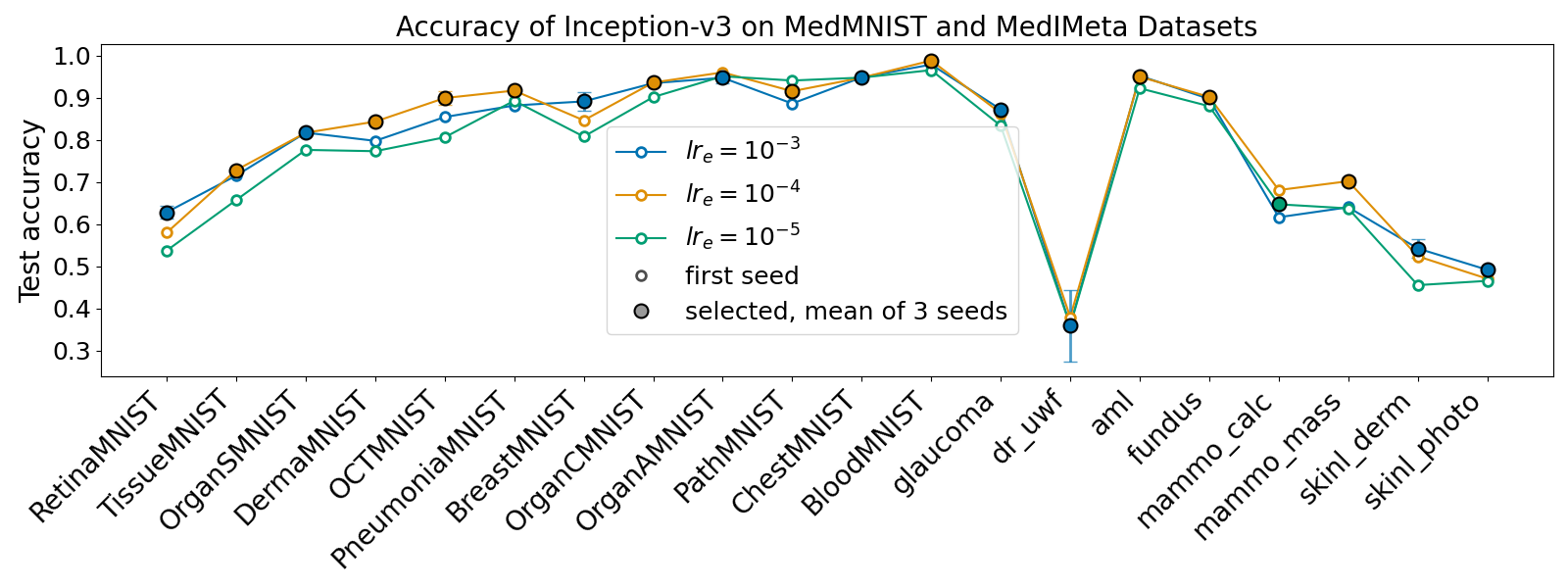}%
  \caption{\rC{Test accuracy of Inception-v3 under SFT for each candidate encoder learning rate $lr_e\in\{10^{-3},10^{-4},10^{-5}\}$ on the 20 datasets. Open markers show the first seed. Filled markers with a black edge show the $lr_e$ selected on the validation accuracy of the first seed, as the mean over three seeds with the standard deviation as error bars.}}
\end{figure}

\begin{figure}[h!]
 % Caption and label go in the first argument and the figure contents
 % go in the second argument
  \label{fig:lr3}

\includegraphics[width=1.0\linewidth]{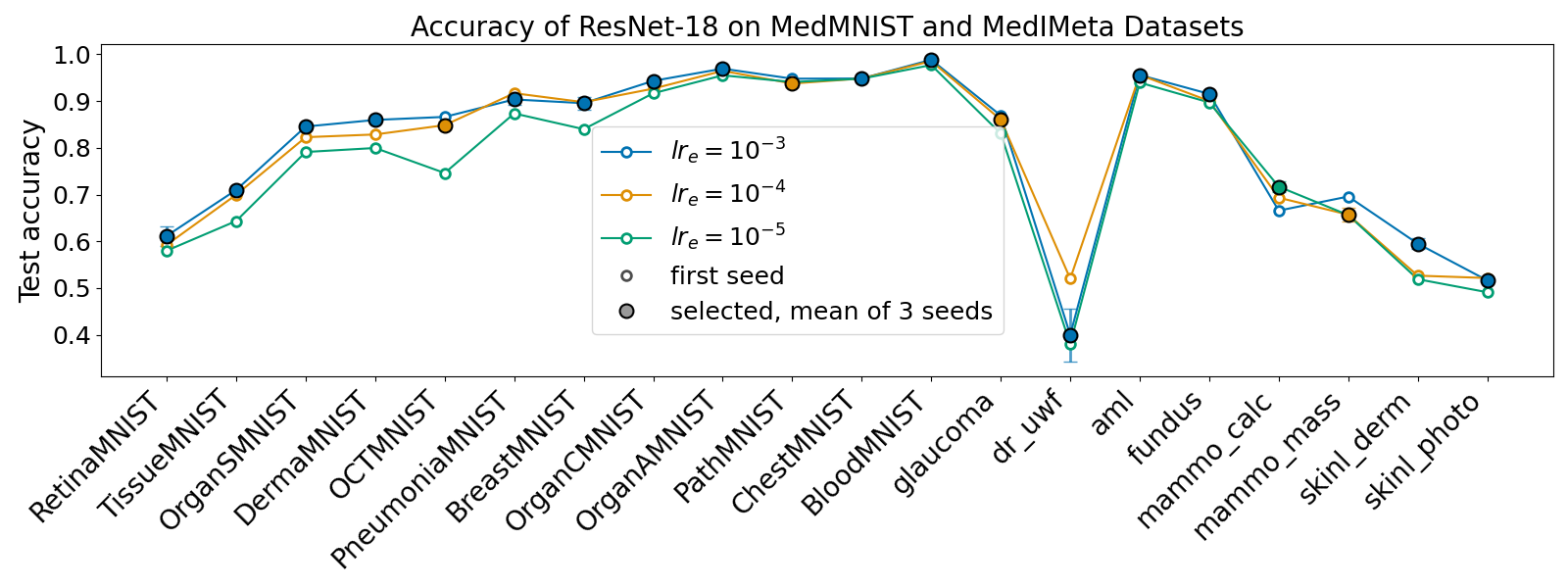}%
  \caption{\rC{Test accuracy of ResNet-18 under SFT for each candidate encoder learning rate $lr_e\in\{10^{-3},10^{-4},10^{-5}\}$ on the 20 datasets. Open markers show the first seed. Filled markers with a black edge show the $lr_e$ selected on the validation accuracy of the first seed, as the mean over three seeds with the standard deviation as error bars.}}

\end{figure}

\begin{figure}[h!]
 % Caption and label go in the first argument and the figure contents
 % go in the second argument
  \label{fig:lr5}

\includegraphics[width=1.0\linewidth]{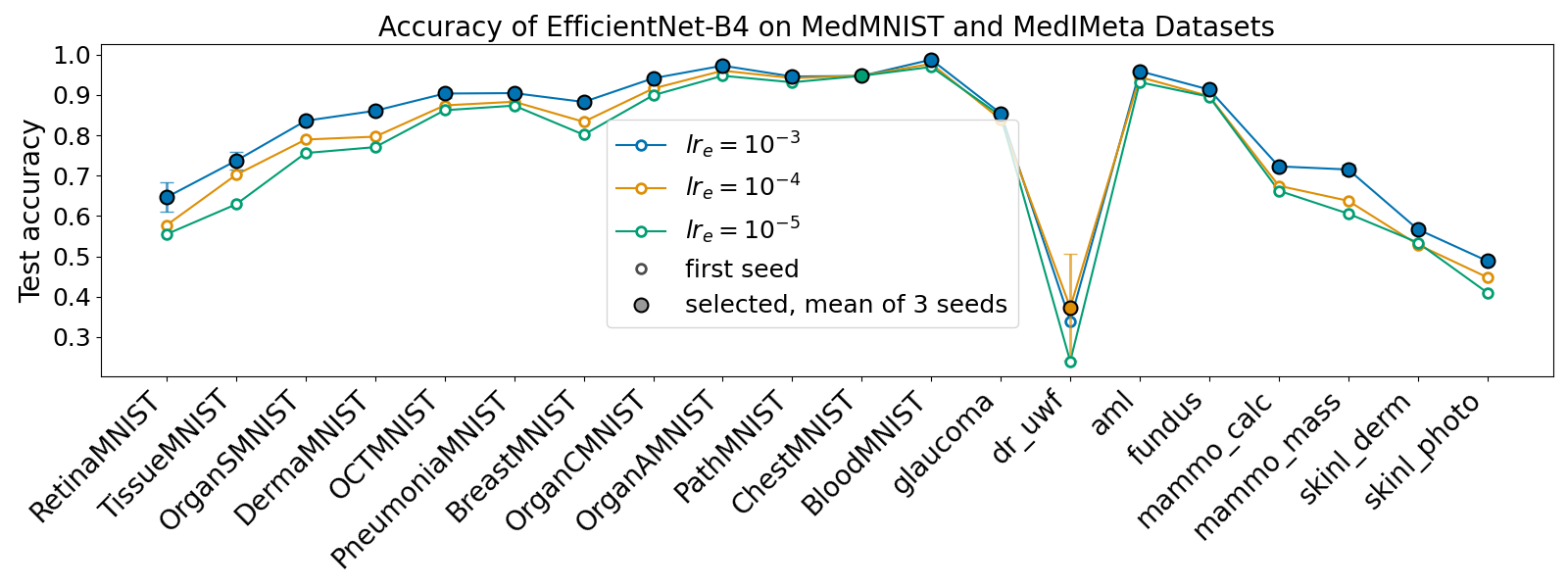}%
  \caption{\rC{Test accuracy of EfficientNet-B4 under SFT for each candidate encoder learning rate $lr_e\in\{10^{-3},10^{-4},10^{-5}\}$ on the 20 datasets. Open markers show the first seed. Filled markers with a black edge show the $lr_e$ selected on the validation accuracy of the first seed, as the mean over three seeds with the standard deviation as error bars.}}
\end{figure}

\begin{figure}[h!]
 % Caption and label go in the first argument and the figure contents
 % go in the second argument
  \label{fig:lr51}

\includegraphics[width=1.0\linewidth]{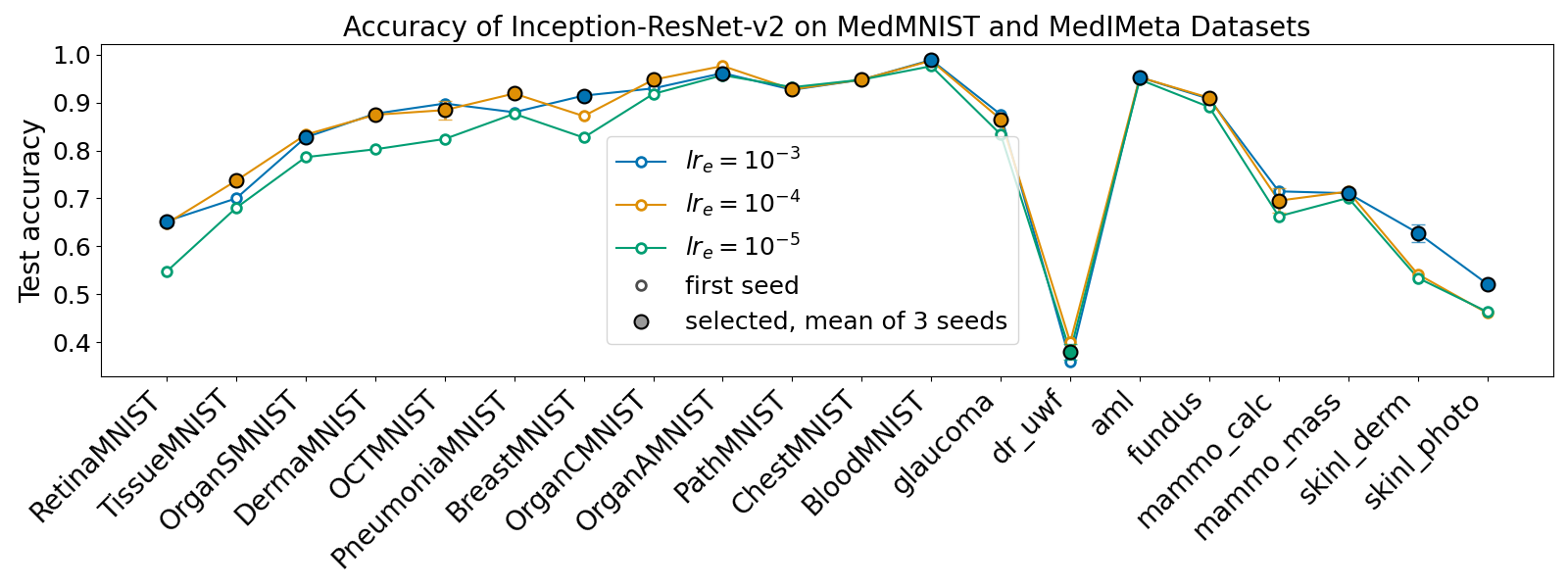}%
  \caption{\rC{Test accuracy of Inception-ResNet-v2 under SFT for each candidate encoder learning rate $lr_e\in\{10^{-3},10^{-4},10^{-5}\}$ on the 20 datasets. Open markers show the first seed. Filled markers with a black edge show the $lr_e$ selected on the validation accuracy of the first seed, as the mean over three seeds with the standard deviation as error bars.}}
\end{figure}

\begin{figure}[h!]
 % Caption and label go in the first argument and the figure contents
 % go in the second argument
 \label{fig:lr2}

  \includegraphics[width=1.0\linewidth]{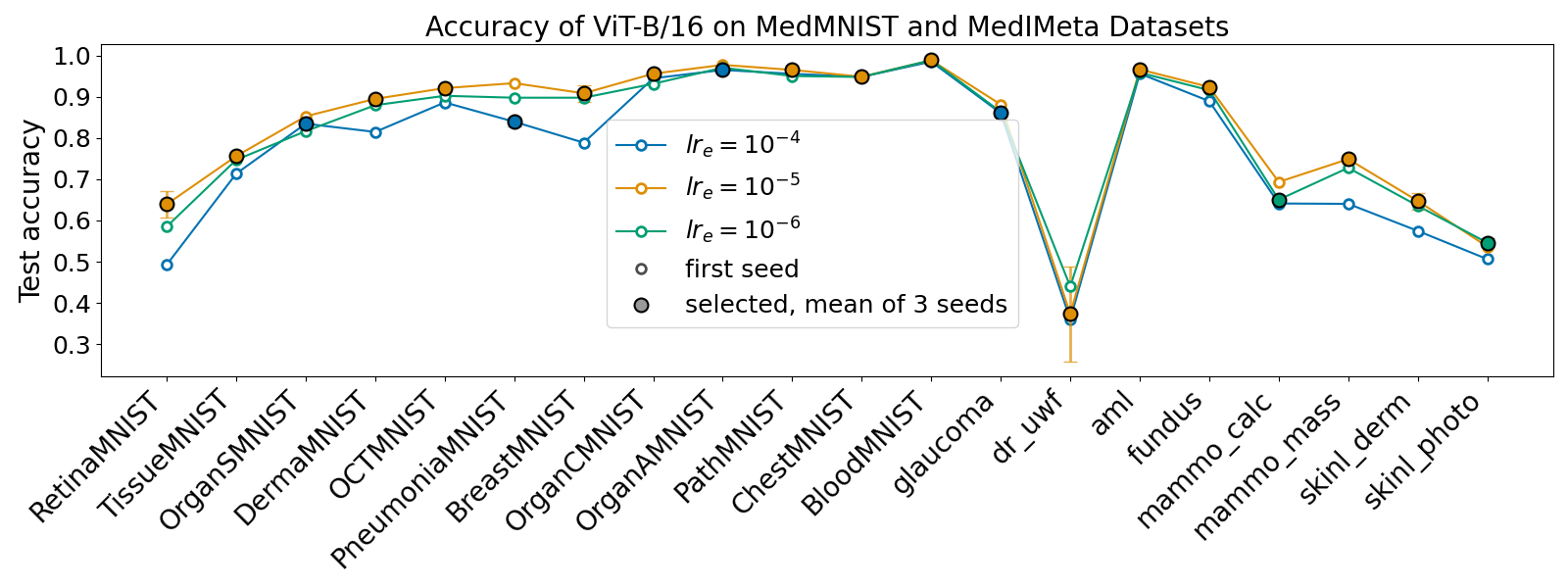}%
    \caption{\rC{Test accuracy of ViT-B/16 under SFT for each candidate encoder learning rate $lr_e\in\{10^{-4},10^{-5},10^{-6}\}$ on the 20 datasets. Open markers show the first seed. Filled markers with a black edge show the $lr_e$ selected on the validation accuracy of the first seed, as the mean over three seeds with the standard deviation as error bars.}}
\end{figure}

\begin{figure}[h!]
 % Caption and label go in the first argument and the figure contents
 % go in the second argument
  \label{fig:lr6}

\includegraphics[width=1.0\linewidth]{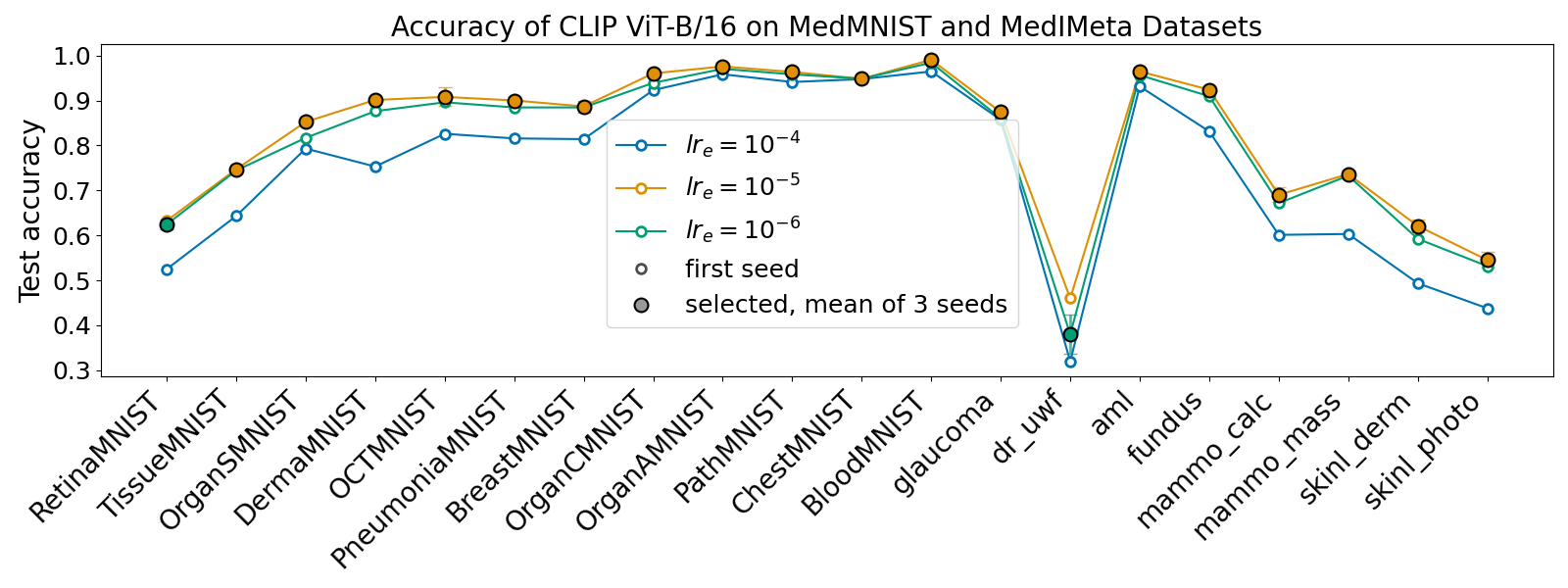}%
  \caption{\rC{Test accuracy of CLIP ViT-B/16 under SFT for each candidate encoder learning rate $lr_e\in\{10^{-4},10^{-5},10^{-6}\}$ on the 20 datasets. Open markers show the first seed. Filled markers with a black edge show the $lr_e$ selected on the validation accuracy of the first seed, as the mean over three seeds with the standard deviation as error bars.}}
\end{figure}

\begin{figure}[h!]
 % Caption and label go in the first argument and the figure contents
 % go in the second argument
  \label{fig:lr7}

\includegraphics[width=1.0\linewidth]{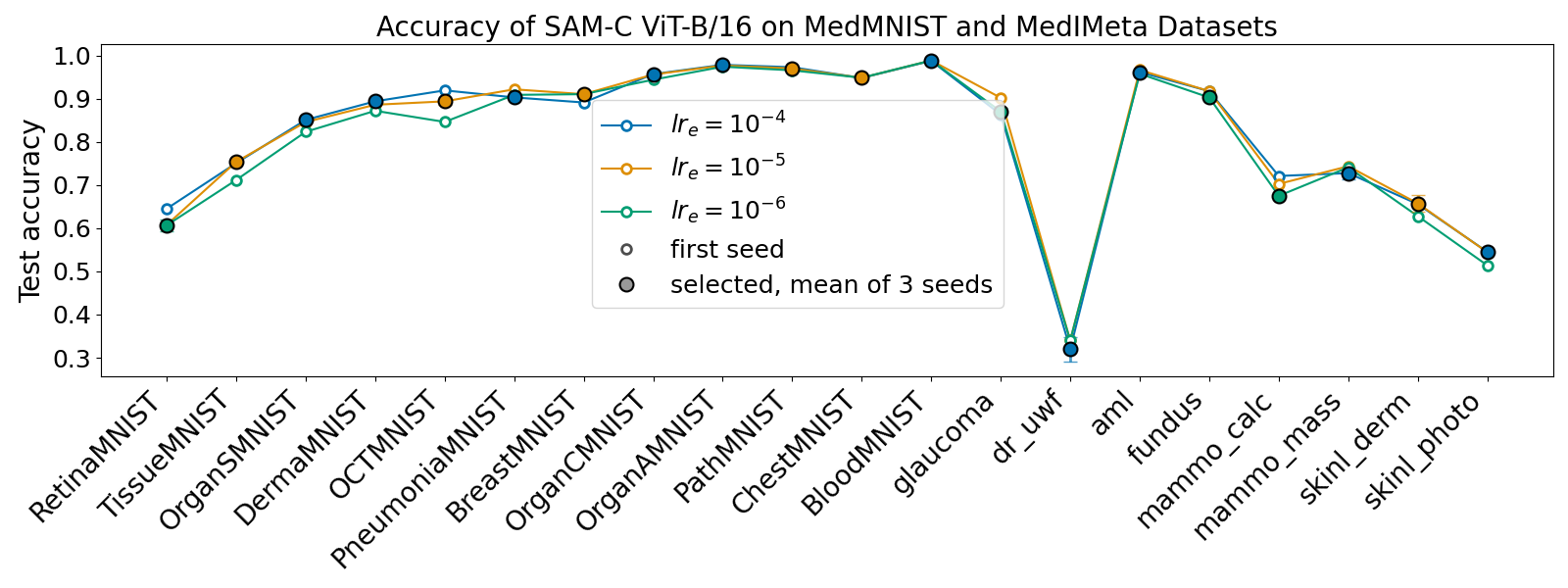}%
  \caption{\rC{Test accuracy of SAM-C ViT-B/16 under SFT for each candidate encoder learning rate $lr_e\in\{10^{-4},10^{-5},10^{-6}\}$ on the 20 datasets. Open markers show the first seed. Filled markers with a black edge show the $lr_e$ selected on the validation accuracy of the first seed, as the mean over three seeds with the standard deviation as error bars.}}
\end{figure}

\begin{figure}[h!]
 % Caption and label go in the first argument and the figure contents
 % go in the second argument
  \label{fig:lr8}

\includegraphics[width=1.0\linewidth]{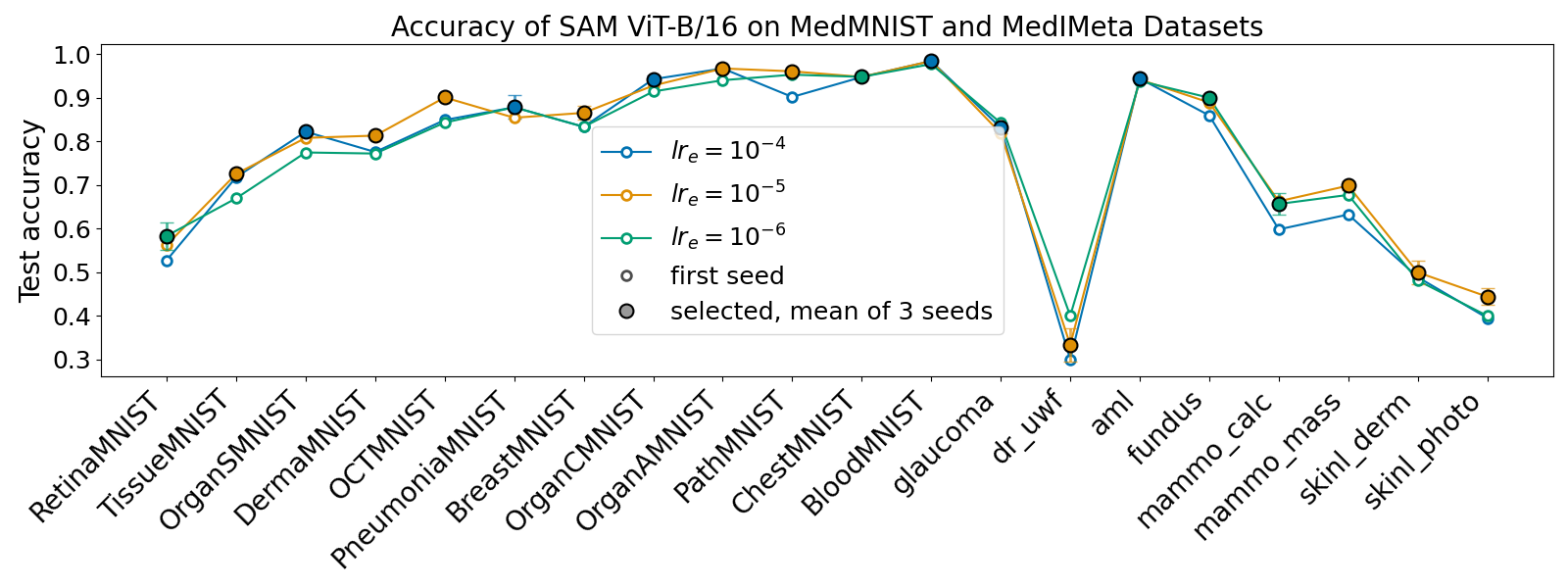}%
  \caption{\rC{Test accuracy of SAM ViT-B/16 under SFT for each candidate encoder learning rate $lr_e\in\{10^{-4},10^{-5},10^{-6}\}$ on the 20 datasets. Open markers show the first seed. Filled markers with a black edge show the $lr_e$ selected on the validation accuracy of the first seed, as the mean over three seeds with the standard deviation as error bars.}}
\end{figure}

\begin{figure}[h!]
 % Caption and label go in the first argument and the figure contents
 % go in the second argument
  \label{fig:lr9}

\includegraphics[width=1.0\linewidth]{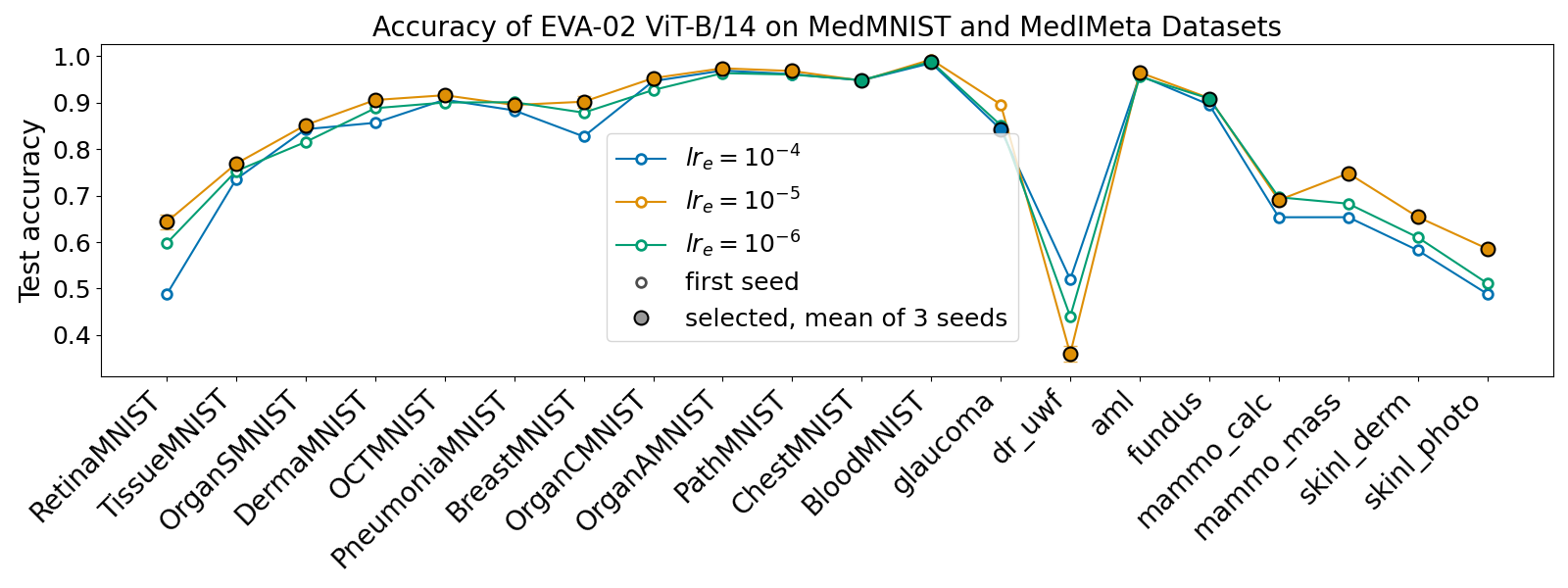}%
  \caption{\rC{Test accuracy of EVA-02 ViT-B/14 under SFT for each candidate encoder learning rate $lr_e\in\{10^{-4},10^{-5},10^{-6}\}$ on the 20 datasets. Open markers show the first seed. Filled markers with a black edge show the $lr_e$ selected on the validation accuracy of the first seed, as the mean over three seeds with the standard deviation as error bars.}}
\end{figure}

\begin{figure}[h!]
 % Caption and label go in the first argument and the figure contents
 % go in the second argument
  \label{fig:lr10}

\includegraphics[width=1.0\linewidth]{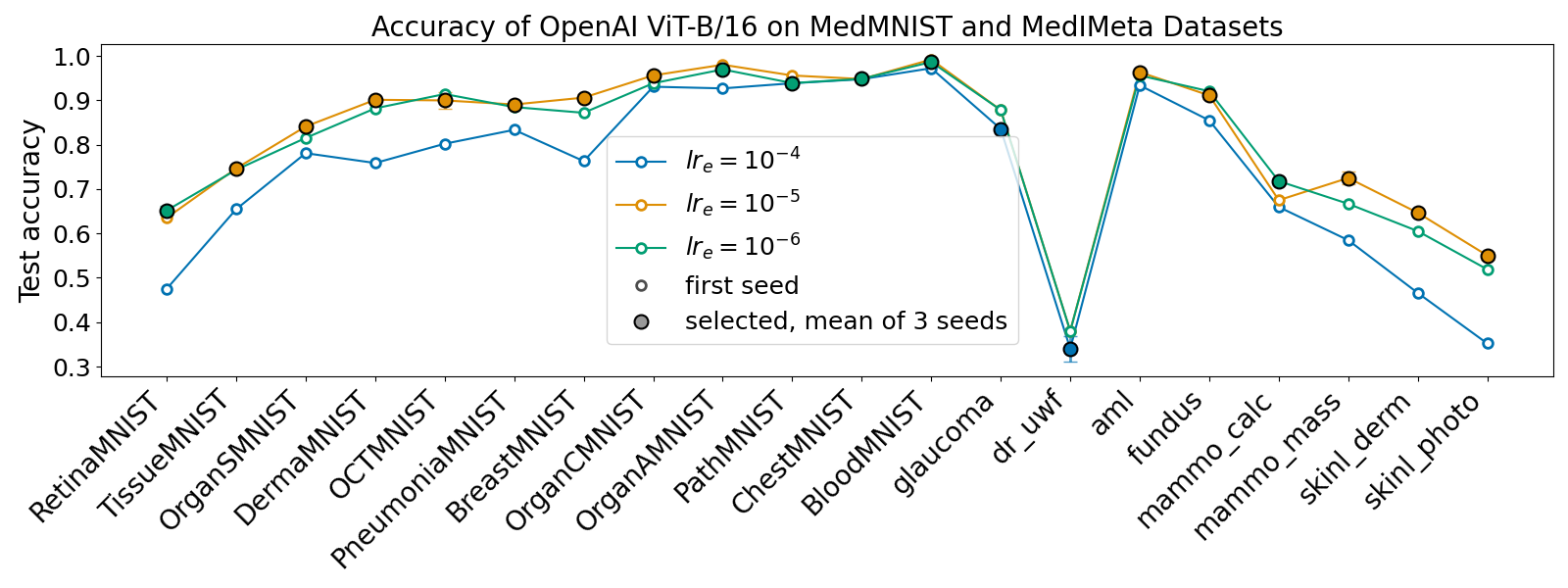}%
  \caption{\rC{Test accuracy of OpenAI ViT-B/16 under SFT for each candidate encoder learning rate $lr_e\in\{10^{-4},10^{-5},10^{-6}\}$ on the 20 datasets. Open markers show the first seed. Filled markers with a black edge show the $lr_e$ selected on the validation accuracy of the first seed, as the mean over three seeds with the standard deviation as error bars.}}
\end{figure}

\begin{figure}[h!]
 % Caption and label go in the first argument and the figure contents
 % go in the second argument
  \label{fig:lr111}

\includegraphics[width=1.0\linewidth]{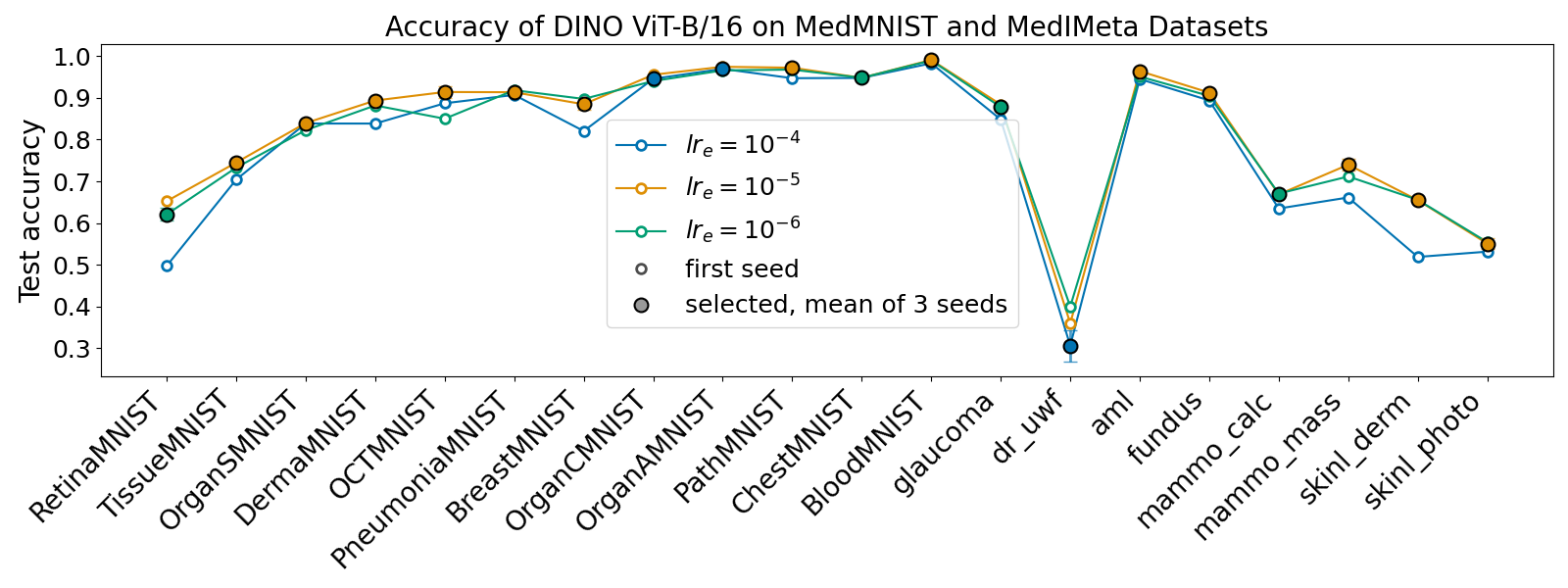}%
  \caption{\rC{Test accuracy of DINO ViT-B/16 under SFT for each candidate encoder learning rate $lr_e\in\{10^{-4},10^{-5},10^{-6}\}$ on the 20 datasets. Open markers show the first seed. Filled markers with a black edge show the $lr_e$ selected on the validation accuracy of the first seed, as the mean over three seeds with the standard deviation as error bars.}}
\end{figure}

\begin{figure}[h!]
 % Caption and label go in the first argument and the figure contents
 % go in the second argument
  \label{fig:lr11}

\includegraphics[width=1.0\linewidth]{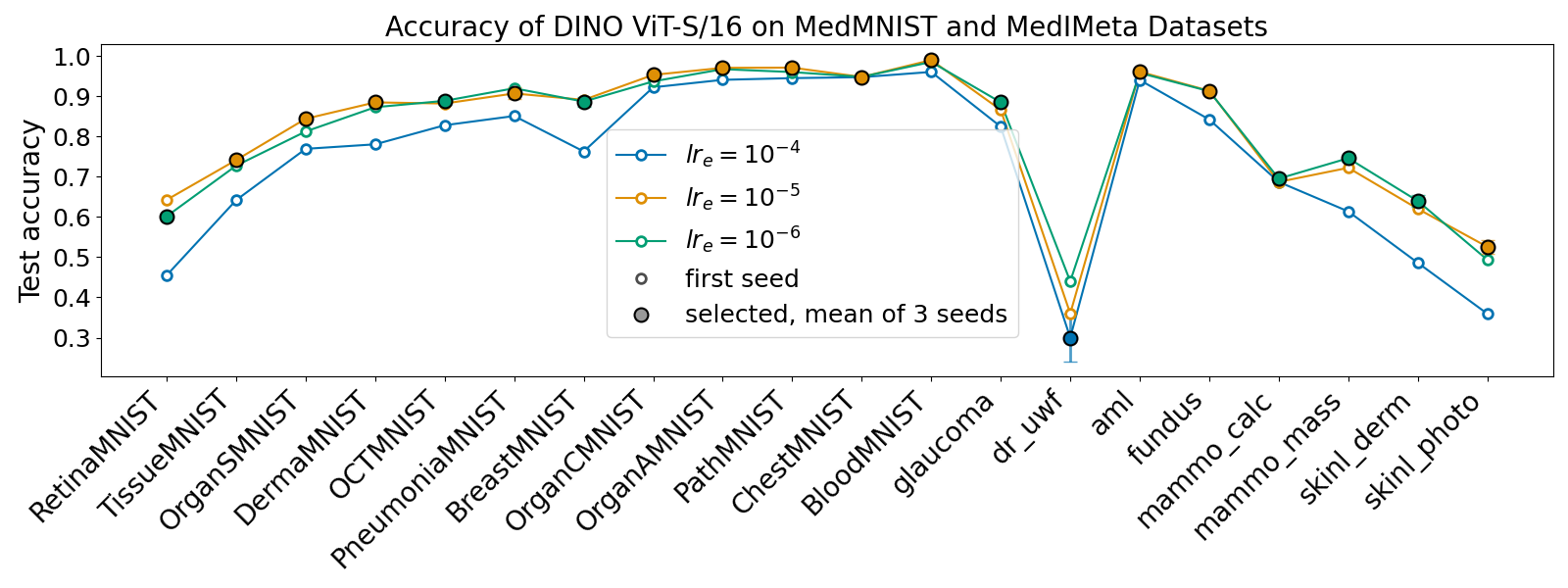}%
  \caption{\rC{Test accuracy of DINO ViT-S/16 under SFT for each candidate encoder learning rate $lr_e\in\{10^{-4},10^{-5},10^{-6}\}$ on the 20 datasets. Open markers show the first seed. Filled markers with a black edge show the $lr_e$ selected on the validation accuracy of the first seed, as the mean over three seeds with the standard deviation as error bars.}}
\end{figure}

\begin{figure}[h!]
 % Caption and label go in the first argument and the figure contents
 % go in the second argument
  \label{fig:lr12}

\includegraphics[width=1.0\linewidth]{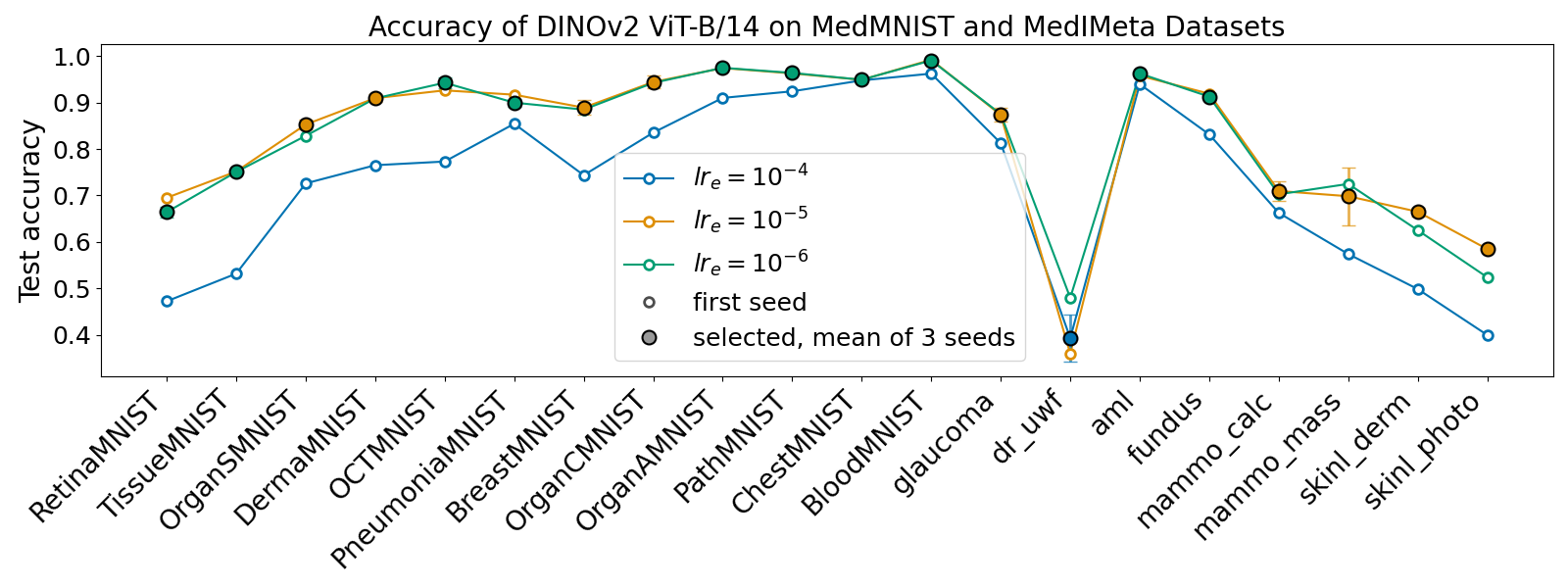}%
  \caption{\rC{Test accuracy of DINOv2 ViT-B/14 under SFT for each candidate encoder learning rate $lr_e\in\{10^{-4},10^{-5},10^{-6}\}$ on the 20 datasets. Open markers show the first seed. Filled markers with a black edge show the $lr_e$ selected on the validation accuracy of the first seed, as the mean over three seeds with the standard deviation as error bars.}}
\end{figure}

\begin{figure}[h!]
 % Caption and label go in the first argument and the figure contents
 % go in the second argument

\includegraphics[width=1.0\linewidth]{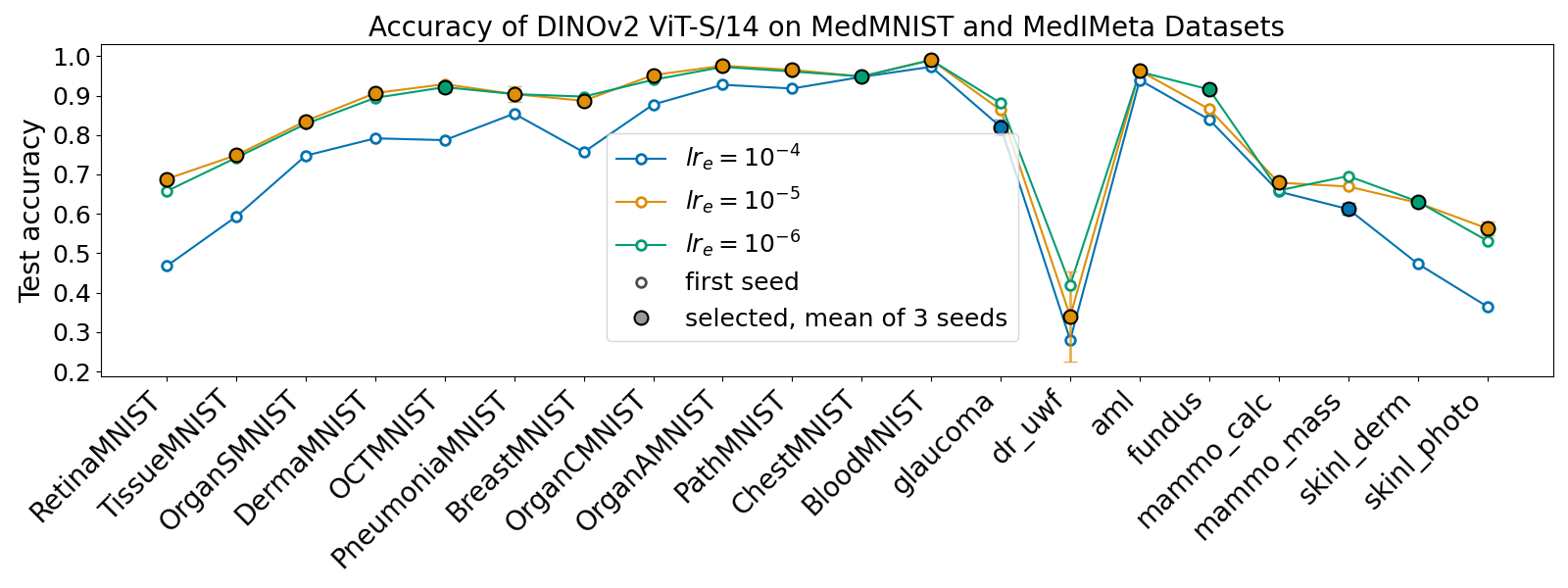}%
  \caption{\rC{Test accuracy of DINOv2 ViT-S/14 under SFT for each candidate encoder learning rate $lr_e\in\{10^{-4},10^{-5},10^{-6}\}$ on the 20 datasets. Open markers show the first seed. Filled markers with a black edge show the $lr_e$ selected on the validation accuracy of the first seed, as the mean over three seeds with the standard deviation as error bars.}}\label{fig:lr121}
\end{figure}

\rC{The encoder learning rate $lr_e$ was selected per model and dataset on the validation accuracy of the first seed, and the second and third seeds were run at the selected value only (Section~3.1.3 of the main text); Table~\ref{tab:selected_lr} lists the selected values. Figs.~\ref{fig:lr1}--\ref{fig:lr121} show, for each model and each dataset of MedMNIST and MedIMeta, the test accuracy of the first seed for every candidate $lr_e$ and, for the selected $lr_e$, the mean test accuracy over the three seeds.}

\newpage

\begin{table*}[h!]
\centering
\caption{\rC{Selected encoder learning rate $lr_e$ (exponent of base 10, i.e.\ $-4$ denotes $10^{-4}$) for every model and dataset under SFT. The value was selected on the validation accuracy of the first seed from $\{10^{-3},10^{-4},10^{-5}\}$ for CNNs and $\{10^{-4},10^{-5},10^{-6}\}$ for ViTs (on ties, the larger value), and the second and third seeds were run at the selected value; the test set was not used for selection.}}\label{tab:selected_lr}
{\resizebox{\textwidth}{!}{
\begin{tabular}{lcccccccccccccccccccc}
\toprule
Model & Pneumonia & Derma & Breast & Blood & Chest & OCT & OrganA & OrganC & OrganS & Path & Retina & Tissue & aml & dr\_uwf & fundus & glaucoma & mammo\_calc & mammo\_mass & skinl\_derm & skinl\_photo \\
\midrule
VGG16 & $-4$ & $-4$ & $-4$ & $-4$ & $-4$ & $-4$ & $-4$ & $-4$ & $-4$ & $-4$ & $-4$ & $-4$ & $-4$ & $-4$ & $-4$ & $-4$ & $-4$ & $-5$ & $-4$ & $-4$ \\
DenseNet-121 & $-4$ & $-4$ & $-4$ & $-4$ & $-3$ & $-4$ & $-4$ & $-3$ & $-3$ & $-4$ & $-4$ & $-4$ & $-4$ & $-5$ & $-3$ & $-4$ & $-4$ & $-4$ & $-3$ & $-4$ \\
Inception-v3 & $-4$ & $-4$ & $-3$ & $-4$ & $-3$ & $-4$ & $-3$ & $-4$ & $-3$ & $-4$ & $-3$ & $-4$ & $-4$ & $-3$ & $-4$ & $-3$ & $-5$ & $-4$ & $-3$ & $-3$ \\
ResNet-18 & $-3$ & $-3$ & $-3$ & $-3$ & $-3$ & $-4$ & $-3$ & $-3$ & $-3$ & $-4$ & $-3$ & $-3$ & $-3$ & $-3$ & $-3$ & $-4$ & $-5$ & $-4$ & $-3$ & $-3$ \\
EfficientNet-B4 & $-3$ & $-3$ & $-3$ & $-3$ & $-5$ & $-3$ & $-3$ & $-3$ & $-3$ & $-3$ & $-3$ & $-3$ & $-3$ & $-4$ & $-3$ & $-3$ & $-3$ & $-3$ & $-3$ & $-3$ \\
\rC{Inception-ResNet-v2} & $-4$ & $-4$ & $-3$ & $-3$ & $-4$ & $-4$ & $-3$ & $-4$ & $-3$ & $-4$ & $-3$ & $-4$ & $-3$ & $-5$ & $-4$ & $-4$ & $-4$ & $-3$ & $-3$ & $-3$ \\
ViT-B/16 & $-4$ & $-5$ & $-5$ & $-5$ & $-5$ & $-5$ & $-4$ & $-5$ & $-4$ & $-5$ & $-5$ & $-5$ & $-5$ & $-5$ & $-5$ & $-4$ & $-6$ & $-5$ & $-5$ & $-6$ \\
CLIP ViT-B/16 & $-5$ & $-5$ & $-5$ & $-5$ & $-5$ & $-5$ & $-5$ & $-5$ & $-5$ & $-5$ & $-6$ & $-5$ & $-5$ & $-6$ & $-5$ & $-5$ & $-5$ & $-5$ & $-5$ & $-5$ \\
SAM-C ViT-B/16 & $-4$ & $-4$ & $-5$ & $-4$ & $-5$ & $-5$ & $-4$ & $-4$ & $-4$ & $-5$ & $-6$ & $-5$ & $-4$ & $-4$ & $-6$ & $-6$ & $-6$ & $-4$ & $-5$ & $-4$ \\
SAM ViT-B/16 & $-4$ & $-5$ & $-5$ & $-4$ & $-6$ & $-5$ & $-5$ & $-4$ & $-4$ & $-5$ & $-6$ & $-5$ & $-4$ & $-5$ & $-6$ & $-4$ & $-6$ & $-5$ & $-5$ & $-5$ \\
EVA-02 ViT-B/14 & $-5$ & $-5$ & $-5$ & $-6$ & $-6$ & $-5$ & $-5$ & $-5$ & $-5$ & $-5$ & $-5$ & $-5$ & $-5$ & $-5$ & $-6$ & $-4$ & $-5$ & $-5$ & $-5$ & $-5$ \\
OpenAI ViT-B/16 & $-5$ & $-5$ & $-5$ & $-6$ & $-6$ & $-5$ & $-6$ & $-5$ & $-5$ & $-6$ & $-6$ & $-5$ & $-5$ & $-4$ & $-5$ & $-4$ & $-6$ & $-5$ & $-5$ & $-5$ \\
DINO ViT-B/16 & $-5$ & $-5$ & $-5$ & $-5$ & $-6$ & $-5$ & $-4$ & $-4$ & $-5$ & $-5$ & $-6$ & $-5$ & $-5$ & $-4$ & $-5$ & $-6$ & $-6$ & $-5$ & $-5$ & $-5$ \\
DINO ViT-S/16 & $-5$ & $-5$ & $-6$ & $-5$ & $-5$ & $-6$ & $-5$ & $-5$ & $-5$ & $-5$ & $-6$ & $-5$ & $-5$ & $-4$ & $-5$ & $-6$ & $-6$ & $-6$ & $-6$ & $-5$ \\
DINOv2 ViT-B/14 & $-6$ & $-5$ & $-5$ & $-6$ & $-6$ & $-6$ & $-6$ & $-5$ & $-5$ & $-6$ & $-6$ & $-6$ & $-6$ & $-4$ & $-6$ & $-5$ & $-5$ & $-5$ & $-5$ & $-5$ \\
DINOv2 ViT-S/14 & $-5$ & $-5$ & $-5$ & $-5$ & $-6$ & $-6$ & $-5$ & $-5$ & $-5$ & $-5$ & $-5$ & $-5$ & $-5$ & $-5$ & $-6$ & $-4$ & $-5$ & $-4$ & $-6$ & $-5$ \\
\bottomrule
\end{tabular}}}
\end{table*}

\clearpage
\section{Results of Foundation Models on MedMNIST and MedIMeta}\label{appendix:results_all}

Tables \ref{tab:organa_results}-\ref{tab:organa_results19} present the results on each dataset for all 16 models under both fine-tuning and linear probing\rC{, as mean $\pm$ standard deviation over three seeds. Table~\ref{tab:organa_results1} (DermaMNIST) additionally reports SFT with the cosine learning-rate schedule of Doerrich \etal\ \cite{doerrich2024rethinking}, which is discussed in Section~\ref{appendix:pipeline}}.

\begin{table}[h!]
\centering
      \caption{Results of foundation models on PneumoniaMNIST.}\label{tab:organa_results}%
  {\scalebox{0.8}{
\begin{tabular}{lcccc}
  \hline

   Methods &  Acc&  AUC& F1 &  Cohen's Kappa\\
   \hline
   \multicolumn{5}{c}{Supervised Fine-tuning}\\
   \hline
VGG16& 88.89\tiny{$\pm$1.58}& 95.07\tiny{$\pm$0.18}& 87.23\tiny{$\pm$2.00}& 74.81\tiny{$\pm$3.83}\\
DenseNet-121& 91.56\tiny{$\pm$1.32}& 98.16\tiny{$\pm$0.48}& 90.49\tiny{$\pm$1.57}& 81.14\tiny{$\pm$3.08}\\
Inception-v3& 91.67\tiny{$\pm$0.23}& 98.43\tiny{$\pm$0.37}& 90.65\tiny{$\pm$0.27}& 81.43\tiny{$\pm$0.53}\\
    \hdashline
ResNet-18& 90.33\tiny{$\pm$1.19}& 98.42\tiny{$\pm$0.50}& 89.01\tiny{$\pm$1.44}& 78.25\tiny{$\pm$2.80}\\
EfficientNet-B4& 90.44\tiny{$\pm$0.27}& 98.23\tiny{$\pm$0.06}& 89.18\tiny{$\pm$0.32}& 78.56\tiny{$\pm$0.63}\\
\rC{Inception-ResNet-v2}& 91.88\tiny{$\pm$0.99}& 98.13\tiny{$\pm$0.70}& 90.88\tiny{$\pm$1.17}& 81.89\tiny{$\pm$2.29}\\
\hline
  \end{tabular}
  }
  }
\end{table}

\begin{table}[h!]
\centering
      \caption{Results of foundation models on DermaMNIST.}%
  {\scalebox{0.8}{
  \begin{tabular}{lcccc}
  \hline

   Methods &  Acc&  AUC& F1 &  Cohen's Kappa\\
   \hline
   \multicolumn{5}{c}{Supervised Fine-tuning}\\
   \hline
VGG16& 84.52\tiny{$\pm$1.00}& 95.56\tiny{$\pm$0.21}& 69.03\tiny{$\pm$2.46}& 69.17\tiny{$\pm$2.36}\\
DenseNet-121& 87.75\tiny{$\pm$0.52}& 97.27\tiny{$\pm$0.38}& 77.27\tiny{$\pm$1.16}& 75.93\tiny{$\pm$1.01}\\
Inception-v3& 84.32\tiny{$\pm$0.35}& 96.00\tiny{$\pm$0.47}& 69.29\tiny{$\pm$3.03}& 68.81\tiny{$\pm$0.71}\\
    \hdashline
ResNet-18& 85.95\tiny{$\pm$0.55}& 96.55\tiny{$\pm$0.37}& 75.46\tiny{$\pm$0.78}& 72.32\tiny{$\pm$0.94}\\
EfficientNet-B4& 86.07\tiny{$\pm$0.95}& 96.98\tiny{$\pm$0.19}& 73.78\tiny{$\pm$2.11}& 72.27\tiny{$\pm$1.71}\\
\rC{Inception-ResNet-v2}& 87.45\tiny{$\pm$0.38}& 97.55\tiny{$\pm$0.10}& 76.24\tiny{$\pm$1.53}& 75.22\tiny{$\pm$0.84}\\
\hline
  \end{tabular}
  }
  }
 \label{tab:organa_results1}
\end{table}

\begin{table}[h!]
\centering
      \caption{Results of foundation models on BreastMNIST.}%
  {\scalebox{0.8}{
  \begin{tabular}{lcccc}
  \hline

   Methods &  Acc&  AUC& F1 &  Cohen's Kappa\\
   \hline
   \multicolumn{5}{c}{Supervised Fine-tuning}\\
   \hline
VGG16& 89.74\tiny{$\pm$1.38}& 91.14\tiny{$\pm$1.07}& 86.45\tiny{$\pm$2.02}& 72.94\tiny{$\pm$4.01}\\
DenseNet-121& 88.68\tiny{$\pm$1.21}& 88.04\tiny{$\pm$0.70}& 84.68\tiny{$\pm$2.13}& 69.48\tiny{$\pm$4.18}\\
Inception-v3& 89.10\tiny{$\pm$2.28}& 90.65\tiny{$\pm$2.11}& 85.44\tiny{$\pm$3.50}& 70.99\tiny{$\pm$6.90}\\
    \hdashline
ResNet-18& 89.53\tiny{$\pm$1.32}& 91.41\tiny{$\pm$0.77}& 85.71\tiny{$\pm$2.07}& 71.55\tiny{$\pm$4.06}\\
EfficientNet-B4& 88.25\tiny{$\pm$0.60}& 90.03\tiny{$\pm$1.80}& 83.89\tiny{$\pm$1.03}& 67.94\tiny{$\pm$2.01}\\
\rC{Inception-ResNet-v2}& 91.45\tiny{$\pm$0.80}& 94.71\tiny{$\pm$0.67}& 88.77\tiny{$\pm$1.23}& 77.57\tiny{$\pm$2.43}\\
\hline
  \end{tabular}
  }
  }
 \label{tab:organa_results2}
\end{table}

\begin{table}[h!]
\centering
      \caption{Results of foundation models on BloodMNIST.}%
  {\scalebox{0.8}{
  \begin{tabular}{lcccc}
  \hline

   Methods &  Acc&  AUC& F1 &  Cohen's Kappa\\
   \hline
   \multicolumn{5}{c}{Supervised Fine-tuning}\\
   \hline
VGG16& 98.86\tiny{$\pm$0.06}& 99.95\tiny{$\pm$0.00}& 98.95\tiny{$\pm$0.04}& 98.67\tiny{$\pm$0.07}\\
DenseNet-121& 99.08\tiny{$\pm$0.06}& 99.93\tiny{$\pm$0.01}& 99.23\tiny{$\pm$0.04}& 98.93\tiny{$\pm$0.06}\\
Inception-v3& 98.78\tiny{$\pm$0.25}& 99.93\tiny{$\pm$0.02}& 98.91\tiny{$\pm$0.22}& 98.58\tiny{$\pm$0.29}\\
    \hdashline
ResNet-18& 98.81\tiny{$\pm$0.06}& 99.93\tiny{$\pm$0.01}& 98.91\tiny{$\pm$0.04}& 98.61\tiny{$\pm$0.06}\\
EfficientNet-B4& 98.73\tiny{$\pm$0.03}& 99.94\tiny{$\pm$0.01}& 98.88\tiny{$\pm$0.06}& 98.52\tiny{$\pm$0.03}\\
\rC{Inception-ResNet-v2}& 98.89\tiny{$\pm$0.10}& 99.94\tiny{$\pm$0.00}& 99.00\tiny{$\pm$0.09}& 98.70\tiny{$\pm$0.11}\\
\hline
  \end{tabular}
  }
  }
 \label{tab:organa_results3}
\end{table}

\begin{table}[h!]
\centering
      \caption{Results of foundation models on ChestMNIST.}%
  {\scalebox{0.8}{
  \begin{tabular}{lcccc}
  \hline

   Methods &  Acc&  AUC& F1 &  Cohen's Kappa\\
   \hline
   \multicolumn{5}{c}{Supervised Fine-tuning}\\
   \hline
VGG16& 94.84\tiny{$\pm$0.01}& 79.59\tiny{$\pm$1.67}& 52.93\tiny{$\pm$1.47}& 7.70\tiny{$\pm$2.71}\\
DenseNet-121& 94.83\tiny{$\pm$0.02}& 81.29\tiny{$\pm$0.66}& 53.62\tiny{$\pm$0.60}& 8.86\tiny{$\pm$1.06}\\
Inception-v3& 94.80\tiny{$\pm$0.02}& 78.98\tiny{$\pm$1.70}& 52.76\tiny{$\pm$1.43}& 7.38\tiny{$\pm$2.58}\\
    \hdashline
ResNet-18& 94.81\tiny{$\pm$0.01}& 79.83\tiny{$\pm$0.89}& 53.12\tiny{$\pm$0.72}& 7.89\tiny{$\pm$1.30}\\
EfficientNet-B4& 94.72\tiny{$\pm$0.00}& 70.39\tiny{$\pm$2.09}& 49.42\tiny{$\pm$0.28}& 1.20\tiny{$\pm$0.45}\\
\rC{Inception-ResNet-v2}& 94.79\tiny{$\pm$0.05}& 81.37\tiny{$\pm$0.21}& 54.60\tiny{$\pm$1.36}& 10.68\tiny{$\pm$2.47}\\
\hline
  \end{tabular}
  }
  }
 \label{tab:organa_results4}
\end{table}

\begin{table}[h!]
\centering
      \caption{Results of foundation models on OCTMNIST.}%
  {\scalebox{0.8}{
  \begin{tabular}{lcccc}
  \hline

   Methods &  Acc&  AUC& F1 &  Cohen's Kappa\\
   \hline
   \multicolumn{5}{c}{Supervised Fine-tuning}\\
   \hline
VGG16& 89.57\tiny{$\pm$1.54}& 98.84\tiny{$\pm$0.22}& 89.45\tiny{$\pm$1.64}& 86.09\tiny{$\pm$2.06}\\
DenseNet-121& 89.97\tiny{$\pm$0.26}& 99.29\tiny{$\pm$0.06}& 90.01\tiny{$\pm$0.16}& 86.62\tiny{$\pm$0.35}\\
Inception-v3& 89.90\tiny{$\pm$1.72}& 99.14\tiny{$\pm$0.07}& 89.83\tiny{$\pm$1.78}& 86.53\tiny{$\pm$2.29}\\
    \hdashline
ResNet-18& 84.83\tiny{$\pm$0.76}& 98.60\tiny{$\pm$0.39}& 84.97\tiny{$\pm$0.80}& 79.78\tiny{$\pm$1.01}\\
EfficientNet-B4& 90.33\tiny{$\pm$1.11}& 99.07\tiny{$\pm$0.33}& 90.28\tiny{$\pm$1.20}& 87.11\tiny{$\pm$1.48}\\
\rC{Inception-ResNet-v2}& 88.43\tiny{$\pm$1.89}& 99.29\tiny{$\pm$0.22}& 88.56\tiny{$\pm$1.80}& 84.58\tiny{$\pm$2.52}\\
\hline
  \end{tabular}
  }
  }
 \label{tab:organa_results5}
\end{table}

\begin{table}[h!]
\centering
      \caption{Results of foundation models on OrganAMNIST.}%
  {\scalebox{0.8}{
  \begin{tabular}{lcccc}
  \hline

   Methods &  Acc&  AUC& F1 &  Cohen's Kappa\\
   \hline
   \multicolumn{5}{c}{Supervised Fine-tuning}\\
   \hline
VGG16& 95.90\tiny{$\pm$0.14}& 99.85\tiny{$\pm$0.01}& 95.44\tiny{$\pm$0.11}& 95.40\tiny{$\pm$0.15}\\
DenseNet-121& 97.48\tiny{$\pm$0.18}& 99.92\tiny{$\pm$0.02}& 97.31\tiny{$\pm$0.19}& 97.17\tiny{$\pm$0.20}\\
Inception-v3& 94.71\tiny{$\pm$1.20}& 99.78\tiny{$\pm$0.09}& 94.27\tiny{$\pm$1.32}& 94.06\tiny{$\pm$1.35}\\
    \hdashline
ResNet-18& 96.92\tiny{$\pm$0.12}& 99.91\tiny{$\pm$0.01}& 96.57\tiny{$\pm$0.04}& 96.54\tiny{$\pm$0.13}\\
EfficientNet-B4& 97.24\tiny{$\pm$0.21}& 99.89\tiny{$\pm$0.04}& 96.95\tiny{$\pm$0.25}& 96.90\tiny{$\pm$0.24}\\
\rC{Inception-ResNet-v2}& 96.16\tiny{$\pm$0.53}& 99.88\tiny{$\pm$0.02}& 95.80\tiny{$\pm$0.62}& 95.69\tiny{$\pm$0.59}\\
\hline
  \end{tabular}
  }
  }
 \label{tab:organa_results6}
\end{table}

\begin{table}[h!]
\centering
      \caption{Results of foundation models on OrganCMNIST.}%
  {\scalebox{0.8}{
  \begin{tabular}{lcccc}
  \hline

   Methods &  Acc&  AUC& F1 &  Cohen's Kappa\\
   \hline
   \multicolumn{5}{c}{Supervised Fine-tuning}\\
   \hline
VGG16& 92.91\tiny{$\pm$0.16}& 99.61\tiny{$\pm$0.03}& 91.80\tiny{$\pm$0.22}& 91.99\tiny{$\pm$0.18}\\
DenseNet-121& 94.75\tiny{$\pm$0.57}& 99.74\tiny{$\pm$0.02}& 94.14\tiny{$\pm$0.60}& 94.07\tiny{$\pm$0.65}\\
Inception-v3& 93.58\tiny{$\pm$0.40}& 99.64\tiny{$\pm$0.04}& 92.77\tiny{$\pm$0.66}& 92.74\tiny{$\pm$0.45}\\
    \hdashline
ResNet-18& 94.30\tiny{$\pm$0.11}& 99.73\tiny{$\pm$0.01}& 93.54\tiny{$\pm$0.19}& 93.56\tiny{$\pm$0.12}\\
EfficientNet-B4& 94.12\tiny{$\pm$0.35}& 99.74\tiny{$\pm$0.03}& 93.36\tiny{$\pm$0.40}& 93.35\tiny{$\pm$0.40}\\
\rC{Inception-ResNet-v2}& 94.76\tiny{$\pm$0.18}& 99.76\tiny{$\pm$0.01}& 94.00\tiny{$\pm$0.14}& 94.08\tiny{$\pm$0.20}\\
\hline
  \end{tabular}
  }
  }
 \label{tab:organa_results7}
\end{table}

\begin{table}[h!]
\centering
      \caption{Results of foundation models on OrganSMNIST.}%
  {\scalebox{0.8}{
  \begin{tabular}{lcccc}
  \hline

   Methods &  Acc&  AUC& F1 &  Cohen's Kappa\\
   \hline
   \multicolumn{5}{c}{Supervised Fine-tuning}\\
   \hline
VGG16& 82.22\tiny{$\pm$0.66}& 97.69\tiny{$\pm$0.17}& 77.53\tiny{$\pm$0.40}& 79.68\tiny{$\pm$0.73}\\
DenseNet-121& 84.27\tiny{$\pm$0.11}& 98.40\tiny{$\pm$0.07}& 79.88\tiny{$\pm$0.30}& 82.02\tiny{$\pm$0.13}\\
Inception-v3& 81.70\tiny{$\pm$0.72}& 98.12\tiny{$\pm$0.10}& 77.14\tiny{$\pm$0.85}& 79.05\tiny{$\pm$0.82}\\
    \hdashline
ResNet-18& 84.54\tiny{$\pm$0.61}& 98.14\tiny{$\pm$0.08}& 80.27\tiny{$\pm$0.69}& 82.32\tiny{$\pm$0.69}\\
EfficientNet-B4& 83.59\tiny{$\pm$0.41}& 98.22\tiny{$\pm$0.05}& 78.90\tiny{$\pm$0.60}& 81.22\tiny{$\pm$0.46}\\
\rC{Inception-ResNet-v2}& 82.74\tiny{$\pm$0.23}& 98.16\tiny{$\pm$0.04}& 77.92\tiny{$\pm$0.52}& 80.25\tiny{$\pm$0.28}\\
\hline
  \end{tabular}
  }
  }
 \label{tab:organa_results8}
\end{table}

\begin{table}[h!]
\centering
      \caption{Results of foundation models on PathMNIST.}%
  {\scalebox{0.8}{
  \begin{tabular}{lcccc}
  \hline

   Methods &  Acc&  AUC& F1 &  Cohen's Kappa\\
   \hline
   \multicolumn{5}{c}{Supervised Fine-tuning}\\
   \hline
VGG16& 94.57\tiny{$\pm$0.79}& 99.22\tiny{$\pm$0.38}& 92.83\tiny{$\pm$0.42}& 93.76\tiny{$\pm$0.90}\\
DenseNet-121& 95.37\tiny{$\pm$0.40}& 99.74\tiny{$\pm$0.02}& 93.81\tiny{$\pm$0.71}& 94.68\tiny{$\pm$0.45}\\
Inception-v3& 91.52\tiny{$\pm$1.02}& 99.35\tiny{$\pm$0.05}& 90.13\tiny{$\pm$0.77}& 90.28\tiny{$\pm$1.17}\\
    \hdashline
ResNet-18& 93.73\tiny{$\pm$0.79}& 99.32\tiny{$\pm$0.14}& 91.34\tiny{$\pm$1.08}& 92.80\tiny{$\pm$0.90}\\
EfficientNet-B4& 94.55\tiny{$\pm$1.09}& 99.71\tiny{$\pm$0.11}& 93.30\tiny{$\pm$0.79}& 93.74\tiny{$\pm$1.24}\\
\rC{Inception-ResNet-v2}& 92.76\tiny{$\pm$0.49}& 99.39\tiny{$\pm$0.12}& 90.50\tiny{$\pm$0.60}& 91.69\tiny{$\pm$0.56}\\
\hline
  \end{tabular}
  }
  }
 \label{tab:organa_results9}
\end{table}

\begin{table}[h!]
\centering
      \caption{Results of foundation models on RetinaMNIST.}%
  {\scalebox{0.8}{
  \begin{tabular}{lcccc}
  \hline

   Methods &  Acc&  AUC& F1 &  Cohen's Kappa\\
   \hline
   \multicolumn{5}{c}{Supervised Fine-tuning}\\
   \hline
VGG16& 65.75\tiny{$\pm$0.74}& 83.94\tiny{$\pm$0.80}& 52.97\tiny{$\pm$1.75}& 50.50\tiny{$\pm$1.37}\\
DenseNet-121& 63.42\tiny{$\pm$0.62}& 83.41\tiny{$\pm$0.67}& 49.44\tiny{$\pm$2.17}& 46.90\tiny{$\pm$0.59}\\
Inception-v3& 62.83\tiny{$\pm$1.45}& 83.03\tiny{$\pm$0.62}& 50.46\tiny{$\pm$2.39}& 46.04\tiny{$\pm$1.96}\\
    \hdashline
ResNet-18& 61.17\tiny{$\pm$2.06}& 80.78\tiny{$\pm$0.52}& 47.91\tiny{$\pm$2.47}& 44.11\tiny{$\pm$2.94}\\
EfficientNet-B4& 64.67\tiny{$\pm$3.70}& 82.82\tiny{$\pm$1.47}& 52.80\tiny{$\pm$4.26}& 48.84\tiny{$\pm$5.34}\\
\rC{Inception-ResNet-v2}& 65.25\tiny{$\pm$0.82}& 84.26\tiny{$\pm$0.35}& 53.24\tiny{$\pm$0.73}& 49.39\tiny{$\pm$1.12}\\
\hline
  \end{tabular}
  }
  }
 \label{tab:organa_results10}
\end{table}

\begin{table}[h!]
\centering
      \caption{Results of foundation models on TissueMNIST.}%
  {\scalebox{0.8}{
  \begin{tabular}{lcccc}
  \hline

   Methods &  Acc&  AUC& F1 &  Cohen's Kappa\\
   \hline
   \multicolumn{5}{c}{Supervised Fine-tuning}\\
   \hline
VGG16& 71.04\tiny{$\pm$0.25}& 94.02\tiny{$\pm$0.04}& 61.60\tiny{$\pm$0.20}& 63.51\tiny{$\pm$0.34}\\
DenseNet-121& 73.13\tiny{$\pm$0.97}& 94.87\tiny{$\pm$0.18}& 65.10\tiny{$\pm$1.02}& 66.21\tiny{$\pm$1.11}\\
Inception-v3& 72.83\tiny{$\pm$0.36}& 94.54\tiny{$\pm$0.28}& 64.00\tiny{$\pm$0.66}& 65.68\tiny{$\pm$0.54}\\
    \hdashline
ResNet-18& 70.98\tiny{$\pm$0.41}& 94.08\tiny{$\pm$0.25}& 62.49\tiny{$\pm$0.19}& 63.58\tiny{$\pm$0.23}\\
EfficientNet-B4& 73.70\tiny{$\pm$2.12}& 95.16\tiny{$\pm$0.52}& 66.36\tiny{$\pm$2.28}& 66.89\tiny{$\pm$2.90}\\
\rC{Inception-ResNet-v2}& 73.70\tiny{$\pm$0.47}& 94.88\tiny{$\pm$0.12}& 65.56\tiny{$\pm$0.15}& 66.77\tiny{$\pm$0.57}\\
\hline
  \end{tabular}
  }
  }
 \label{tab:organa_results11}
\end{table}

\begin{table}[h!]
\centering
      \caption{Results of foundation models on aml.}%
  {\scalebox{0.8}{
  \begin{tabular}{lcccc}
  \hline

   Methods &  Acc&  AUC& F1 &  Cohen's Kappa\\
   \hline
   \multicolumn{5}{c}{Supervised Fine-tuning}\\
   \hline
VGG16& 94.94\tiny{$\pm$0.45}& 97.23\tiny{$\pm$0.76}& 47.79\tiny{$\pm$1.05}& 92.69\tiny{$\pm$0.64}\\
DenseNet-121& 95.97\tiny{$\pm$0.27}& 97.36\tiny{$\pm$1.42}& 56.01\tiny{$\pm$1.70}& 94.18\tiny{$\pm$0.39}\\
Inception-v3& 94.96\tiny{$\pm$0.01}& 97.38\tiny{$\pm$0.42}& 50.54\tiny{$\pm$0.97}& 92.71\tiny{$\pm$0.01}\\
    \hdashline
ResNet-18& 95.55\tiny{$\pm$0.19}& 97.53\tiny{$\pm$0.15}& 53.44\tiny{$\pm$2.23}& 93.57\tiny{$\pm$0.28}\\
EfficientNet-B4& 95.88\tiny{$\pm$0.19}& 97.01\tiny{$\pm$0.27}& 50.83\tiny{$\pm$1.03}& 94.05\tiny{$\pm$0.27}\\
\rC{Inception-ResNet-v2}& 95.28\tiny{$\pm$0.16}& 98.38\tiny{$\pm$0.40}& 55.94\tiny{$\pm$1.67}& 93.18\tiny{$\pm$0.24}\\
\hline
  \end{tabular}
  }
  }
 \label{tab:organa_results12}
\end{table}

\begin{table}[h!]
\centering
      \caption{Results of foundation models on dr$\_$uwf.}%
  {\scalebox{0.8}{
  \begin{tabular}{lcccc}
  \hline

   Methods &  Acc&  AUC& F1 &  Cohen's Kappa\\
   \hline
   \multicolumn{5}{c}{Supervised Fine-tuning}\\
   \hline
VGG16& 42.67\tiny{$\pm$0.94}& 63.89\tiny{$\pm$2.07}& 46.07\tiny{$\pm$2.00}& 19.55\tiny{$\pm$1.21}\\
DenseNet-121& 38.00\tiny{$\pm$4.90}& 64.76\tiny{$\pm$3.46}& 41.27\tiny{$\pm$3.80}& 13.15\tiny{$\pm$6.35}\\
Inception-v3& 36.00\tiny{$\pm$8.49}& 62.15\tiny{$\pm$4.49}& 39.84\tiny{$\pm$8.86}& 11.59\tiny{$\pm$11.49}\\
    \hdashline
ResNet-18& 40.00\tiny{$\pm$5.66}& 65.23\tiny{$\pm$1.13}& 46.05\tiny{$\pm$4.89}& 16.98\tiny{$\pm$7.95}\\
EfficientNet-B4& 37.33\tiny{$\pm$13.20}& 65.27\tiny{$\pm$5.64}& 31.87\tiny{$\pm$13.46}& 10.40\tiny{$\pm$19.04}\\
\rC{Inception-ResNet-v2}& 38.00\tiny{$\pm$1.63}& 66.81\tiny{$\pm$0.64}& 41.44\tiny{$\pm$1.81}& 13.54\tiny{$\pm$2.71}\\
\hline
  \end{tabular}
  }
  }
 \label{tab:organa_results13}
\end{table}

\begin{table}[h!]
\centering
      \caption{Results of foundation models on fundus.}%
  {\scalebox{0.8}{
  \begin{tabular}{lcccc}
  \hline

   Methods &  Acc&  AUC& F1 &  Cohen's Kappa\\
   \hline
   \multicolumn{5}{c}{Supervised Fine-tuning}\\
   \hline
VGG16& 92.08\tiny{$\pm$0.27}& 96.01\tiny{$\pm$1.05}& 88.34\tiny{$\pm$0.62}& 76.70\tiny{$\pm$1.25}\\
DenseNet-121& 91.98\tiny{$\pm$0.27}& 96.57\tiny{$\pm$0.46}& 88.30\tiny{$\pm$0.41}& 76.63\tiny{$\pm$0.82}\\
Inception-v3& 90.16\tiny{$\pm$0.58}& 94.64\tiny{$\pm$0.13}& 85.51\tiny{$\pm$0.69}& 71.04\tiny{$\pm$1.38}\\
    \hdashline
ResNet-18& 91.51\tiny{$\pm$0.32}& 96.10\tiny{$\pm$0.38}& 87.73\tiny{$\pm$0.56}& 75.49\tiny{$\pm$1.12}\\
EfficientNet-B4& 91.30\tiny{$\pm$0.37}& 96.26\tiny{$\pm$0.04}& 87.27\tiny{$\pm$0.41}& 74.55\tiny{$\pm$0.82}\\
\rC{Inception-ResNet-v2}& 90.99\tiny{$\pm$0.45}& 96.35\tiny{$\pm$0.59}& 87.05\tiny{$\pm$0.37}& 74.15\tiny{$\pm$0.71}\\
\hline
  \end{tabular}
  }
  }
 \label{tab:organa_results14}
\end{table}

\begin{table}[h!]
\centering
      \caption{Results of foundation models on glaucoma.}%
  {\scalebox{0.8}{
  \begin{tabular}{lcccc}
  \hline

   Methods &  Acc&  AUC& F1 &  Cohen's Kappa\\
   \hline
   \multicolumn{5}{c}{Supervised Fine-tuning}\\
   \hline
VGG16& 88.29\tiny{$\pm$1.34}& 81.91\tiny{$\pm$1.72}& 69.04\tiny{$\pm$4.30}& 39.46\tiny{$\pm$8.21}\\
DenseNet-121& 85.22\tiny{$\pm$0.98}& 76.11\tiny{$\pm$2.52}& 56.72\tiny{$\pm$2.65}& 16.83\tiny{$\pm$4.29}\\
Inception-v3& 87.20\tiny{$\pm$0.64}& 77.29\tiny{$\pm$2.74}& 64.37\tiny{$\pm$1.53}& 30.82\tiny{$\pm$3.05}\\
    \hdashline
ResNet-18& 86.01\tiny{$\pm$0.24}& 70.91\tiny{$\pm$1.00}& 58.83\tiny{$\pm$1.19}& 20.80\tiny{$\pm$2.13}\\
EfficientNet-B4& 85.42\tiny{$\pm$0.64}& 72.99\tiny{$\pm$1.02}& 55.24\tiny{$\pm$3.56}& 14.59\tiny{$\pm$6.24}\\
\rC{Inception-ResNet-v2}& 86.51\tiny{$\pm$0.51}& 74.76\tiny{$\pm$2.54}& 60.11\tiny{$\pm$0.86}& 23.34\tiny{$\pm$1.80}\\
\hline
  \end{tabular}
  }
  }
 \label{tab:organa_results15}
\end{table}

\begin{table}[h!]
\centering
      \caption{Results of foundation models on mammo$\_$calc.}%
  {\scalebox{0.8}{
  \begin{tabular}{lcccc}
  \hline

   Methods &  Acc&  AUC& F1 &  Cohen's Kappa\\
   \hline
   \multicolumn{5}{c}{Supervised Fine-tuning}\\
   \hline
VGG16& 64.93\tiny{$\pm$0.88}& 73.33\tiny{$\pm$0.41}& 62.60\tiny{$\pm$1.54}& 25.40\tiny{$\pm$2.90}\\
DenseNet-121& 67.38\tiny{$\pm$1.24}& 72.76\tiny{$\pm$1.95}& 65.50\tiny{$\pm$1.38}& 31.08\tiny{$\pm$2.76}\\
Inception-v3& 64.72\tiny{$\pm$0.00}& 71.50\tiny{$\pm$0.31}& 62.46\tiny{$\pm$0.42}& 25.06\tiny{$\pm$0.70}\\
    \hdashline
ResNet-18& 71.68\tiny{$\pm$1.13}& 77.03\tiny{$\pm$0.46}& 69.32\tiny{$\pm$1.29}& 38.95\tiny{$\pm$2.53}\\
EfficientNet-B4& 72.29\tiny{$\pm$0.81}& 78.33\tiny{$\pm$1.00}& 70.44\tiny{$\pm$0.26}& 41.10\tiny{$\pm$0.61}\\
\rC{Inception-ResNet-v2}& 69.53\tiny{$\pm$2.51}& 77.60\tiny{$\pm$1.45}& 68.64\tiny{$\pm$2.67}& 37.38\tiny{$\pm$5.38}\\
\hline
  \end{tabular}
  }
  }
 \label{tab:organa_results16}
\end{table}

\begin{table}[h!]
\centering
      \caption{Results of foundation models on mammo$\_$mass.}%
  {\scalebox{0.8}{
  \begin{tabular}{lcccc}
  \hline

   Methods &  Acc&  AUC& F1 &  Cohen's Kappa\\
   \hline
   \multicolumn{5}{c}{Supervised Fine-tuning}\\
   \hline
VGG16& 67.28\tiny{$\pm$0.33}& 75.62\tiny{$\pm$0.25}& 66.71\tiny{$\pm$0.30}& 33.97\tiny{$\pm$0.56}\\
DenseNet-121& 70.46\tiny{$\pm$0.62}& 74.79\tiny{$\pm$1.25}& 69.19\tiny{$\pm$0.88}& 38.42\tiny{$\pm$1.79}\\
Inception-v3& 70.19\tiny{$\pm$0.87}& 76.16\tiny{$\pm$0.44}& 69.16\tiny{$\pm$0.89}& 38.41\tiny{$\pm$1.77}\\
    \hdashline
ResNet-18& 65.70\tiny{$\pm$1.47}& 70.82\tiny{$\pm$0.88}& 63.75\tiny{$\pm$2.90}& 28.06\tiny{$\pm$5.63}\\
EfficientNet-B4& 71.52\tiny{$\pm$1.30}& 76.09\tiny{$\pm$0.77}& 70.30\tiny{$\pm$1.06}& 40.66\tiny{$\pm$2.05}\\
\rC{Inception-ResNet-v2}& 71.08\tiny{$\pm$0.76}& 76.98\tiny{$\pm$2.48}& 68.94\tiny{$\pm$0.75}& 38.16\tiny{$\pm$1.42}\\
\hline
  \end{tabular}
  }
  }
 \label{tab:organa_results17}
\end{table}

\begin{table}[h!]
\centering
      \caption{Results of foundation models on skinl$\_$derm.}%
  {\scalebox{0.8}{
  \begin{tabular}{lcccc}
  \hline

   Methods &  Acc&  AUC& F1 &  Cohen's Kappa\\
   \hline
   \multicolumn{5}{c}{Supervised Fine-tuning}\\
   \hline
VGG16& 57.81\tiny{$\pm$0.66}& 83.35\tiny{$\pm$0.75}& 28.89\tiny{$\pm$1.20}& 42.42\tiny{$\pm$0.90}\\
DenseNet-121& 62.19\tiny{$\pm$0.12}& 86.52\tiny{$\pm$0.39}& 33.52\tiny{$\pm$1.56}& 47.98\tiny{$\pm$0.32}\\
Inception-v3& 54.26\tiny{$\pm$2.28}& 82.80\tiny{$\pm$2.12}& 24.37\tiny{$\pm$4.94}& 36.67\tiny{$\pm$4.26}\\
    \hdashline
ResNet-18& 59.49\tiny{$\pm$1.09}& 85.78\tiny{$\pm$1.19}& 29.60\tiny{$\pm$1.18}& 44.07\tiny{$\pm$1.34}\\
EfficientNet-B4& 56.71\tiny{$\pm$0.95}& 82.84\tiny{$\pm$1.30}& 21.68\tiny{$\pm$3.58}& 38.42\tiny{$\pm$2.19}\\
\rC{Inception-ResNet-v2}& 62.78\tiny{$\pm$1.80}& 87.39\tiny{$\pm$0.32}& 34.97\tiny{$\pm$1.78}& 48.41\tiny{$\pm$2.62}\\
\hline
  \end{tabular}
  }
  }
 \label{tab:organa_results18}
\end{table}

\begin{table}[h!]
\centering
      \caption{Results of foundation models on skinl$\_$photo.}%
  {\scalebox{0.8}{
  \begin{tabular}{lcccc}
  \hline

   Methods &  Acc&  AUC& F1 &  Cohen's Kappa\\
   \hline
   \multicolumn{5}{c}{Supervised Fine-tuning}\\
   \hline
VGG16& 47.26\tiny{$\pm$1.76}& 72.37\tiny{$\pm$2.53}& 19.22\tiny{$\pm$1.96}& 27.69\tiny{$\pm$2.92}\\
DenseNet-121& 48.69\tiny{$\pm$1.06}& 74.71\tiny{$\pm$3.93}& 15.38\tiny{$\pm$2.03}& 26.12\tiny{$\pm$2.19}\\
Inception-v3& 49.20\tiny{$\pm$0.66}& 73.13\tiny{$\pm$2.86}& 20.68\tiny{$\pm$0.28}& 27.99\tiny{$\pm$1.23}\\
    \hdashline
ResNet-18& 51.65\tiny{$\pm$0.41}& 72.23\tiny{$\pm$2.22}& 15.78\tiny{$\pm$0.80}& 30.98\tiny{$\pm$0.78}\\
EfficientNet-B4& 48.86\tiny{$\pm$0.75}& 74.16\tiny{$\pm$1.26}& 13.35\tiny{$\pm$1.40}& 25.12\tiny{$\pm$0.76}\\
\rC{Inception-ResNet-v2}& 52.15\tiny{$\pm$0.36}& 75.20\tiny{$\pm$1.22}& 21.94\tiny{$\pm$0.63}& 33.77\tiny{$\pm$0.46}\\
\hline
  \end{tabular}
  }
  }
 \label{tab:organa_results19}
\end{table}

\clearpage
\rC{\section{Dataset-Level Comparison and Ranking of the Models}\label{appendix:ranks}
Because the collection-level means of Table~1 in the main text average over datasets of very different modality, size, label type and class balance, Table~\ref{tab:perdataset} reports, for every dataset, the accuracy of the best CNN and of the best ViT under LP and SFT, the best SFT model, the SFT-over-LP gain of DenseNet-121 and DINOv2 ViT-B/14, and the gap between accuracy and Cohen's Kappa of DINOv2 ViT-B/14 under SFT (a large gap indicates that much of the accuracy comes from the majority classes). Table~\ref{tab:ranks} reports the mean rank of every model across the 20 datasets (1 = best) and the number of datasets on which it ranked first, for accuracy, AUC and Kappa under LP and SFT. Statistical comparisons use the paired Wilcoxon signed-rank test across the 20 datasets.}

\begin{table*}[h!]
\centering
\caption{\rC{Dataset-level comparison of the best CNN and the best ViT (accuracy, \%). The best model of a family, and the best SFT model, are chosen per dataset by validation accuracy. Type: B = binary, MC = multi-class, ML = multi-label, OR = ordinal regression. $\Delta$ = best ViT minus best CNN. Gain = SFT minus LP accuracy of the given model. Acc$-\kappa$ = accuracy minus Cohen's Kappa of DINOv2 ViT-B/14 under SFT.}}\label{tab:perdataset}
{\scalebox{0.72}{
\begin{tabular}{lrrlcccclccc}
\toprule
 & & & & \multicolumn{2}{c}{LP: best CNN / ViT} & \multicolumn{2}{c}{SFT: best CNN / ViT} & & \multicolumn{2}{c}{Gain (SFT$-$LP)} & \\
\cmidrule(lr){5-6}\cmidrule(lr){7-8}\cmidrule(lr){10-11}
Dataset & \#Train & \#Cls & Type & Acc & $\Delta$ & Acc & $\Delta$ & Best SFT model & DenseNet-121 & DINOv2-B & Acc$-\kappa$ \\
\midrule
PneumoniaMNIST & 4,708 & 2 & B & 87.4 / 91.9 & +4.4 & 91.6 / 90.0 & -1.6 & DenseNet-121 & +4.1 & -1.1 & 12.6 \\
DermaMNIST & 7,007 & 7 & MC & 78.1 / 84.0 & +5.9 & 87.4 / 90.9 & +3.5 & DINOv2 ViT-B/14 & +9.7 & +7.5 & 8.7 \\
BreastMNIST & 546 & 2 & B & 84.0 / 84.2 & +0.2 & 89.7 / 90.8 & +1.1 & VGG16 & +5.1 & +1.1 & 18.4 \\
BloodMNIST & 11,959 & 8 & MC & 95.7 / 98.4 & +2.7 & 99.1 / 99.0 & 0.0 & DINOv2 ViT-B/14 & +3.3 & +1.3 & 0.2 \\
ChestMNIST & 78,468 & 14 & ML & 94.7 / 94.8 & 0.0 & 94.8 / 94.9 & 0.0 & DINOv2 ViT-S/14 & +0.1 & +0.1 & 82.1 \\
OCTMNIST & 97,477 & 4 & MC & 68.4 / 73.9 & +5.5 & 90.3 / 94.2 & +3.9 & DINOv2 ViT-B/14 & +26.8 & +11.3 & 1.9 \\
OrganAMNIST & 34,561 & 11 & MC & 91.4 / 94.8 & +3.4 & 97.2 / 97.6 & +0.3 & DINOv2 ViT-S/14 & +5.9 & +5.5 & 0.3 \\
OrganCMNIST & 12,975 & 11 & MC & 86.5 / 91.4 & +5.0 & 94.8 / 95.2 & +0.5 & DINOv2 ViT-S/14 & +8.3 & +7.3 & 0.7 \\
OrganSMNIST & 13,932 & 11 & MC & 75.0 / 78.8 & +3.8 & 82.2 / 85.1 & +2.9 & SAM-C ViT-B/16 & +9.3 & +8.5 & 2.1 \\
PathMNIST & 89,996 & 9 & MC & 93.3 / 96.3 & +3.0 & 95.4 / 93.9 & -1.5 & OpenAI ViT-B/16 & +2.1 & +2.6 & 0.5 \\
RetinaMNIST & 1,080 & 5 & OR & 63.3 / 63.9 & +0.6 & 63.4 / 62.4 & -1.0 & CLIP ViT-B/16 & +0.1 & -2.6 & 14.7 \\
TissueMNIST & 165,466 & 8 & MC & 57.2 / 62.8 & +5.6 & 73.7 / 76.9 & +3.2 & EVA-02 ViT-B/14 & +17.3 & +13.0 & 6.4 \\
aml & 12,855 & 15 & MC & 89.5 / 94.9 & +5.4 & 96.0 / 96.6 & +0.6 & ViT-B/16 & +6.5 & +3.4 & 1.7 \\
dr\_uwf & 150 & 5 & OR & 32.7 / 37.3 & +4.7 & 42.7 / 38.0 & -4.7 & VGG16 & +5.3 & -14.7 & 24.3 \\
fundus & 1,920 & 2 & B & 90.8 / 91.6 & +0.8 & 92.1 / 92.4 & +0.3 & CLIP ViT-B/16 & +0.7 & -1.1 & 15.9 \\
glaucoma & 857 & 2 & B & 85.7 / 87.2 & +1.5 & 86.0 / 87.8 & +1.8 & DINO ViT-B/16 & +0.9 & +2.0 & 58.2 \\
mammo\_calc & 1,332 & 2 & B & 71.2 / 67.5 & -3.7 & 67.4 / 67.5 & +0.1 & SAM-C ViT-B/16 & 0.0 & -0.6 & 31.3 \\
mammo\_mass & 1,126 & 2 & B & 63.8 / 69.3 & +5.6 & 71.1 / 73.6 & +2.6 & CLIP ViT-B/16 & +5.2 & -5.6 & 31.7 \\
skinl\_derm & 413 & 15 & MC & 50.0 / 61.7 & +11.6 & 57.8 / 66.5 & +8.7 & DINOv2 ViT-B/14 & +12.1 & +1.8 & 12.2 \\
skinl\_photo & 413 & 15 & MC & 44.6 / 57.1 & +12.5 & 51.6 / 58.6 & +6.9 & EVA-02 ViT-B/14 & +4.1 & +1.4 & 16.0 \\
\bottomrule
\end{tabular}}}
\end{table*}

\begin{table*}[h!]
\centering
\caption{\rC{Mean rank of each model across the 20 datasets (1 = best; models with the same score receive the mean of the ranks they occupy) and, in parentheses, the number of datasets on which the model ranked first.}}\label{tab:ranks}
{\scalebox{0.85}{
\begin{tabular}{lcccccc}
\toprule
 & \multicolumn{3}{c}{Linear probing} & \multicolumn{3}{c}{Supervised fine-tuning} \\
\cmidrule(lr){2-4}\cmidrule(lr){5-7}
Model & Acc & AUC & Kappa & Acc & AUC & Kappa \\
\midrule
VGG16 & 10.72 (0) & 10.55 (0) & 10.60 (0) & 10.45 (1) & 12.70 (0) & 10.80 (2) \\
DenseNet-121 & 9.47 (0) & 10.20 (0) & 9.65 (0) & 8.43 (0) & 10.25 (0) & 8.53 (0) \\
Inception-v3 & 14.40 (0) & 14.50 (0) & 13.80 (0) & 12.12 (0) & 12.95 (0) & 12.20 (0) \\
ResNet-18 & 11.55 (0) & 12.05 (0) & 12.53 (0) & 10.28 (0) & 12.10 (0) & 10.20 (0) \\
EfficientNet-B4 & 13.18 (0) & 13.05 (0) & 12.50 (0) & 10.12 (1) & 10.95 (0) & 10.65 (1) \\
\rC{Inception-ResNet-v2} & 11.53 (0) & 12.35 (0) & 11.65 (0) & 9.22 (2) & 8.85 (1) & 8.90 (2) \\
ViT-B/16 & 4.88 (2) & 4.80 (2) & 4.50 (2) & 6.75 (2) & 6.00 (1) & 6.80 (1) \\
CLIP ViT-B/16 & 6.92 (0) & 6.80 (0) & 7.00 (0) & 5.70 (2) & 5.65 (3) & 5.95 (2) \\
SAM-C ViT-B/16 & 5.22 (1) & 4.75 (0) & 5.45 (1) & 7.42 (1) & 6.90 (1) & 7.15 (1) \\
SAM ViT-B/16 & 15.07 (0) & 15.95 (0) & 15.93 (0) & 14.07 (0) & 13.70 (0) & 13.85 (0) \\
EVA-02 ViT-B/14 & 7.72 (0) & 6.90 (0) & 7.95 (0) & 6.20 (2) & 4.90 (3) & 5.75 (3) \\
OpenAI ViT-B/16 & 7.95 (1) & 7.85 (0) & 8.55 (1) & 7.85 (0) & 7.75 (1) & 8.22 (0) \\
DINO ViT-B/16 & 3.73 (8) & 3.35 (8) & 3.65 (8) & 7.65 (1) & 5.85 (3) & 7.40 (1) \\
DINO ViT-S/16 & 3.92 (1) & 3.75 (3) & 3.60 (1) & 8.00 (1) & 6.80 (0) & 8.00 (0) \\
DINOv2 ViT-B/14 & 3.67 (7) & 4.15 (5) & 3.25 (7) & 5.12 (5) & 4.30 (6) & 5.05 (5) \\
DINOv2 ViT-S/14 & 6.05 (0) & 5.00 (2) & 5.40 (0) & 6.60 (2) & 6.35 (1) & 6.55 (2) \\
\bottomrule
\end{tabular}}}
\end{table*}

\clearpage
\rB{\section{Grouped Analysis of Architecture, Pre-training Objective and Scale}\label{appendix:grouped}
Table~\ref{tab:grouped_full} is the full version of Table~2 in the main text: for each comparison it gives the group means of accuracy and Cohen's Kappa (A / B), the difference B$-$A, the $p$-value of the paired Wilcoxon signed-rank test across the 20 datasets and the number of datasets on which B exceeded A, under LP and SFT. Group means average the seed-averaged scores of all models in the group. The comparison of DINO ViT-B/16 with DINOv2 ViT-B/14 is confounded by the patch size (16 versus 14) and by the input resolution ($224\times224$ versus $518\times518$); Table~\ref{tab:dinov2_224} reports the control experiment in which DINOv2 ViT-B/14 is evaluated at $224\times224$ input (16$\times$16 patches of 14 pixels) under the same LP and SFT protocol\rE{; the same table reports a second control in which SAM ViT-B/16, whose checkpoint was trained at $1024\times1024$ and which is run at $224\times224$ in the benchmark, is evaluated under LP at $1024\times1024$ with its original $64\times64$ grid of position embeddings (three seeds, same iteration budget as the benchmark)}.}

\begin{table*}[h!]
\centering
\caption{\rB{Full grouped analysis (accuracy and Cohen's Kappa, \%). For each comparison A vs.\ B: group means A / B, difference B$-$A (unadjusted $p$-value of the paired Wilcoxon signed-rank test across the 20 datasets / Holm-adjusted $p$-value, number of datasets on which B $>$ A). The Holm adjustment for multiple comparisons is applied to the 11 comparisons (rows) of the table, separately for each of the four columns of differences. The best model of a family is chosen per dataset by validation accuracy. IN: ImageNet; FT: fine-tuning. $^{\dagger}$Confounded by patch size and input resolution ($224$ versus $518$; see Table~\ref{tab:dinov2_224}). $^{\ddagger}$Also confounded by the pre-training data (WIT-400M versus LAION-2B).}}\label{tab:grouped_full}
{\resizebox{\textwidth}{!}{
\begin{tabular}{lcccccccc}
\toprule
 & \multicolumn{4}{c}{Linear probing} & \multicolumn{4}{c}{Supervised fine-tuning} \\
\cmidrule(lr){2-5}\cmidrule(lr){6-9}
Comparison (A vs.\ B) & Acc A / B & $\Delta$Acc ($p$ / $p_{\mathrm{Holm}}$, wins) & Kappa A / B & $\Delta$Kappa ($p$ / $p_{\mathrm{Holm}}$, wins) & Acc A / B & $\Delta$Acc ($p$ / $p_{\mathrm{Holm}}$, wins) & Kappa A / B & $\Delta$Kappa ($p$ / $p_{\mathrm{Holm}}$, wins) \\
\midrule
Architecture: CNN (6) vs.\ ViT (10), group means & 72.6 / 76.6 & +4.1 ($<$0.001 / $<$0.001, 20) & 48.3 / 54.9 & +6.7 ($<$0.001 / $<$0.001, 20) & 80.5 / 81.4 & +0.9 (0.070 / 0.626, 13) & 61.9 / 63.4 & +1.5 (0.036 / 0.326, 15) \\
Architecture: best CNN vs.\ best ViT per dataset & 75.2 / 79.1 & +3.9 ($<$0.001 / $<$0.001, 19) & 52.9 / 59.9 & +7.1 ($<$0.001 / $<$0.001, 18) & 81.2 / 82.6 & +1.4 (0.036 / 0.362, 15) & 62.9 / 65.9 & +3.0 (0.015 / 0.153, 15) \\
Objective (ViT-B/16, ImageNet-1k): supervised SAM-C vs.\ self-supervised DINO & 78.2 / 78.9 & +0.7 (0.133 / 0.796, 14) & 58.1 / 60.2 & +2.1 (0.030 / 0.207, 14) & 81.6 / 81.6 & 0.0 (0.898 / 1.000, 10) & 64.2 / 64.2 & 0.0 (0.812 / 1.000, 10) \\
Objective: supervised ViT-B/16 (IN-21k$\rightarrow$1k) vs.\ DINO ViT-B/16 (IN-1k) & 79.1 / 78.9 & $-$0.2 (0.668 / 1.000, 13) & 60.0 / 60.2 & +0.1 (0.622 / 1.000, 13) & 81.6 / 81.6 & $-$0.1 (0.674 / 1.000, 9) & 63.4 / 64.2 & +0.8 (0.522 / 1.000, 9) \\
Objective: classification ViTs excl.\ SAM (3) vs.\ feature-extraction ViTs (6) & 78.4 / 78.5 & 0.0 (0.648 / 1.000, 11) & 58.7 / 58.6 & 0.0 (0.729 / 1.000, 11) & 81.7 / 81.8 & +0.1 (0.898 / 1.000, 9) & 64.0 / 64.0 & 0.0 (1.000 / 1.000, 9) \\
Objective (ViT-B/16): segmentation SAM vs.\ classification SAM-C & 59.9 / 78.2 & +18.4 ($<$0.001 / $<$0.001, 20) & 21.4 / 58.1 & +36.7 ($<$0.001 / $<$0.001, 20) & 78.5 / 81.6 & +3.1 ($<$0.001 / 0.001, 18) & 58.3 / 64.2 & +5.9 ($<$0.001 / $<$0.001, 18) \\
Image--text: OpenAI CLIP (no ImageNet FT) vs.\ CLIP ViT-B/16 (ImageNet FT)$^{\ddagger}$ & 76.5 / 78.0 & +1.5 (0.133 / 0.796, 14) & 54.9 / 57.9 & +3.0 (0.048 / 0.242, 14) & 81.6 / 82.0 & +0.3 (0.245 / 1.000, 14) & 63.3 / 64.4 & +1.1 (0.368 / 1.000, 14) \\
Data scale: DINO ViT-B/16 (IN-1k) vs.\ DINOv2 ViT-B/14 (LVD-142M)$^{\dagger}$ & 78.9 / 80.6 & +1.7 (0.784 / 1.000, 8) & 60.2 / 62.1 & +1.9 (0.898 / 1.000, 8) & 81.6 / 82.6 & +1.1 (0.084 / 0.668, 12) & 64.2 / 65.6 & +1.5 (0.097 / 0.681, 13) \\
Model scale: DINO ViT-S/16 vs.\ DINO ViT-B/16 & 79.4 / 78.9 & $-$0.5 (0.687 / 1.000, 14) & 60.6 / 60.2 & $-$0.5 (0.571 / 1.000, 14) & 81.3 / 81.6 & +0.3 (0.368 / 1.000, 11) & 63.9 / 64.2 & +0.3 (0.498 / 1.000, 12) \\
Model scale: DINOv2 ViT-S/14 vs.\ DINOv2 ViT-B/14 & 78.4 / 80.6 & +2.1 (0.003 / 0.022, 16) & 58.5 / 62.1 & +3.6 (0.002 / 0.016, 15) & 81.2 / 82.6 & +1.4 (0.097 / 0.681, 12) & 62.0 / 65.6 & +3.7 (0.040 / 0.326, 12) \\
CNN design: without (3) vs.\ with (3) residual connections & 73.0 / 72.1 & $-$0.8 (0.053 / 0.374, 6) & 48.9 / 47.6 & $-$1.3 (0.033 / 0.207, 4) & 80.3 / 80.8 & +0.5 (0.114 / 0.684, 12) & 61.7 / 62.1 & +0.3 (0.498 / 1.000, 11) \\
\bottomrule
\end{tabular}}}
\end{table*}

\begin{table*}[h!]
\centering
\caption{\rB{Control experiments for the input resolution: DINOv2 ViT-B/14 evaluated at $224\times224$ input instead of $518\times518$ (upper block) \rE{and SAM ViT-B/16 evaluated at its native $1024\times1024$ input instead of $224\times224$ under LP (lower block; SFT at $1024\times1024$ was not run because of its memory and computation cost, with 4,096 instead of 196 tokens per image)} (overall means over the 20 datasets, \%; the rows at the input sizes of the benchmark are those of Table~1 of the main text). At $224\times224$, DINOv2 ViT-B/14 changed by $-$2.1 accuracy points under LP ($p=0.002$, higher on 4 of 20 datasets) and by +0.1 under SFT ($p=0.522$, 12 of 20) relative to $518\times518$, and differed from DINO ViT-B/16 at the same input size by $-$0.4 under LP ($p=0.349$, 6 of 20) and +1.2 under SFT ($p=0.005$, 15 of 20). \rE{At $1024\times1024$, SAM ViT-B/16 changed by +0.2 accuracy points under LP ($p=0.679$, higher on 7 and equal on 4 of 20 datasets) and remained 18.1 points below SAM-C ViT-B/16 at $224\times224$ ($p<0.001$, lower on 19 of 20).} Paired Wilcoxon signed-rank tests across datasets.}}\label{tab:dinov2_224}
{\scalebox{0.8}{
\begin{tabular}{llcccccccc}
\toprule
 & & \multicolumn{4}{c}{Linear probing} & \multicolumn{4}{c}{Supervised fine-tuning} \\
\cmidrule(lr){3-6}\cmidrule(lr){7-10}
Model & Input & Acc & AUC & F1 & Kappa & Acc & AUC & F1 & Kappa \\
\midrule
DINOv2 ViT-B/14 & $518\times518$ & 80.58 & 91.06 & 69.10 & 62.07 & 82.64 & 90.67 & 72.53 & 65.65 \\
DINOv2 ViT-B/14 & $224\times224$ & 78.48 & 89.42 & 66.26 & 58.48 & 82.73 & 90.93 & 73.15 & 66.03 \\
DINOv2 ViT-S/14 & $518\times518$ & 78.44 & 90.39 & 66.74 & 58.48 & 81.24 & 88.91 & 70.68 & 61.99 \\
DINO ViT-B/16 (reference) & $224\times224$ & 78.90 & 90.55 & 68.64 & 60.17 & 81.57 & 90.42 & 71.46 & 64.17 \\
\midrule
SAM ViT-B/16 & $224\times224$ & 59.85 & 73.75 & 36.97 & 21.44 & 78.49 & 85.94 & 66.52 & 58.30 \\
SAM ViT-B/16 & $1024\times1024$ & 60.08 & 75.78 & 36.26 & 21.87 & -- & -- & -- & -- \\
SAM-C ViT-B/16 (reference) & $224\times224$ & 78.21 & 90.13 & 66.39 & 58.12 & 81.55 & 90.39 & 72.20 & 64.15 \\
\bottomrule
\end{tabular}}}
\end{table*}

\clearpage
\section{Performance Disparity across Classes\rB{, Minority-Class Performance and Calibration}}

\begin{figure*}[h!]
\begin{center}
  \includegraphics[scale=0.35]{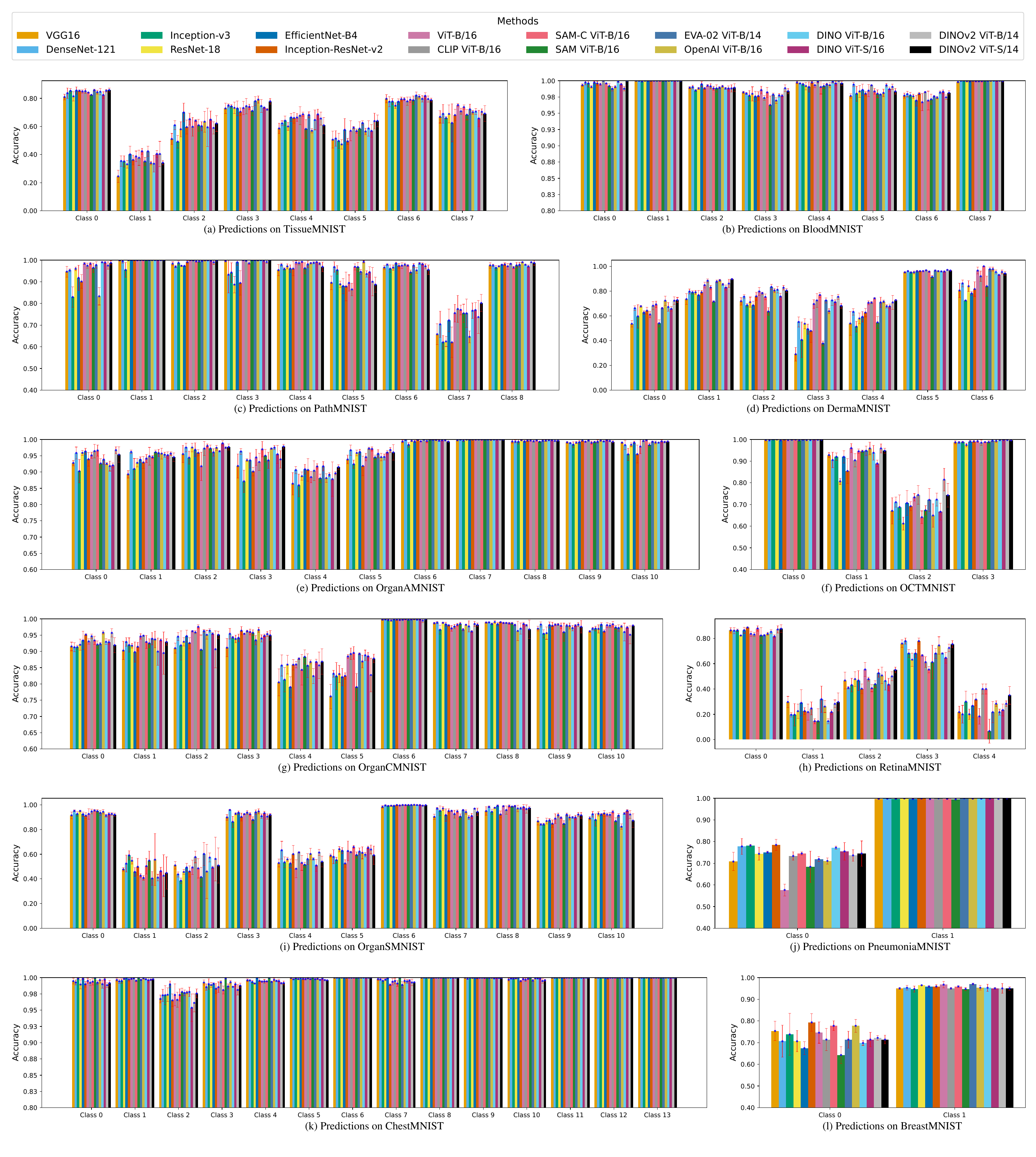}
  \caption{Illustrating the performance disparity across classes for each MedMNIST dataset with all SFT models. \rC{Each bar is the test recall of one class averaged over three seeds at the validation-selected $lr_e$ (Section~3.1.3 of the main text), and the error bar is the standard deviation across seeds; for the multi-label ChestMNIST, each bar is the specificity of one label.}}
  \label{fig:acc_percls_4}
  \end{center}
\end{figure*}

Fig. \ref{fig:acc_percls_4} illustrates the performance disparity across classes for each MedMNIST dataset with all SFT models.

\newpage

\rB{Table~\ref{tab:minority} complements Fig.~\ref{fig:acc_percls_4} with class-balanced and calibration metrics computed from the test-set probabilities of every run of the supervised benchmark: balanced accuracy, the recall of the minority class (the least frequent class of the training set; for the multi-label ChestMNIST, the recall of the positive class averaged over the 14 labels), and the expected calibration error (ECE, 15 equal-width confidence bins).}

\begin{table*}[h!]
\centering
\caption{\rB{Balanced accuracy (BAcc), minority-class recall (Rec$_{\min}$) and expected calibration error (ECE, 15 bins), \%, mean over three seeds. (a) DINOv2 ViT-B/14 and the best CNN (\rC{Inception-ResNet-v2}, chosen by mean validation accuracy) under LP and SFT on the imbalanced datasets. (b) Means over the 20 datasets for all 16 models; Rec$_{\min}$ is averaged over the 16 datasets whose minority class has at least 20 test images (--: fewer than 20).}}\label{tab:minority}
{\scalebox{0.8}{
\begin{tabular}{lcccccccccccc}
\toprule
\multicolumn{13}{l}{(a) Imbalanced datasets}\\
 & \multicolumn{6}{c}{DINOv2 ViT-B/14} & \multicolumn{6}{c}{\rC{Inception-ResNet-v2}} \\
 & \multicolumn{3}{c}{LP} & \multicolumn{3}{c}{SFT} & \multicolumn{3}{c}{LP} & \multicolumn{3}{c}{SFT} \\
\cmidrule(lr){2-4}\cmidrule(lr){5-7}\cmidrule(lr){8-10}\cmidrule(lr){11-13}
Dataset & BAcc & Rec$_{\min}$ & ECE & BAcc & Rec$_{\min}$ & ECE & BAcc & Rec$_{\min}$ & ECE & BAcc & Rec$_{\min}$ & ECE \\
\midrule
PneumoniaMNIST & 88.4 & 77.9 & 2.9 & 86.7 & 73.6 & 8.9 & 78.1 & 59.5 & 7.2 & 89.2 & 78.5 & 7.5 \\
DermaMNIST & 67.6 & 55.1 & 2.4 & 82.8 & 75.4 & 6.5 & 42.7 & 8.7 & 2.4 & 72.4 & 47.8 & 9.0 \\
BreastMNIST & 81.9 & 69.0 & 6.5 & 83.6 & 72.2 & 10.8 & 73.6 & 54.0 & 6.1 & 87.6 & 79.4 & 8.4 \\
ChestMNIST & 50.4 & 0.9 & 0.6 & 54.7 & 10.0 & 0.8 & 50.1 & 0.2 & 0.7 & 53.9 & 8.4 & 0.9 \\
OCTMNIST & 82.9 & 52.5 & 5.3 & 94.2 & 81.5 & 2.9 & 61.7 & 14.1 & 14.3 & 88.4 & 69.2 & 8.2 \\
RetinaMNIST & 54.0 & 25.0 & 7.2 & 53.3 & 28.3 & 27.7 & 41.2 & 18.3 & 13.9 & 52.2 & 31.7 & 27.2 \\
TissueMNIST & 49.3 & 41.6 & 2.0 & 67.0 & 59.0 & 1.4 & 37.1 & 28.6 & 2.3 & 64.3 & 59.6 & 6.8 \\
dr\_uwf & 54.1 & -- & 29.5 & 36.9 & -- & 27.1 & 53.2 & -- & 23.3 & 41.9 & -- & 45.3 \\
fundus & 90.5 & 87.3 & 2.1 & 90.4 & 88.8 & 6.9 & 81.0 & 71.4 & 3.4 & 89.0 & 85.6 & 7.4 \\
glaucoma & 55.1 & 11.8 & 6.2 & 60.9 & 22.9 & 11.7 & 56.2 & 13.7 & 6.7 & 58.0 & 17.0 & 12.9 \\
mammo\_calc & 70.3 & 64.1 & 8.5 & 70.0 & 65.1 & 21.7 & 66.3 & 51.2 & 4.5 & 69.0 & 66.7 & 24.6 \\
mammo\_mass & 75.3 & 74.8 & 6.2 & 69.6 & 68.7 & 20.1 & 62.9 & 59.0 & 5.6 & 68.8 & 58.5 & 24.6 \\
skinl\_derm & 43.0 & -- & 13.2 & 38.9 & -- & 23.3 & 17.0 & -- & 12.9 & 33.4 & -- & 26.6 \\
skinl\_photo & 33.0 & -- & 19.6 & 29.5 & -- & 28.6 & 11.8 & -- & 19.0 & 21.7 & -- & 37.6 \\
aml & 40.0 & -- & 2.4 & 58.4 & -- & 2.4 & 34.4 & -- & 3.6 & 53.4 & -- & 3.1 \\
\bottomrule
\end{tabular}}}

\vspace{0.6em}
{\scalebox{0.8}{
\begin{tabular}{lcccccc}
\toprule
\multicolumn{7}{l}{(b) All models, means over the datasets}\\
 & \multicolumn{3}{c}{LP} & \multicolumn{3}{c}{SFT} \\
\cmidrule(lr){2-4}\cmidrule(lr){5-7}
Model & BAcc & Rec$_{\min}$ & ECE & BAcc & Rec$_{\min}$ & ECE \\
\midrule
VGG16 & 60.1 & 49.6 & 9.0 & 68.6 & 62.0 & 15.7 \\
DenseNet-121 & 60.7 & 52.0 & 9.9 & 69.6 & 63.4 & 12.9 \\
Inception-v3 & 54.8 & 42.6 & 11.6 & 68.0 & 61.7 & 15.6 \\
ResNet-18 & 56.3 & 43.6 & 8.2 & 68.6 & 61.9 & 12.7 \\
EfficientNet-B4 & 57.3 & 48.9 & 10.0 & 67.9 & 63.7 & 13.5 \\
\rC{Inception-ResNet-v2} & 57.7 & 46.1 & 7.1 & 70.0 & 64.6 & 13.6 \\
ViT-B/16 & 66.7 & 59.1 & 7.3 & 70.9 & 64.4 & 13.4 \\
CLIP ViT-B/16 & 65.4 & 57.2 & 7.2 & 71.0 & 68.4 & 13.1 \\
SAM-C ViT-B/16 & 65.5 & 57.6 & 6.6 & 71.4 & 68.5 & 13.9 \\
SAM ViT-B/16 & 39.7 & 12.9 & 12.3 & 66.5 & 60.1 & 15.8 \\
EVA-02 ViT-B/14 & 63.9 & 53.3 & 7.0 & 71.9 & 66.3 & 14.2 \\
OpenAI ViT-B/16 & 62.4 & 51.3 & 6.9 & 70.1 & 65.2 & 14.6 \\
DINO ViT-B/16 & 68.1 & 62.4 & 9.3 & 70.7 & 67.0 & 13.2 \\
DINO ViT-S/16 & 67.7 & 61.5 & 8.7 & 70.6 & 67.2 & 14.0 \\
DINOv2 ViT-B/14 & 68.7 & 61.2 & 6.3 & 72.1 & 67.9 & 10.8 \\
DINOv2 ViT-S/14 & 66.2 & 60.7 & 7.6 & 70.2 & 64.2 & 12.1 \\
\bottomrule
\end{tabular}}}
\end{table*}

\clearpage
\section{GradCAM maps}
\begin{figure*}[h!]
\begin{center}
  \includegraphics[scale=0.32]{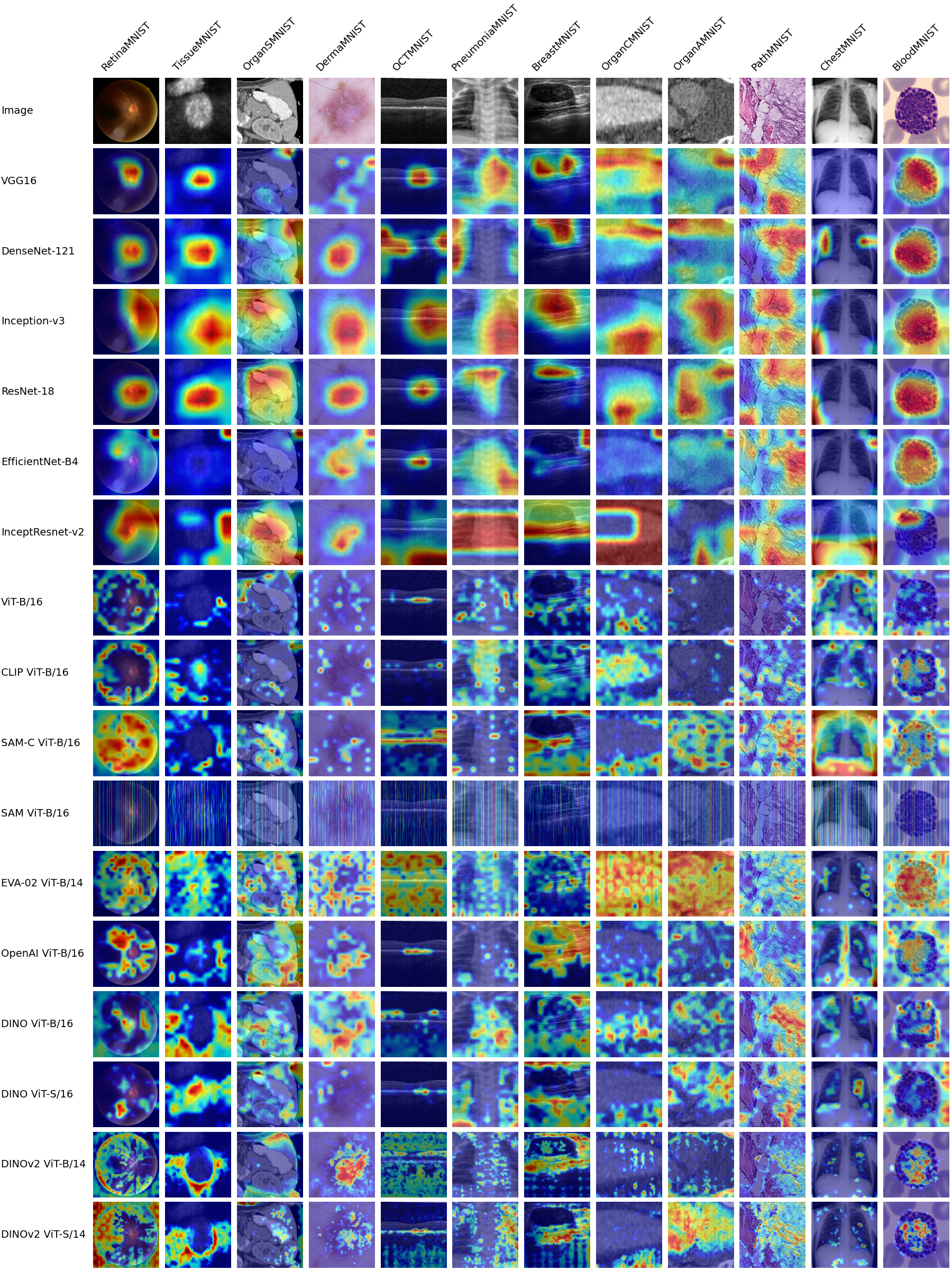}
  \caption{Comparing GradCAM maps from 16 models on 12 samples, one from each of the 12 MedMNIST datasets. \rC{The maps come from SFT runs in which only the encoder was trained (the linear head was kept at its random initialization) and the encoder learning rate was selected on test accuracy.}}
  \label{fig:gradcam_selected}
  \end{center}
\end{figure*}

Fig. \ref{fig:gradcam_selected} compares GradCAM maps from 16 models on 12 samples, respectively from 12 MedMNIST datasets.

\newpage
\clearpage
\rE{\section{Comparison of Training Pipelines with Doerrich \etal}\label{appendix:pipeline}
Doerrich \etal\ \cite{doerrich2024rethinking} fine-tuned VFMs on MedMNIST+ with AdamW, a learning rate of $10^{-4}$ for all models, a single-cycle cosine annealing schedule and 100 epochs with early stopping, whereas we tune the (constant) encoder learning rate per model. For the eight models evaluated in both studies, our mean LP accuracies over the 12 MedMNIST+ datasets at $224\times224$ differed from the means reported by Doerrich \etal\ by $-1.5$ to $+0.9$ points, whereas our mean SFT accuracies were higher by $0.7$ to $6.1$ points ($2.1$ points for the four CNNs and $3.6$ points for the four ViTs on average); for instance, ViT-B/16 reached an accuracy of $90.81\pm1.98$ on BreastMNIST in our pipeline versus $83.76\pm1.09$ in theirs. In their study, the four CNNs averaged $1.1$ points above the four ViTs under SFT, and the authors concluded that CNNs outperform ViTs under end-to-end training; in ours, the four ViTs averaged $0.4$ points above the four CNNs, and CLIP ViT-B/16, DINO ViT-B/16 and ViT-B/16 had the three highest SFT accuracies of the eight models.

To separate the effect of the schedule from that of the learning rate, we also fine-tuned all 16 models on DermaMNIST with a cosine schedule that anneals the encoder and head learning rates to zero over the 5,000 iterations, under the protocol of the benchmark (head trained, learning rate selected from the same grid on the validation accuracy of the first seed, three seeds; lower block of Table~\ref{tab:organa_results1}). With a tuned learning rate, the two schedules did not differ significantly: averaged over the 16 models, the differences (cosine minus constant) were $+0.13$ accuracy points ($p=0.683$, cosine higher for 6 of 16 models), $+0.18$ AUC points ($p=0.211$, 10 of 16), $+0.28$ F1 points ($p=0.495$, 7 of 16) and $+0.28$ Kappa points ($p=0.744$, 7 of 16; paired Wilcoxon signed-rank tests across models), and the same learning rate was selected for 14 of the 16 models. The learning rate had a much larger effect. With the cosine schedule and a learning rate of $10^{-4}$ for every model, as in the study of Doerrich \etal, the test accuracy of the first seed was $7.6$ points lower on average for the ten ViTs (up to $14.1$ points for CLIP ViT-B/16; $10^{-5}$ was selected for nine of them) and $2.2$ points lower for the six CNNs than at the selected learning rate. At $10^{-4}$, the six CNNs therefore averaged $84.6\%$ and the ten ViTs $81.3\%$, i.e., the CNNs were ahead of the ViTs, as reported by Doerrich \etal, whereas at the selected learning rates the ViTs ($89.0\%$) were ahead of the CNNs ($86.9\%$). The learning rate, rather than the schedule, thus explains the different conclusions of the two studies on DermaMNIST.}

\clearpage
\section{Average Accuracy across All Datasets for Varying Image Sizes}

\begin{figure*}[h!]
    \centering
    \begin{tabular}{ccc}
        \includegraphics[width=0.6\columnwidth]{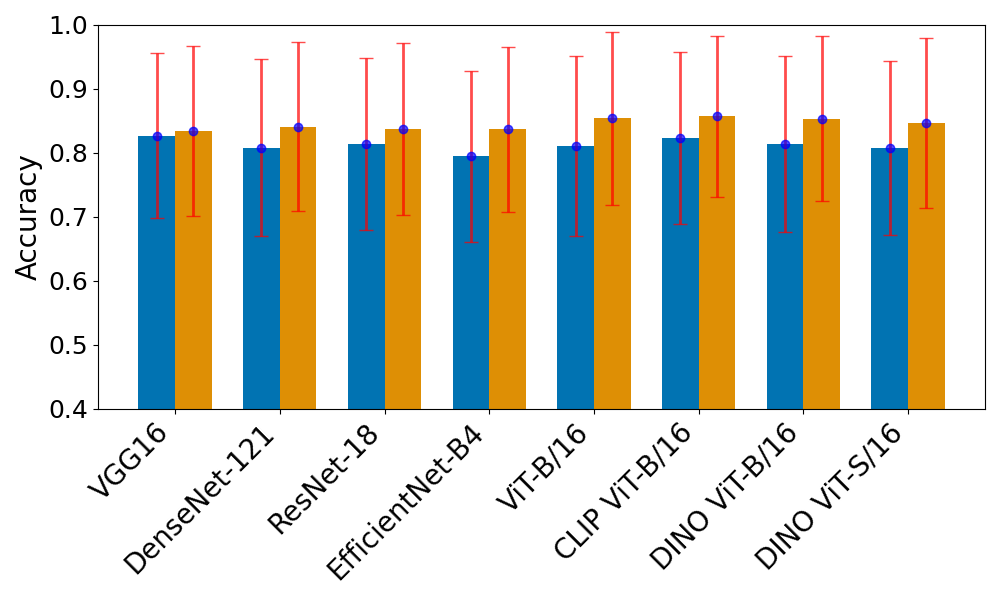}&
        \includegraphics[width=0.6\columnwidth]{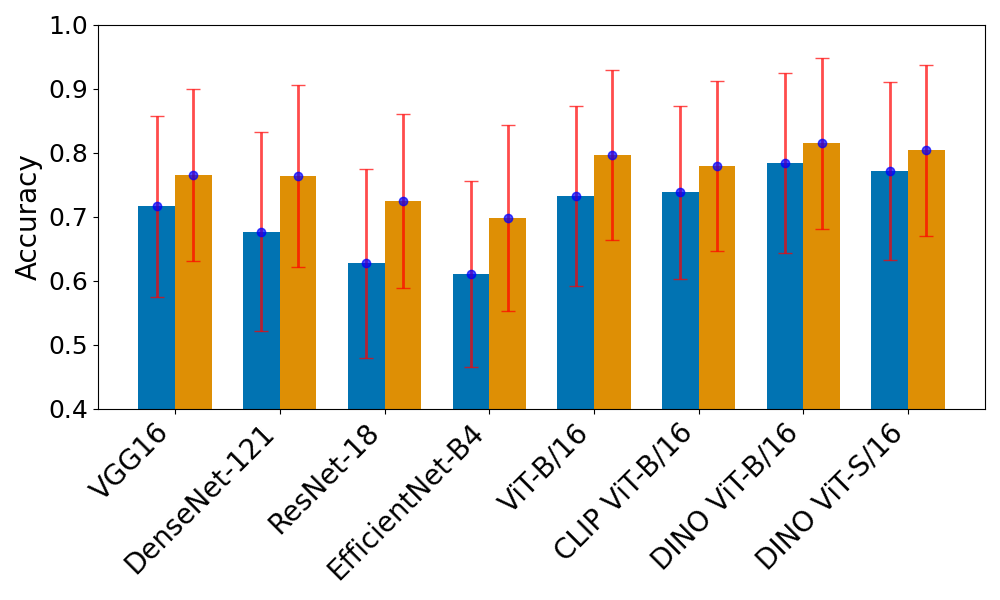}&
        \includegraphics[width=0.6\columnwidth]{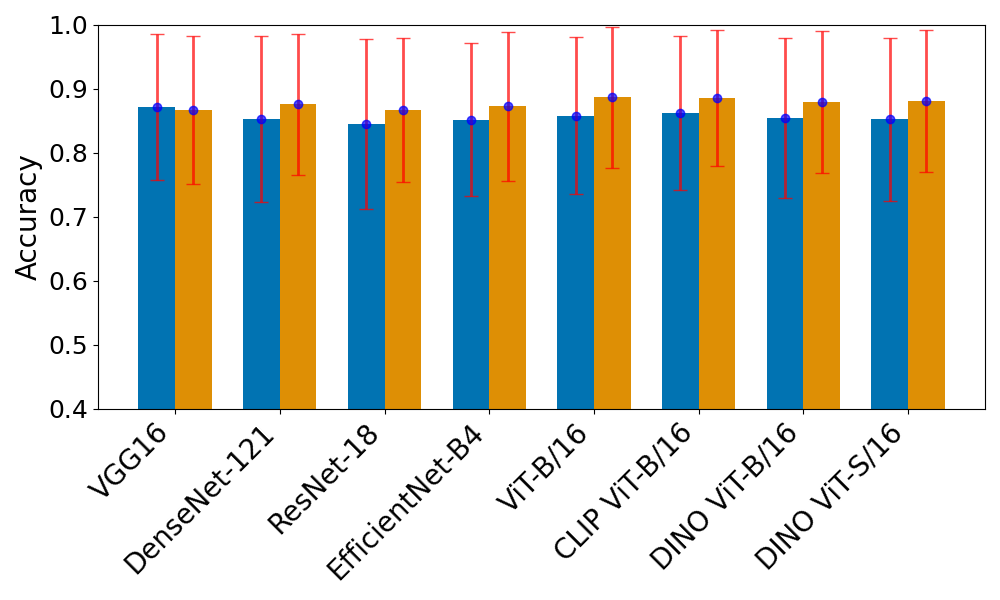}\\
        (a) SFT with IS $28\times 28$  & (b) LP with IS $28\times 28$ & (c) SFT with IS $64\times 64$  \\
        \includegraphics[width=0.6\columnwidth]{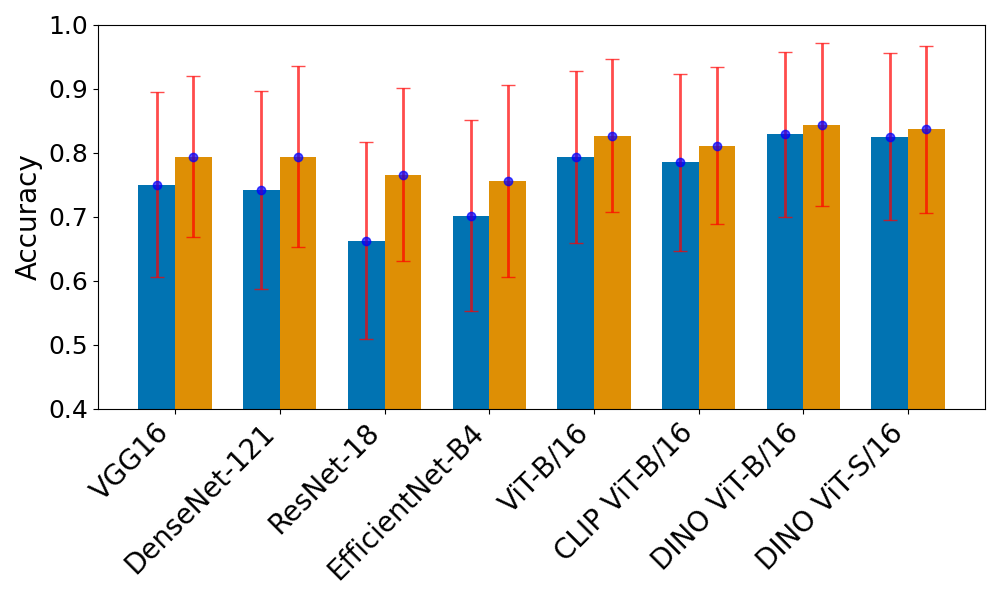}&\includegraphics[width=0.6\columnwidth]{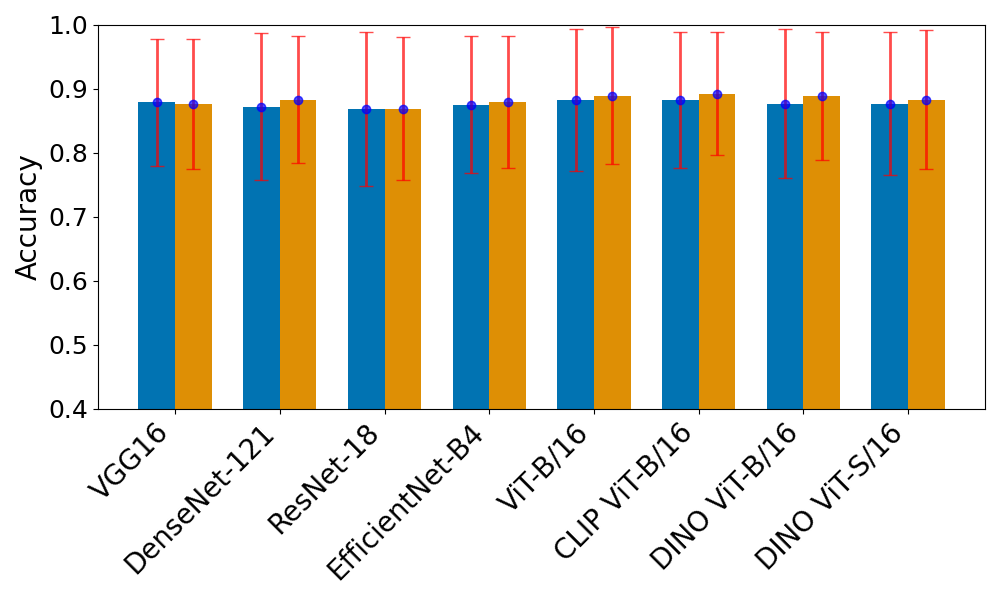}&
        \includegraphics[width=0.6\columnwidth]{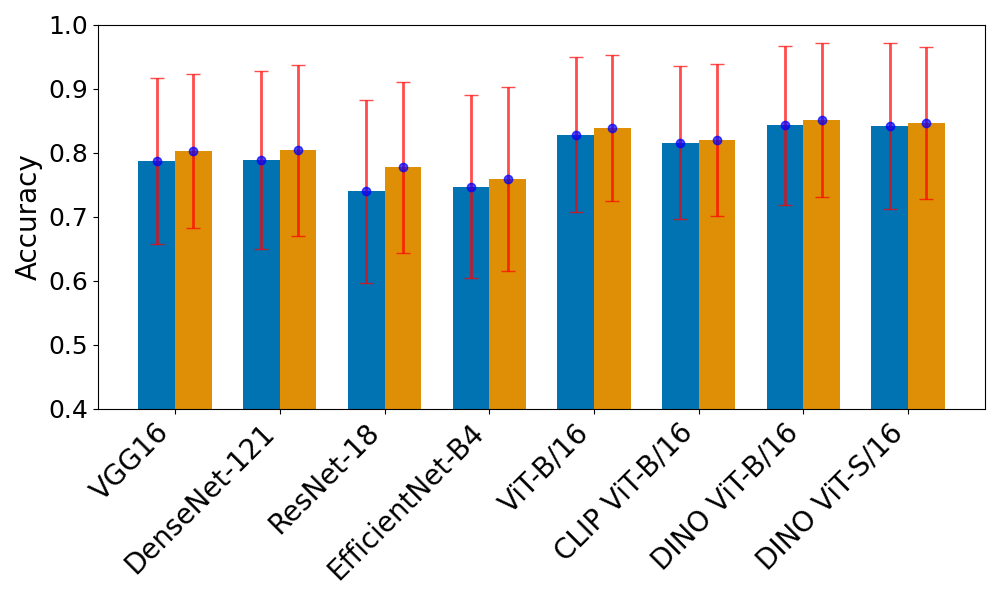}\\
        (d) LP with IS $64\times 64$ & (e) SFT with IS $128\times 128$  & (f) LP with IS $128\times 128$ \\
        \multicolumn{3}{c}{\includegraphics[width=0.7\columnwidth]{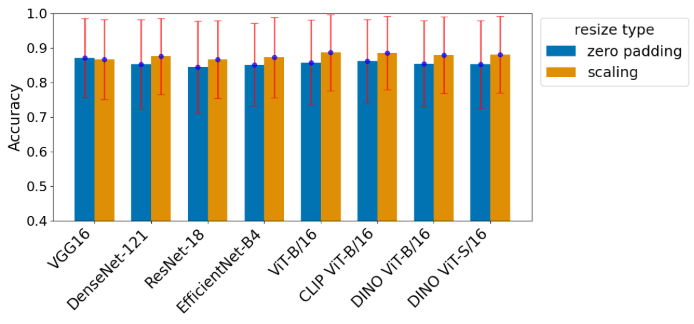}}\\
\end{tabular}
\caption{\rE{Comparison of average Acc across twelve MedMNIST datasets between zero-padding and scaling image resizing strategies under two training settings, SFT and LP, for image sizes (IS) of $28\times28$, $64\times64$ and $128\times128$ pixels. The performance gap between zero-padding and scaling narrows with increasing image size in both settings.}}
\label{fig:imgsize}
\end{figure*}

\begin{figure*}[ht!]
    \centering 
    \begin{tabular}{ccl}
        \includegraphics[width=0.8\columnwidth]{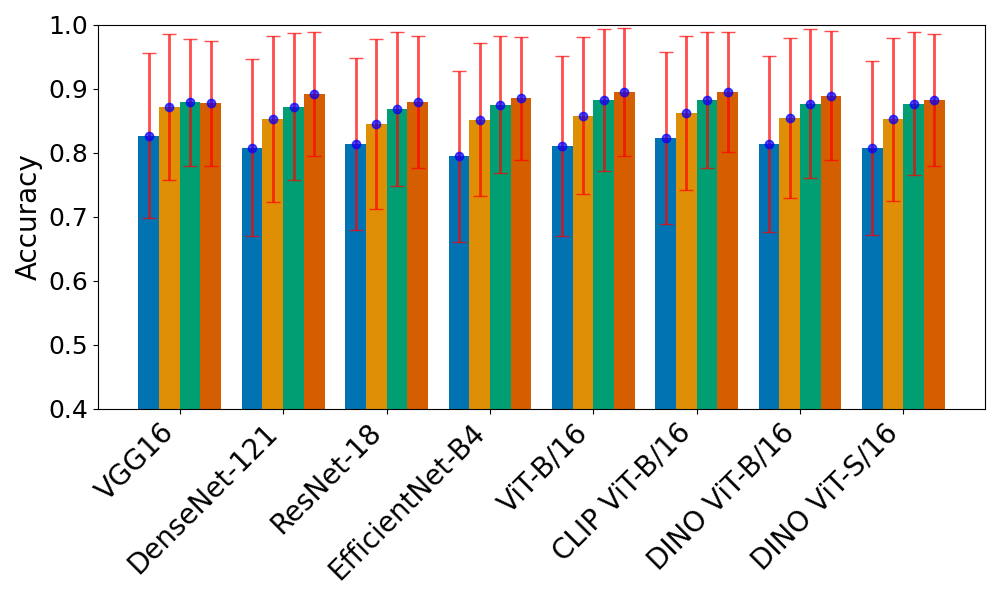}&
        \includegraphics[width=0.8\columnwidth]{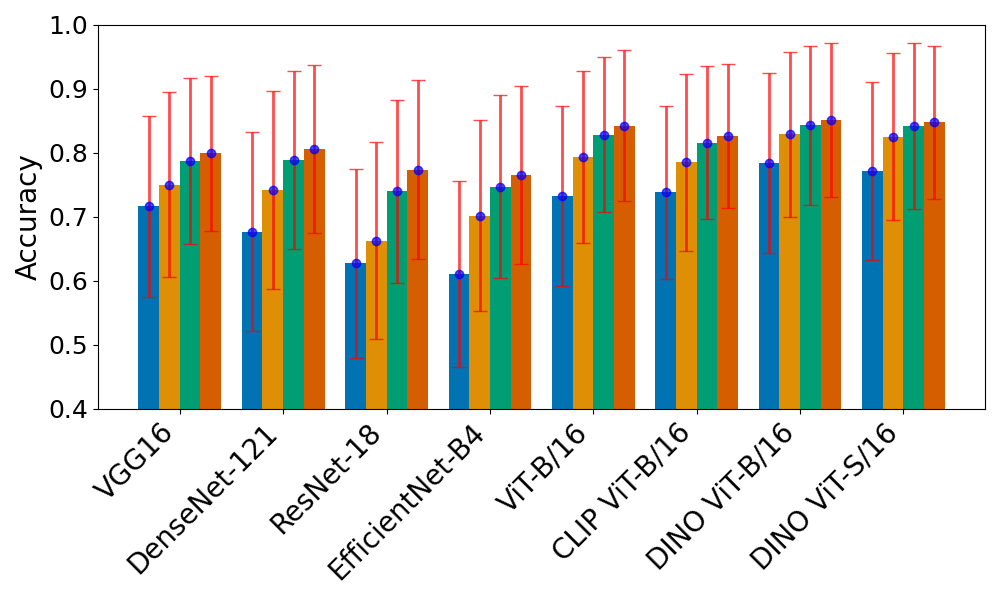}&
        \includegraphics[width=0.2\columnwidth]{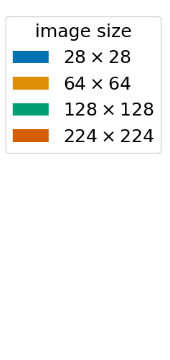}\\
        (a) SFT on MedMNIST using zero-padding  & (b) LP on MedMNIST using zero-padding &\\
        \includegraphics[width=0.8\columnwidth]{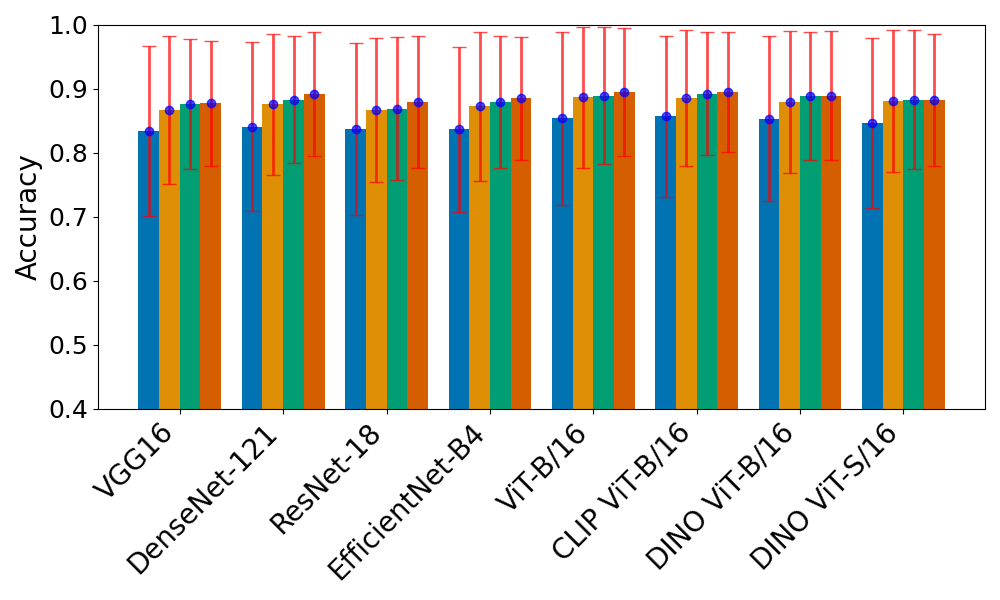}&
        \includegraphics[width=0.8\columnwidth]{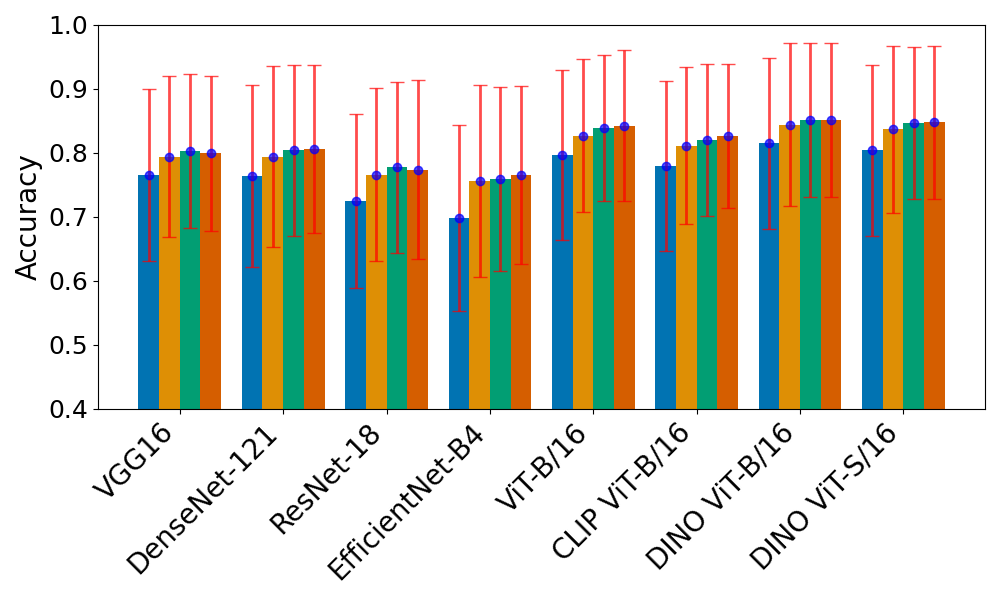}&\\
        (c) SFT on MedMNIST using scaling  & (d) LP on MedMNIST using scaling &\\
\end{tabular}
\caption{
% comparing the average Accuracy on 12 MedMNIST datasets with different image sizes under different training settings (\textit{i.e., SFT and LP}).
% It shows that accuracy tends to improve with larger image sizes under both resizing strategies.
Comparison of average Acc across twelve MedMNIST datasets for different input image sizes under two training settings: supervised fine-tuning (SFT) and linear probing (LP).
Accuracy generally increases with larger image sizes under both zero-padding and scaling resizing strategies, indicating that higher-resolution inputs provide richer discriminative information for model adaptation.
}
\label{fig:resize_strategy}
\end{figure*}

\rE{Small medical images must be enlarged to the fixed input size of FMs. We compared zero-padding and scaling (bilinear interpolation) under SFT and LP on the MedMNIST datasets at $28\times28$, $64\times64$ and $128\times128$ pixels for eight representative models (VGG16, DenseNet-121, ResNet-18, EfficientNet-B4, ViT-B/16, CLIP ViT-B/16, DINO ViT-B/16 and DINO ViT-S/16).} \rC{In these runs only the encoder was trained under SFT (the linear head was kept at its random initialization) and $lr_e$ was selected on test accuracy at $224\times224$; both strategies share this protocol, but the accuracies are not comparable with Table~1 of the main text.} \rE{Fig.~\ref{fig:imgsize} compares zero-padding and scaling for every model and image size, and} Figs.~\ref{fig:resize_strategy}(a)--(d) summarize the average Acc across all datasets for varying image sizes.
\rE{At $128\times128$, the two strategies did not differ significantly for most models (Wilcoxon signed-rank test, $p>0.01$; exceptions: ResNet-18 and ViT-B/16 under LP); at $28\times28$ and $64\times64$, scaling was generally better ($p<0.01$; exceptions: CLIP ViT-B/16 and DINO ViT-B/16 under LP at $64\times64$, VGG16 under SFT). The gap between the strategies narrowed with image size and was smaller under SFT than under LP.} Accuracy improved consistently with larger image sizes under both resizing approaches, though the gains between $64 \times 64$, $128 \times 128$, and $224 \times 224$ were modest.

\newpage
\clearpage
\section{Comparison Plots for \rC{Pseudo-Labeling} SSL \rA{and Pseudo-Label Analysis}}
\begin{figure*}[h!]
    \centering
    \begin{tabular}{ccc}
    \multicolumn{3}{c}{\includegraphics[width=1.4\columnwidth,height=0.9cm,keepaspectratio]{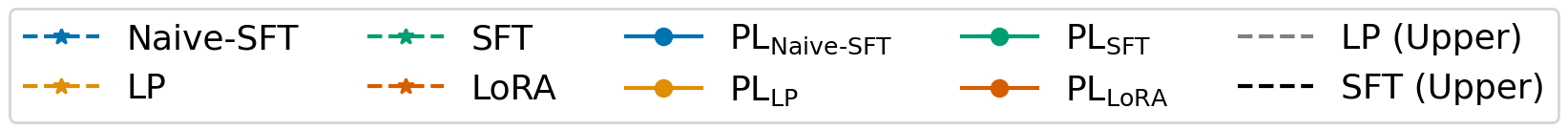}}\\
        \includegraphics[width=0.6\columnwidth]{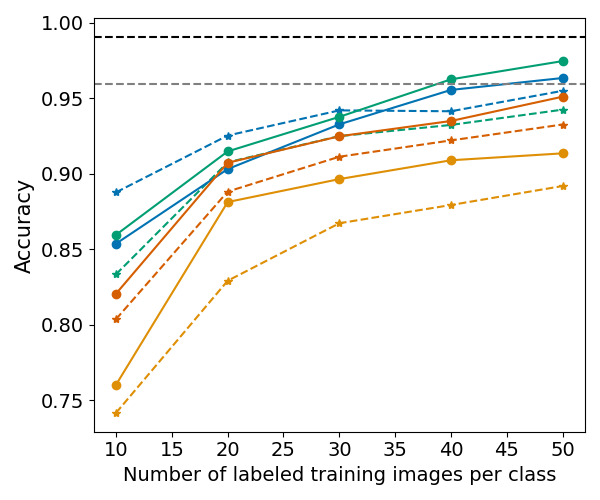}&
        \includegraphics[width=0.6\columnwidth]{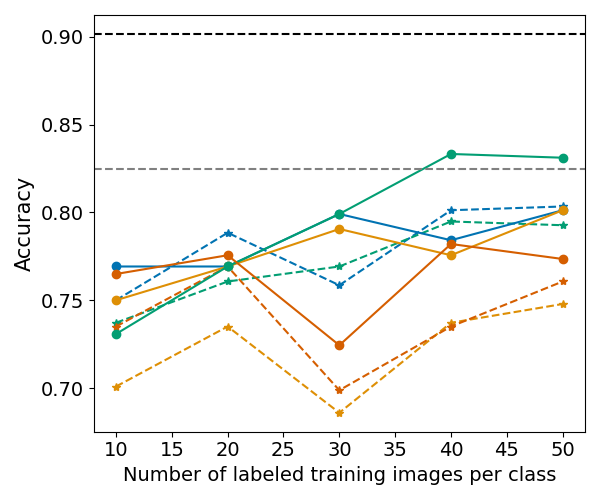}&\includegraphics[width=0.6\columnwidth]{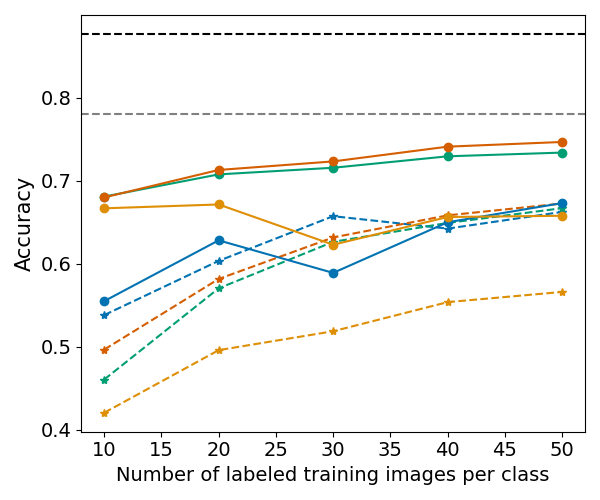}\\
        \small{(a) BloodMNIST}  & \small{(b) BreastMNIST} & \small{(c) DermaMNIST} \\
        \includegraphics[width=0.6\columnwidth]{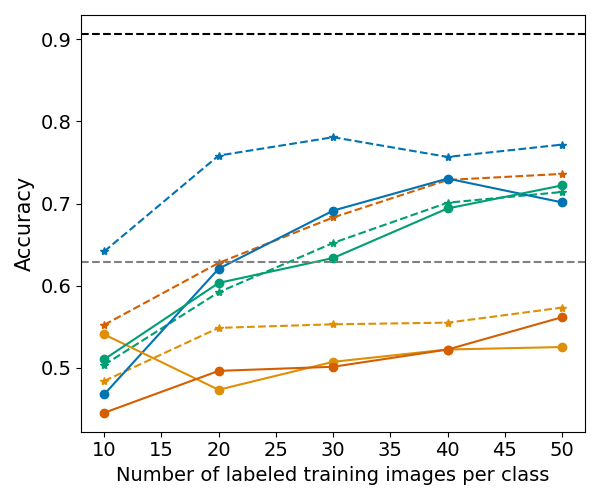}&
        \includegraphics[width=0.6\columnwidth]{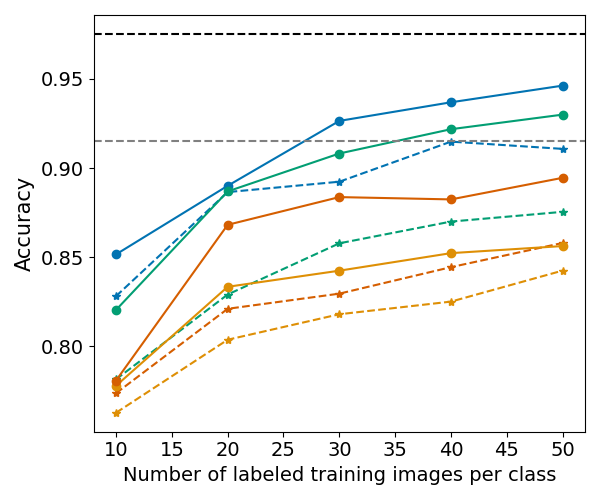}&
        \includegraphics[width=0.6\columnwidth]{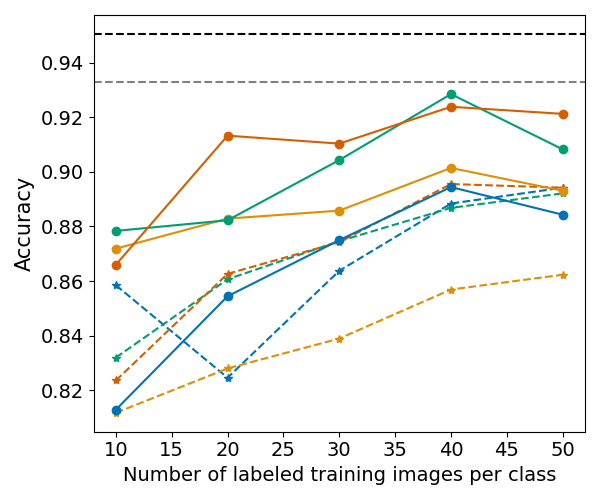}\\
        \small{(d) OCTMNIST}  & \small{(e) OrganAMNIST} & \small{(f) PathMNIST} \\
        \includegraphics[width=0.6\columnwidth]{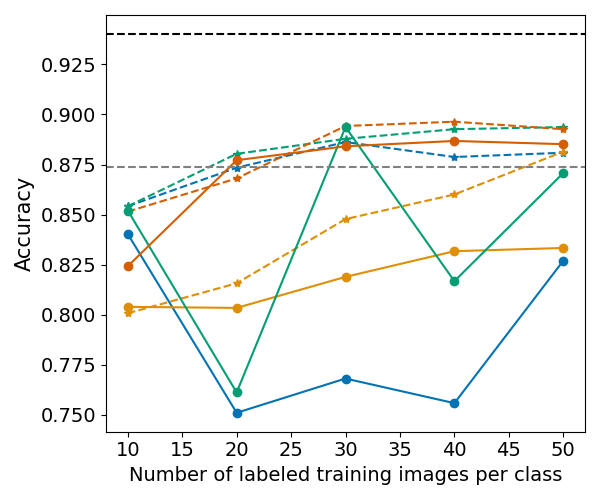}&
        \includegraphics[width=0.6\columnwidth]{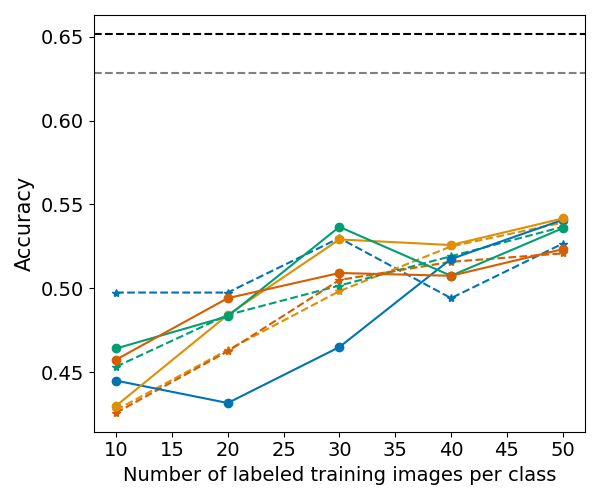}&
        \includegraphics[width=0.6\columnwidth]{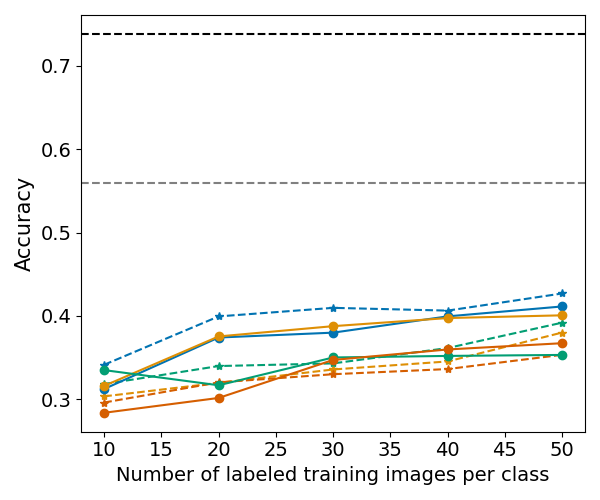}\\
        \small{(g) PneumoniaMNIST}  & \small{(h) RetinaMNIST} & \small{(i) TissueMNIST} \\
\end{tabular}
\caption{\rE{Accuracy of pseudo-labeling SSL with DenseNet-121 on nine datasets for 10 to 50 labeled samples per class. LP, SFT, \rA{Naive-SFT} and LoRA use labeled data only; PL$_{\mathrm{LP}}$, PL$_{\mathrm{SFT}}$, \rA{PL$_{\text{Naive-SFT}}$} and PL$_{\mathrm{LoRA}}$ additionally use unlabeled data through pseudo-labeling. LP (Upper) and SFT (Upper) use all labels and serve as upper bounds.} \rC{Learning rates were selected on validation accuracy (Section~3.2.2 of the main text); the linear head of SFT and PL$_{\mathrm{SFT}}$ was kept at its random initialization, and the upper bounds follow the same protocol. Each point is the mean over three seeds.}}
\label{fig:semi_densenet_acc}
\end{figure*}

\begin{figure*}[h!]
    \centering
    \begin{tabular}{ccc}
    \multicolumn{3}{c}{\includegraphics[width=1.4\columnwidth,height=0.9cm,keepaspectratio]{legend_up_rev.png}}\\
        \includegraphics[width=0.6\columnwidth]{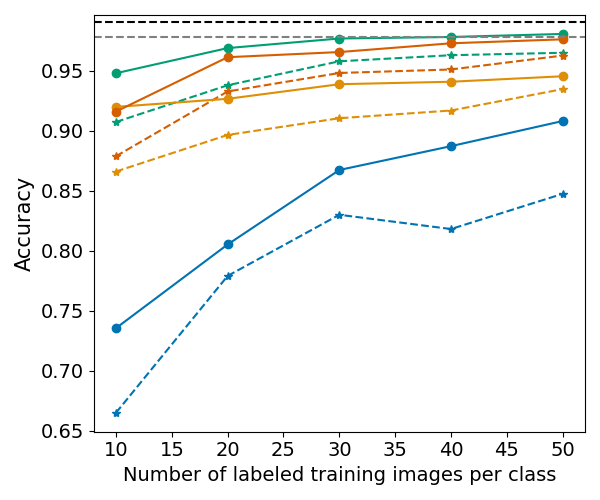}&
        \includegraphics[width=0.6\columnwidth]{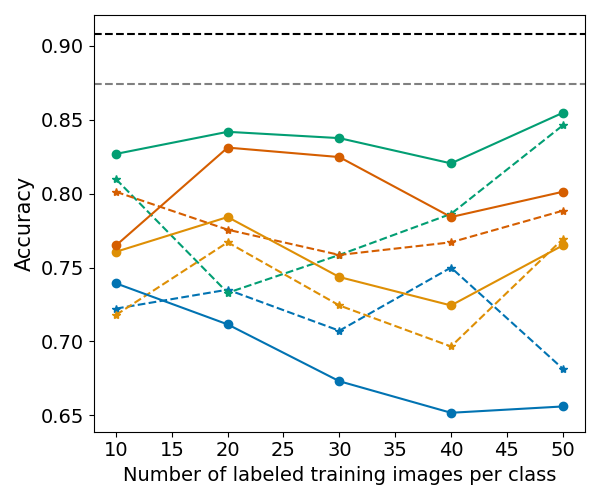}&\includegraphics[width=0.6\columnwidth]{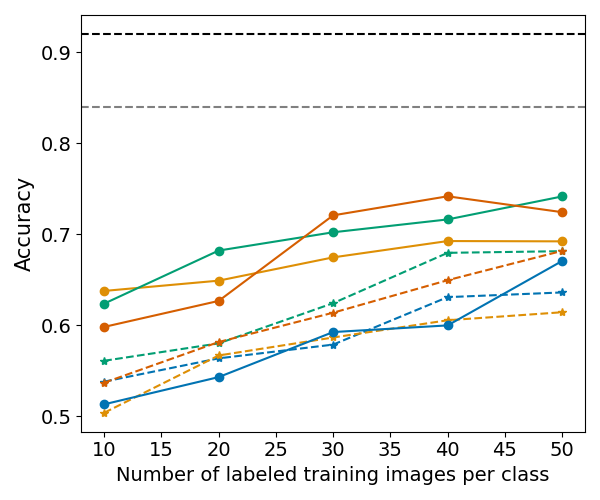}\\
        \small{(a) BloodMNIST}  & \small{(b) BreastMNIST} & \small{(c) DermaMNIST} \\
        \includegraphics[width=0.6\columnwidth]{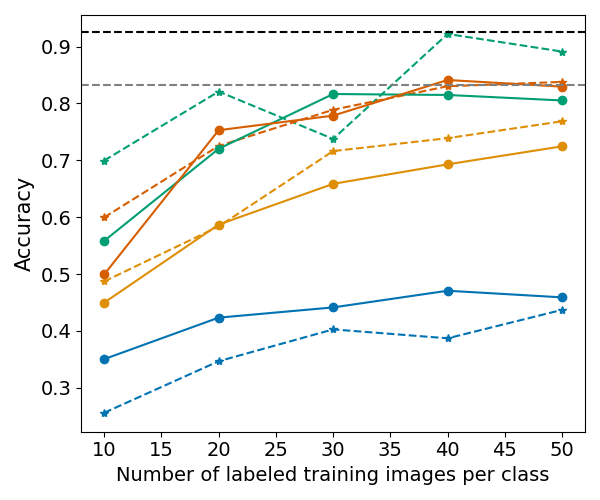}&
        \includegraphics[width=0.6\columnwidth]{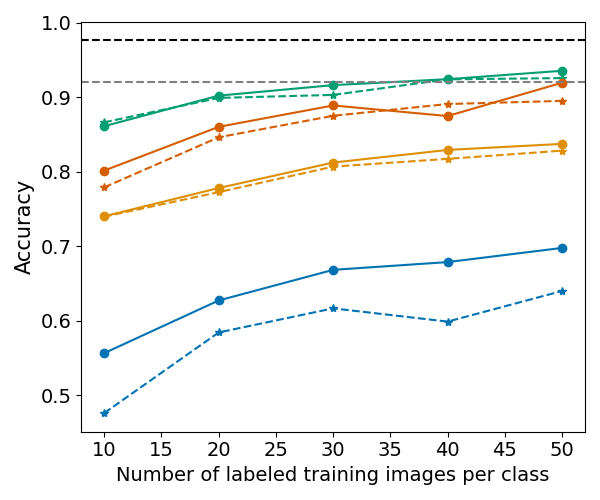}&
        \includegraphics[width=0.6\columnwidth]{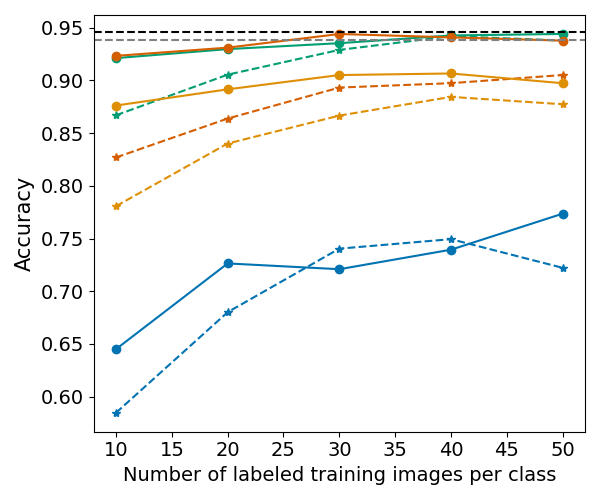}\\
        \small{(d) OCTMNIST}  & \small{(e) OrganAMNIST} & \small{(f) PathMNIST} \\
        \includegraphics[width=0.6\columnwidth]{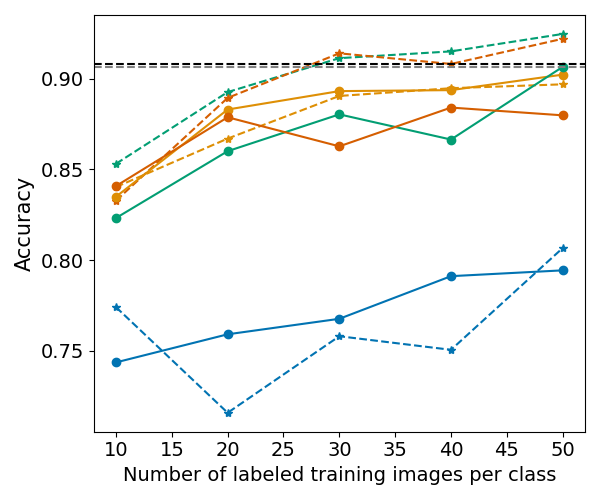}&
        \includegraphics[width=0.6\columnwidth]{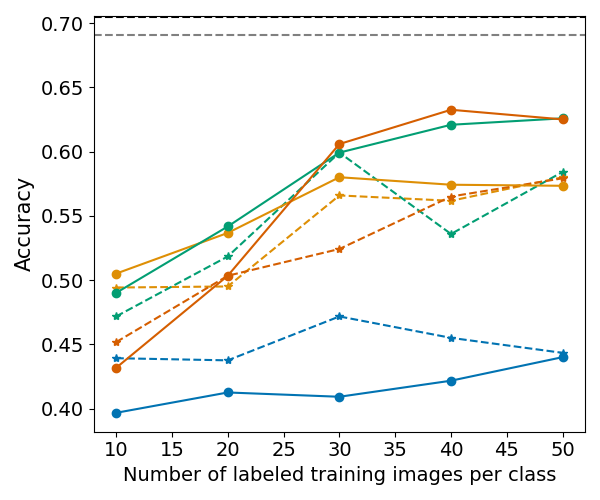}&
        \includegraphics[width=0.6\columnwidth]{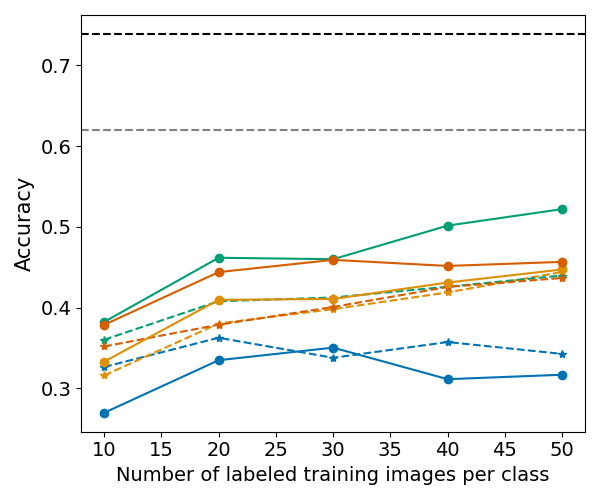}\\
        \small{(g) PneumoniaMNIST}  & \small{(h) RetinaMNIST} & \small{(i) TissueMNIST} \\
\end{tabular}
\caption{\rE{Accuracy of pseudo-labeling SSL with DINOv2 ViT-B/14 on nine datasets for 10 to 50 labeled samples per class.} \rC{Legend, learning-rate selection, head treatment and upper bounds as in Fig.~\ref{fig:semi_densenet_acc}; each point is the mean over three seeds.}}
\label{fig:semi_dinov2_acc}
\end{figure*}

\begin{figure*}[h!]
    \centering 
    \begin{tabular}{ccc}
    \multicolumn{3}{c}{\includegraphics[width=1.4\columnwidth,height=0.9cm,keepaspectratio]{legend_up_rev.png}}\\
        \includegraphics[width=0.6\columnwidth]{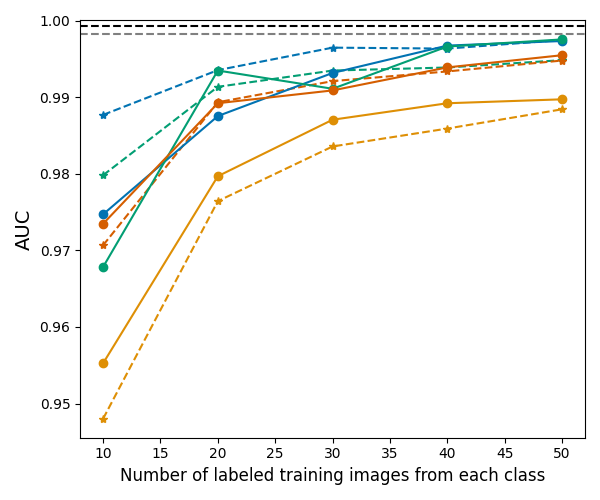}&
        \includegraphics[width=0.6\columnwidth]{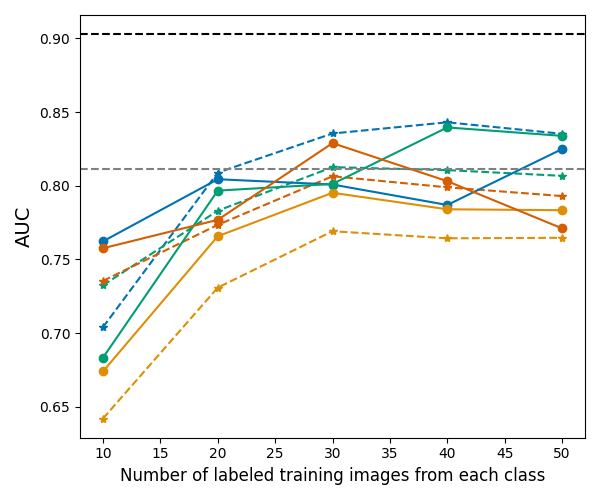}&\includegraphics[width=0.6\columnwidth]{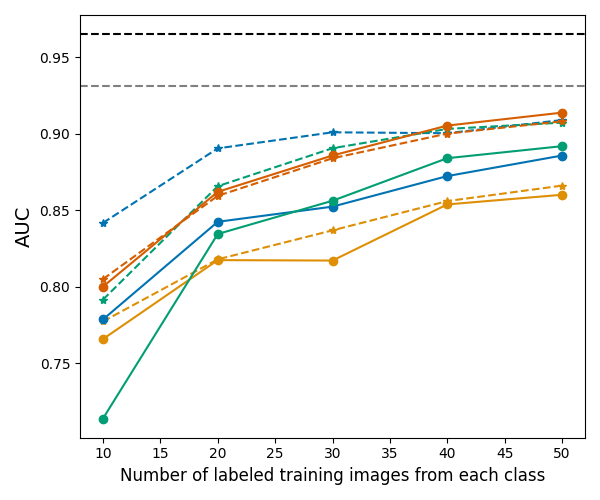}\\
        \small{(a) AUC on BloodMNIST}  & \small{(b) AUC on BreastMNIST} & \small{(c) AUC on DermaMNIST} \\
        \includegraphics[width=0.6\columnwidth]{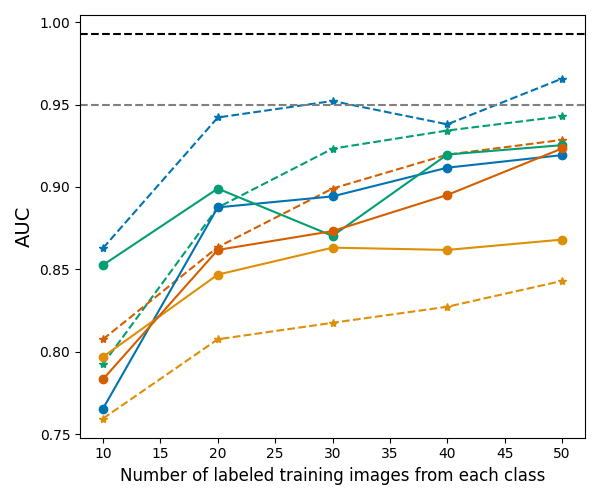}&
        \includegraphics[width=0.6\columnwidth]{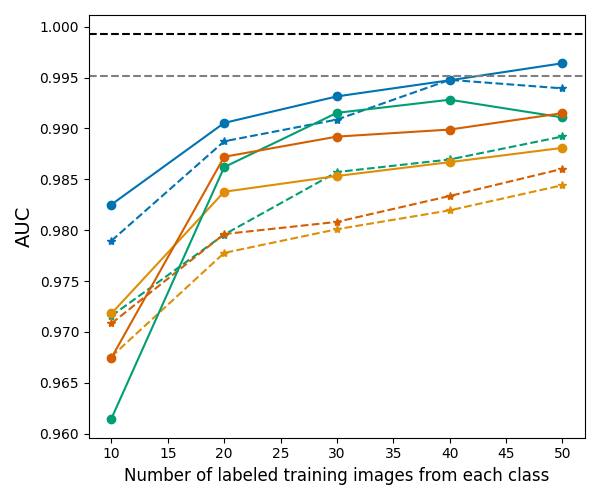}&
        \includegraphics[width=0.6\columnwidth]{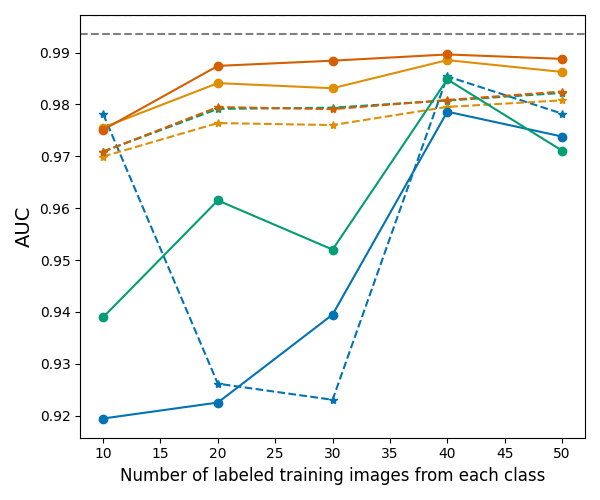}\\
        \small{(d) AUC on OCTMNIST}  & \small{(e) AUC on OrganAMNIST} & \small{(f) AUC on PathMNIST} \\
        \includegraphics[width=0.6\columnwidth]{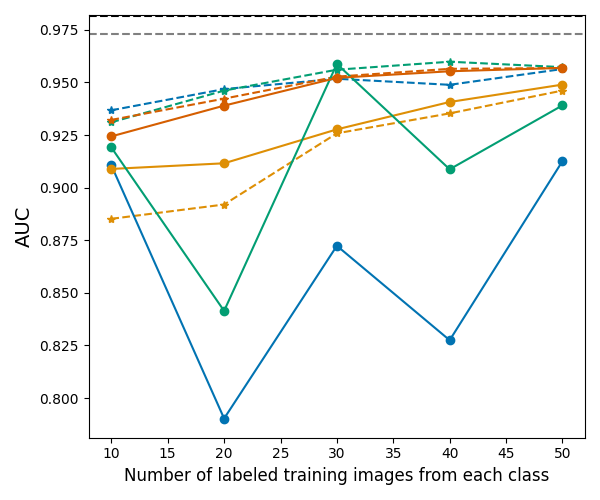}&
        \includegraphics[width=0.6\columnwidth]{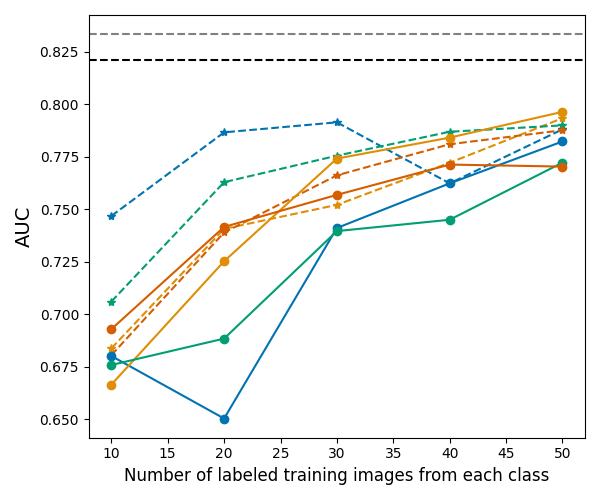}&
        \includegraphics[width=0.6\columnwidth]{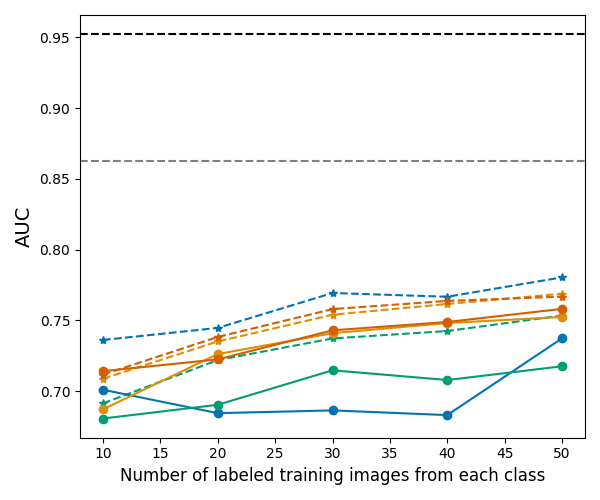}\\
        \small{(g) AUC on PneumoniaMNIST}  & \small{(h) AUC on RetinaMNIST} & \small{(i) AUC on TissueMNIST} \\
\end{tabular}
\caption{Comparing AUC for SSL using DenseNet-121 on 9 datasets. \rC{Learning rates were selected on validation accuracy; protocol as in Fig.~\ref{fig:semi_densenet_acc}.}}
\label{fig:semi_densenet_auc}
\end{figure*}

\begin{figure*}[h]
    \centering 
    \begin{tabular}{ccc}
    \multicolumn{3}{c}{\includegraphics[width=1.4\columnwidth,height=0.9cm,keepaspectratio]{legend_up_rev.png}}\\
        \includegraphics[width=0.6\columnwidth]{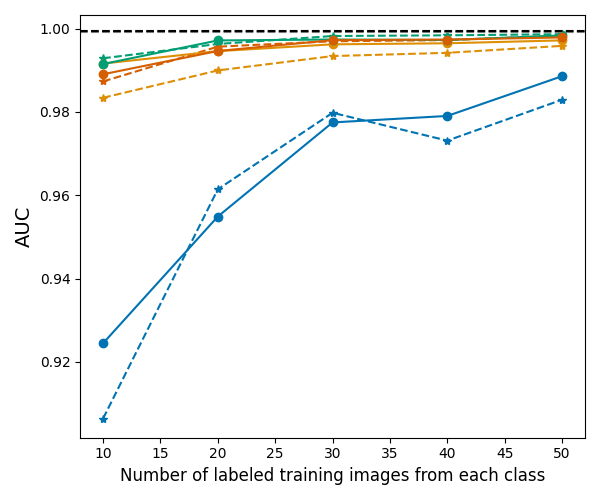}&
        \includegraphics[width=0.6\columnwidth]{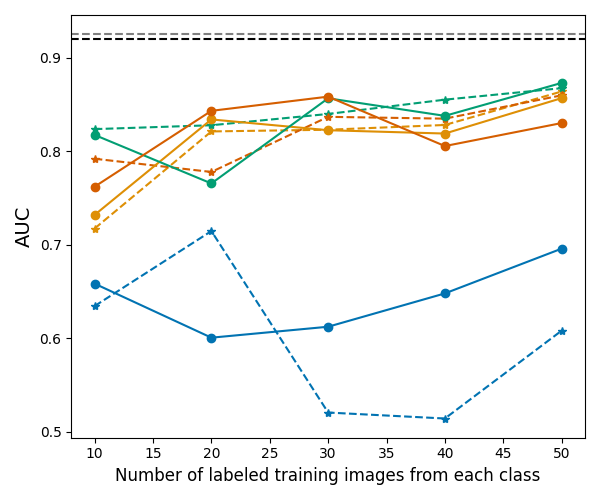}&\includegraphics[width=0.6\columnwidth]{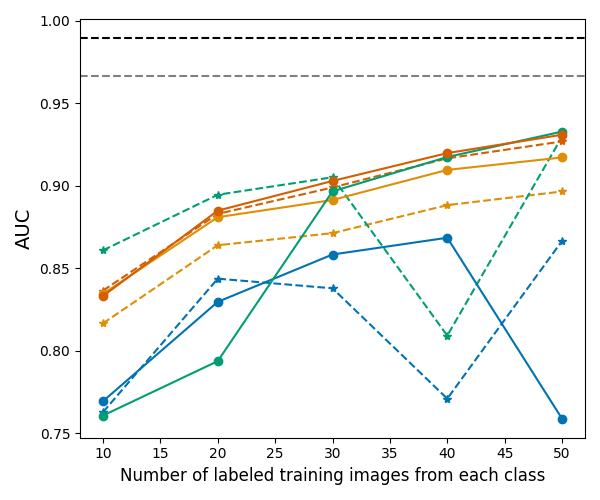}\\
        \small{(a) AUC on BloodMNIST}  & \small{(b) AUC on BreastMNIST} & \small{(c) AUC on DermaMNIST} \\
        \includegraphics[width=0.6\columnwidth]{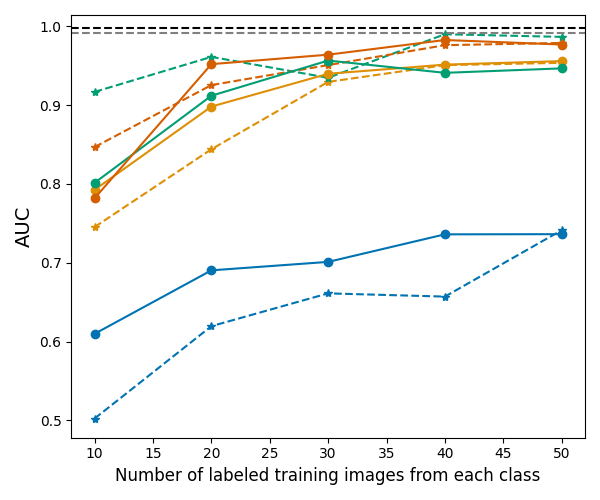}&
        \includegraphics[width=0.6\columnwidth]{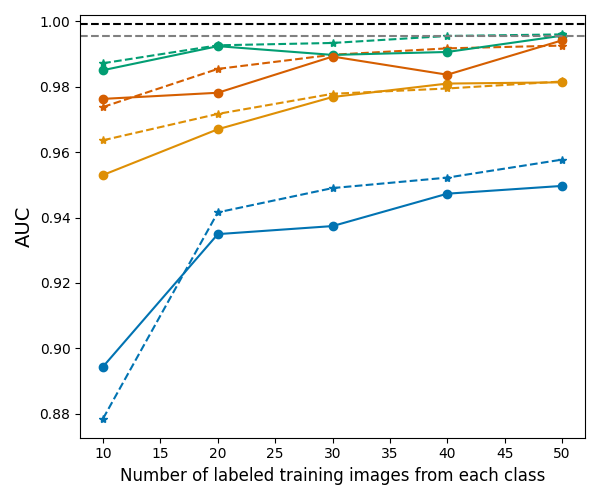}&
        \includegraphics[width=0.6\columnwidth]{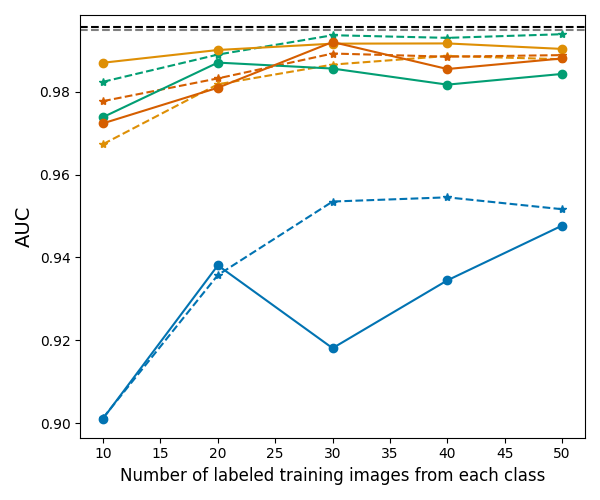}\\
        \small{(d) AUC on OCTMNIST}  & \small{(e) AUC on OrganAMNIST} & \small{(f) AUC on PathMNIST} \\
        \includegraphics[width=0.6\columnwidth]{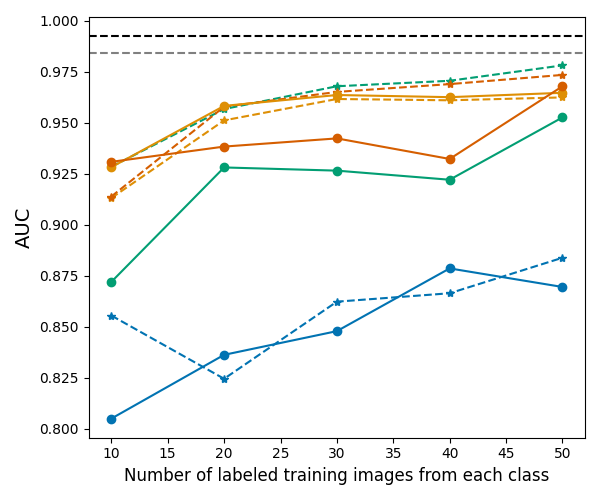}&
        \includegraphics[width=0.6\columnwidth]{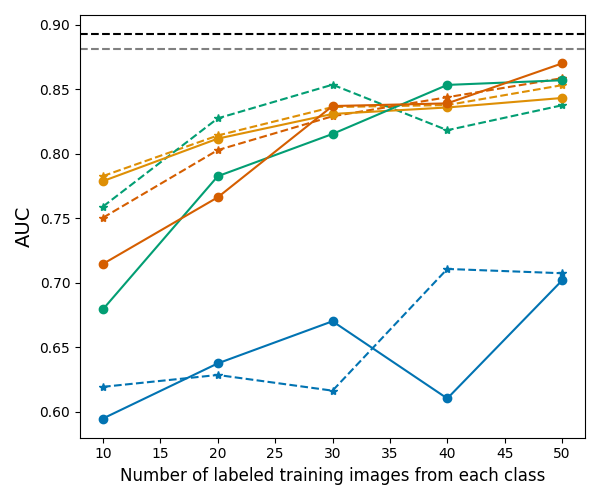}&
        \includegraphics[width=0.6\columnwidth]{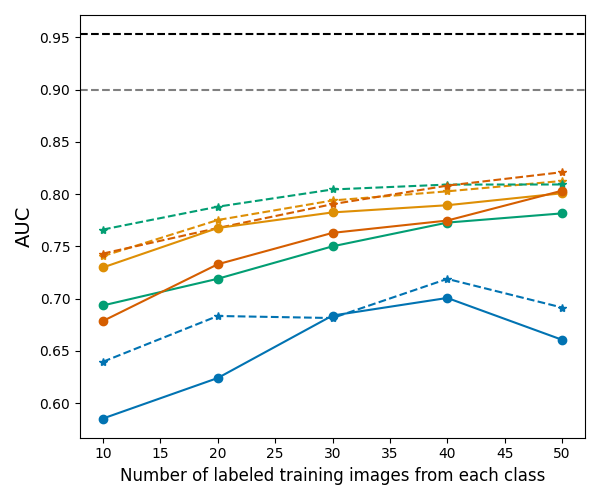}\\
        \small{(g) AUC on PneumoniaMNIST}  & \small{(h) AUC on RetinaMNIST} & \small{(i) AUC on TissueMNIST} \\
\end{tabular}
\caption{Comparing AUC for SSL using DINOv2 ViT-B/14 on 9 datasets. \rC{Learning rates were selected on validation accuracy; protocol as in Fig.~\ref{fig:semi_densenet_acc}.}}
\label{fig:semi_dinov2_auc}
\end{figure*}

\begin{figure*}[h]
    \centering 
    \begin{tabular}{ccc}
    \multicolumn{3}{c}{\includegraphics[width=1.4\columnwidth,height=0.9cm,keepaspectratio]{legend_up_rev.png}}\\
        \includegraphics[width=0.6\columnwidth]{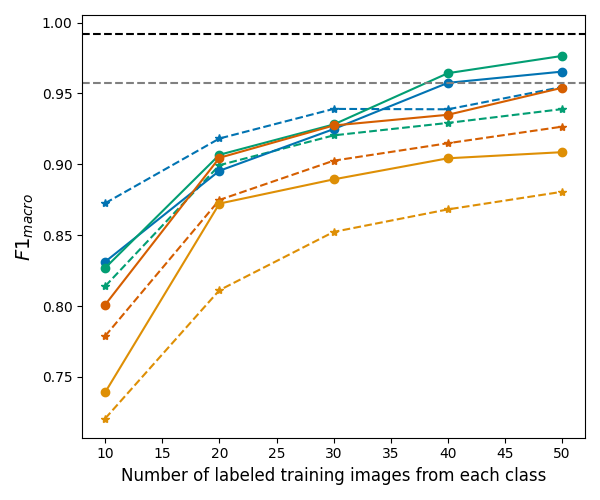}&
        \includegraphics[width=0.6\columnwidth]{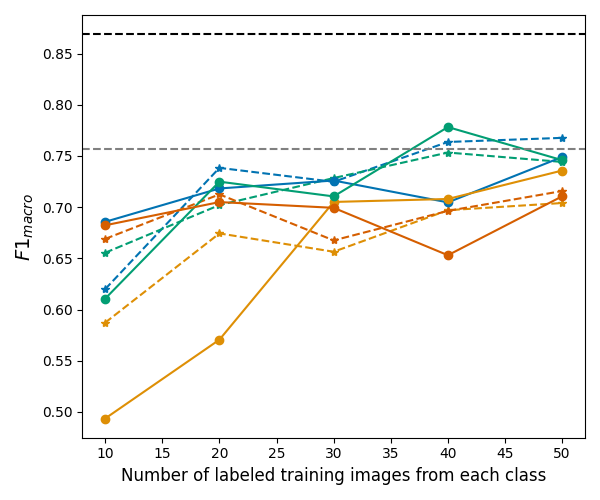}&\includegraphics[width=0.6\columnwidth]{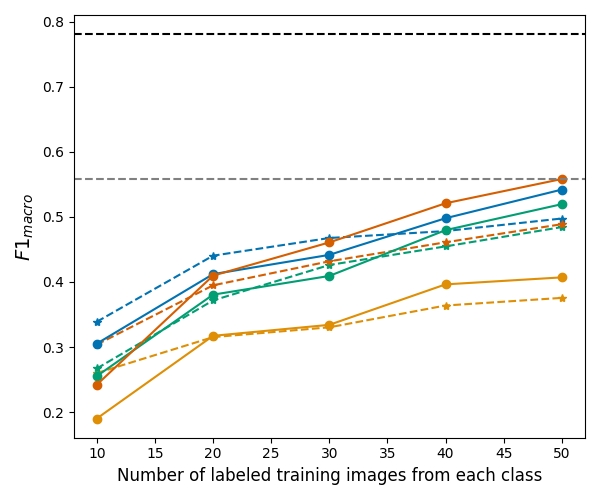}\\
        \small{(a) F1 on BloodMNIST}  & \small{(b) F1 on BreastMNIST} & \small{(c) F1 on DermaMNIST} \\
        \includegraphics[width=0.6\columnwidth]{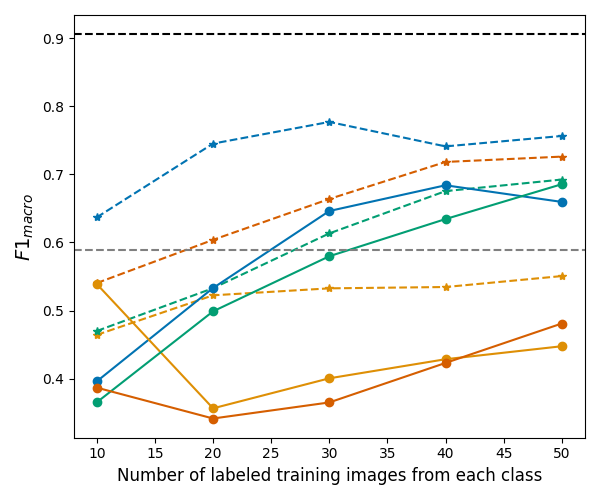}&
        \includegraphics[width=0.6\columnwidth]{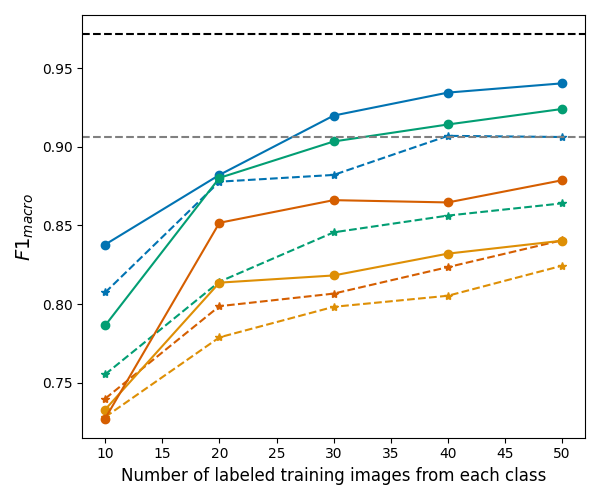}&
        \includegraphics[width=0.6\columnwidth]{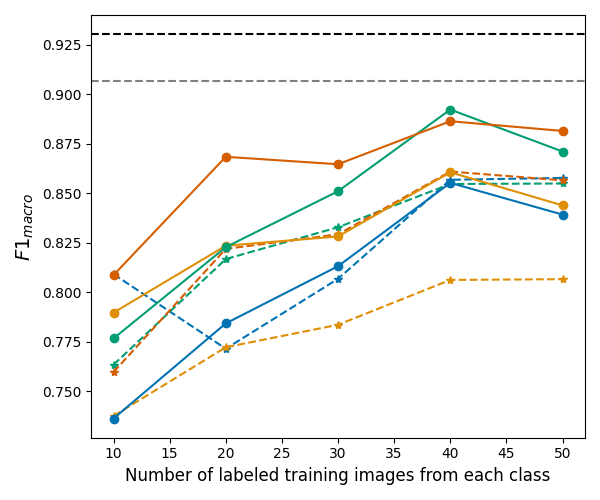}\\
        \small{(d) F1 on OCTMNIST}  & \small{(e) F1 on OrganAMNIST} & \small{(f) F1 on PathMNIST} \\
        \includegraphics[width=0.6\columnwidth]{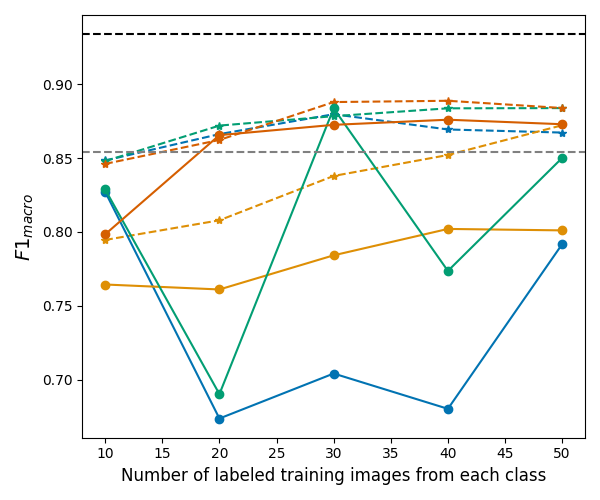}&
        \includegraphics[width=0.6\columnwidth]{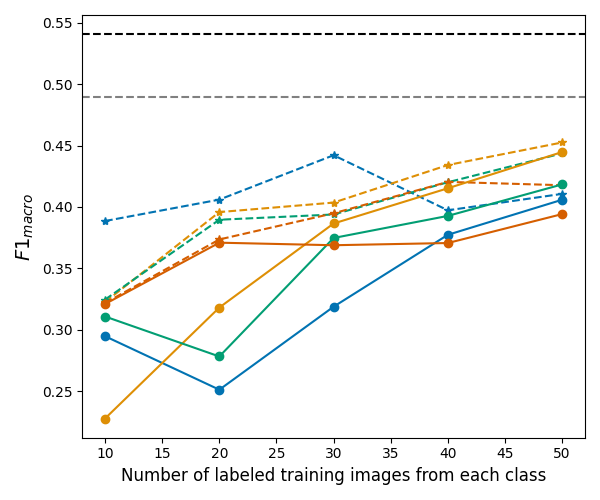}&
        \includegraphics[width=0.6\columnwidth]{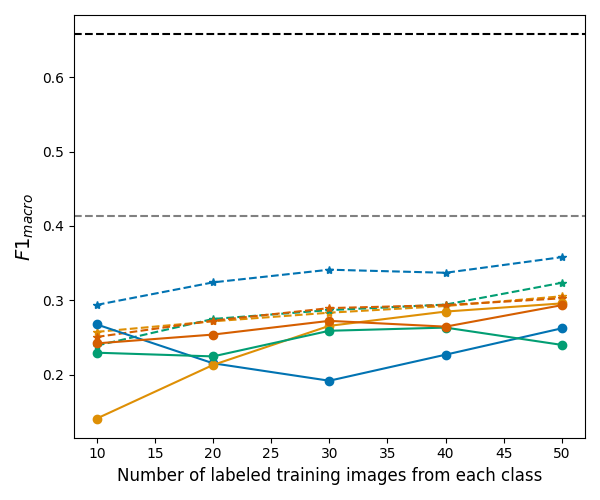}\\
        \small{(g) F1 on PneumoniaMNIST}  & \small{(h) F1 on RetinaMNIST} & \small{(i) F1 on TissueMNIST} \\
\end{tabular}
\caption{Comparing F1 for SSL using DenseNet-121 on 9 datasets. \rC{Learning rates were selected on validation accuracy; protocol as in Fig.~\ref{fig:semi_densenet_acc}.}}
\label{fig:semi_densenet_f1}
\end{figure*}

\begin{figure*}[h]
    \centering 
    \begin{tabular}{ccc}
    \multicolumn{3}{c}{\includegraphics[width=1.4\columnwidth,height=0.9cm,keepaspectratio]{legend_up_rev.png}}\\
        \includegraphics[width=0.6\columnwidth]{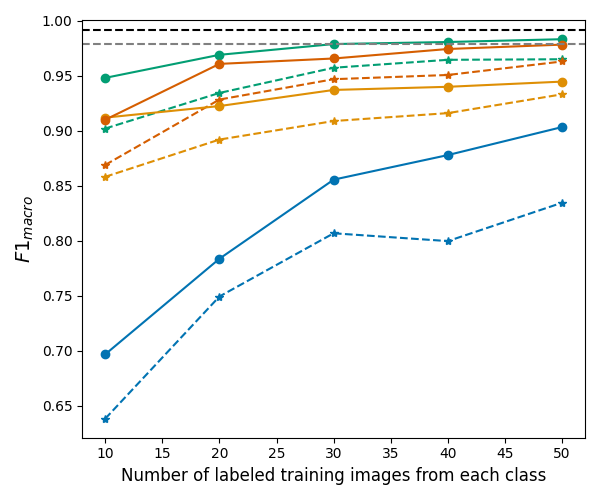}&
        \includegraphics[width=0.6\columnwidth]{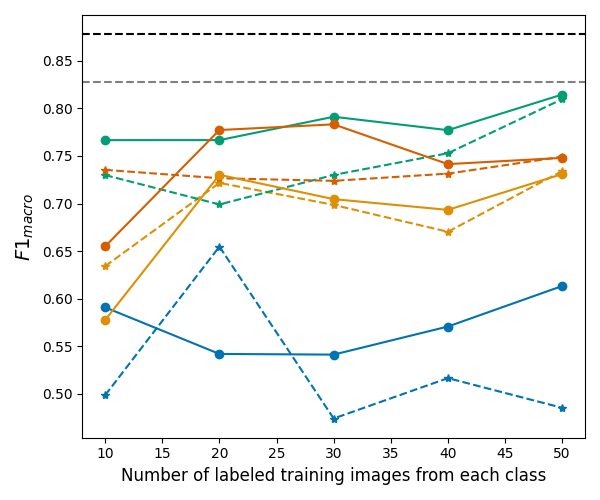}&\includegraphics[width=0.6\columnwidth]{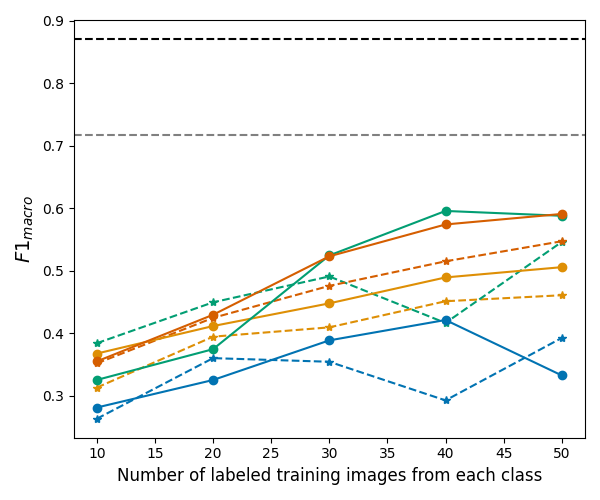}\\
        \small{(a) F1 on BloodMNIST}  & \small{(b) F1 on BreastMNIST} & \small{(c) F1 on DermaMNIST} \\
        \includegraphics[width=0.6\columnwidth]{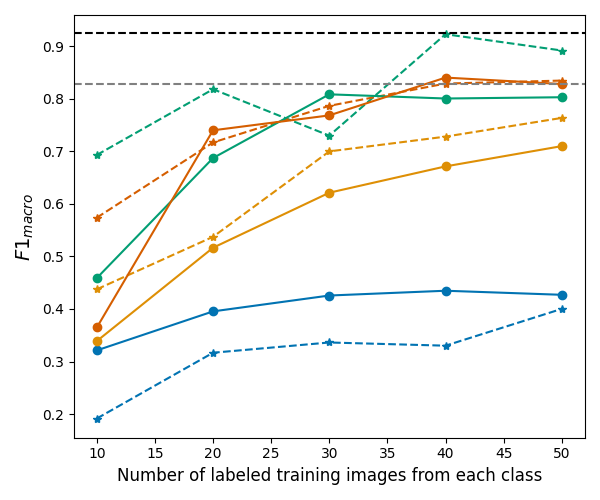}&
        \includegraphics[width=0.6\columnwidth]{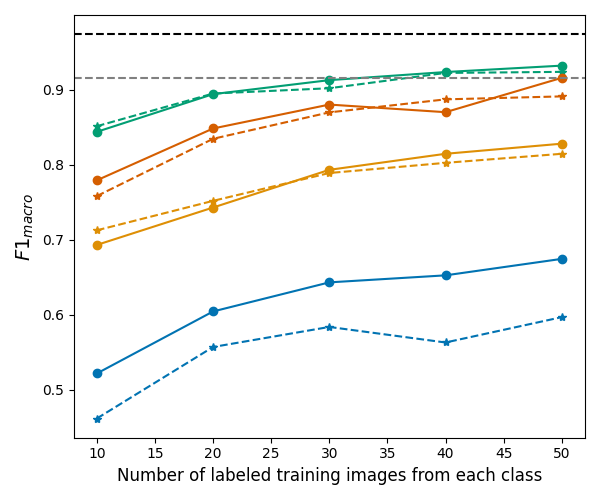}&
        \includegraphics[width=0.6\columnwidth]{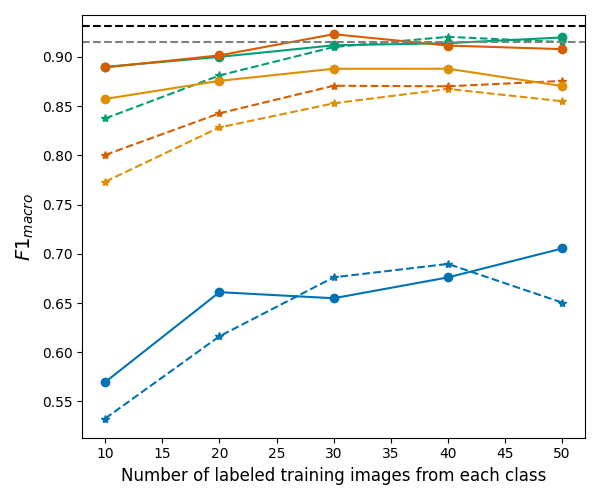}\\
        \small{(d) F1 on OCTMNIST}  & \small{(e) F1 on OrganAMNIST} & \small{(f) F1 on PathMNIST} \\
        \includegraphics[width=0.6\columnwidth]{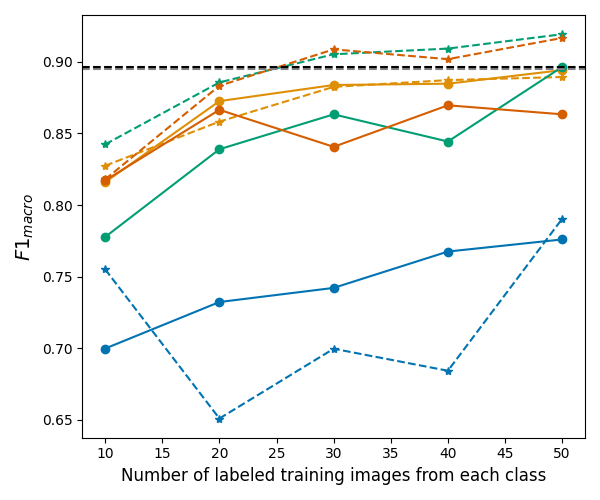}&
        \includegraphics[width=0.6\columnwidth]{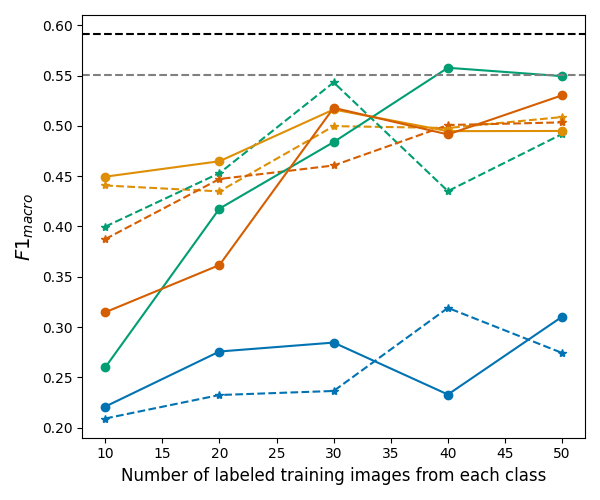}&
        \includegraphics[width=0.6\columnwidth]{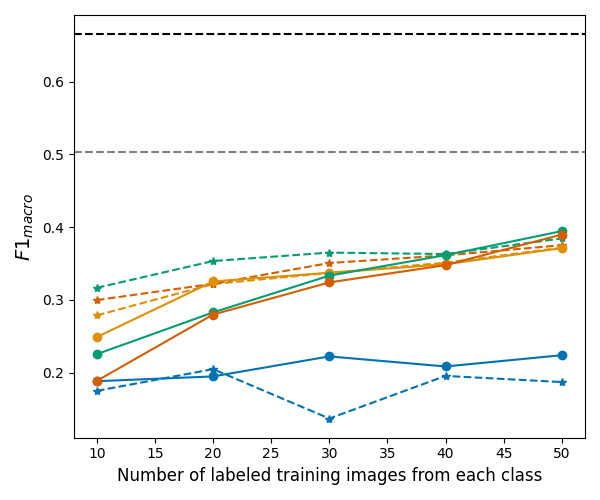}\\
        \small{(g) F1 on PneumoniaMNIST}  & \small{(h) F1 on RetinaMNIST} & \small{(i) F1 on TissueMNIST} \\
\end{tabular}
\caption{Comparing F1 for SSL using DINOv2 ViT-B/14 on 9 datasets. \rC{Learning rates were selected on validation accuracy; protocol as in Fig.~\ref{fig:semi_densenet_acc}.}}
\label{fig:semi_dinov2_f1}
\end{figure*}

\begin{figure*}[h]
    \centering 
    \begin{tabular}{ccc}
    \multicolumn{3}{c}{\includegraphics[width=1.4\columnwidth,height=0.9cm,keepaspectratio]{legend_up_rev.png}}\\
        \includegraphics[width=0.6\columnwidth]{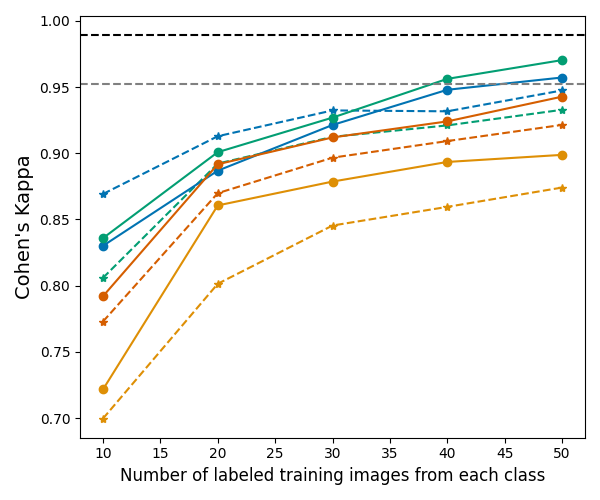}&
        \includegraphics[width=0.6\columnwidth]{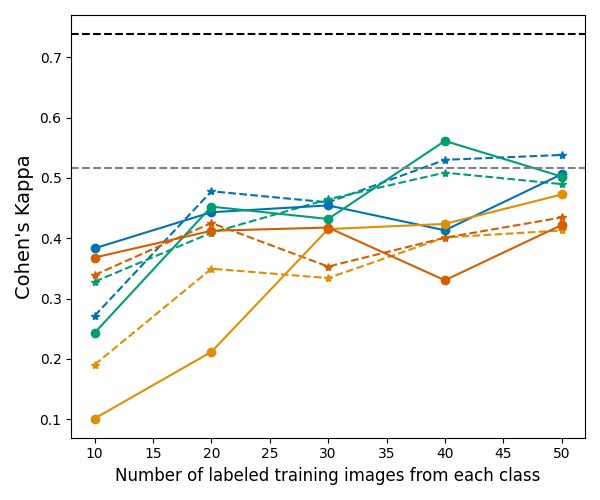}&\includegraphics[width=0.6\columnwidth]{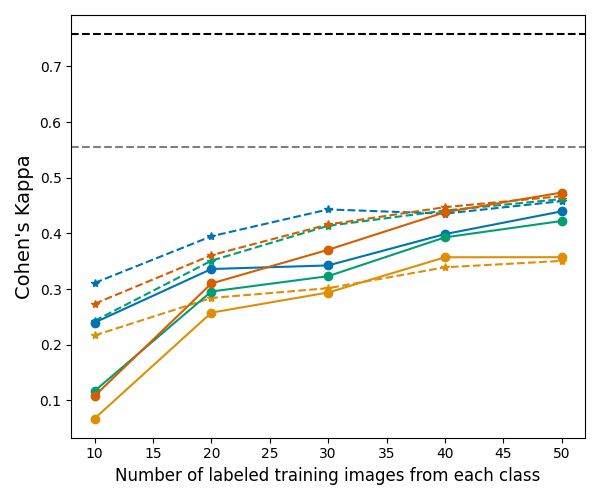}\\
        \small{(a) Cohen's Kappa on BloodMNIST}  & \small{(b) Cohen's Kappa on BreastMNIST} & \small{(c) Cohen's Kappa on DermaMNIST} \\
        \includegraphics[width=0.6\columnwidth]{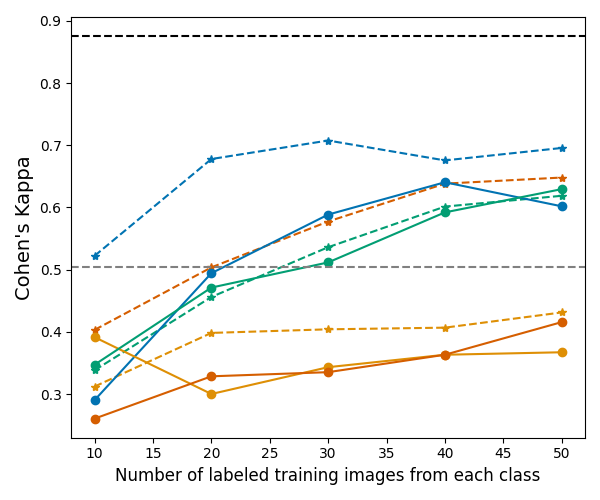}&
        \includegraphics[width=0.6\columnwidth]{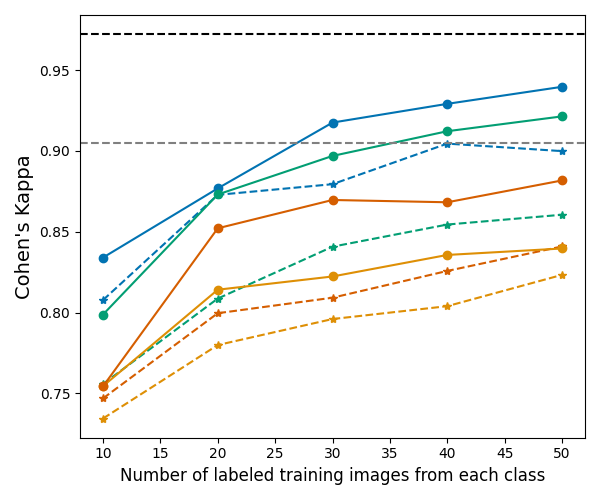}&
        \includegraphics[width=0.6\columnwidth]{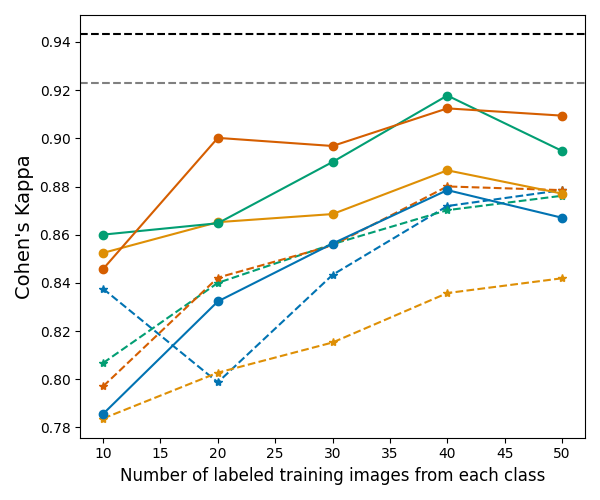}\\
        \small{(d) Cohen's Kappa on OCTMNIST}  & \small{(e) Cohen's Kappa on OrganAMNIST} & \small{(f) Cohen's Kappa on PathMNIST} \\
        \includegraphics[width=0.6\columnwidth]{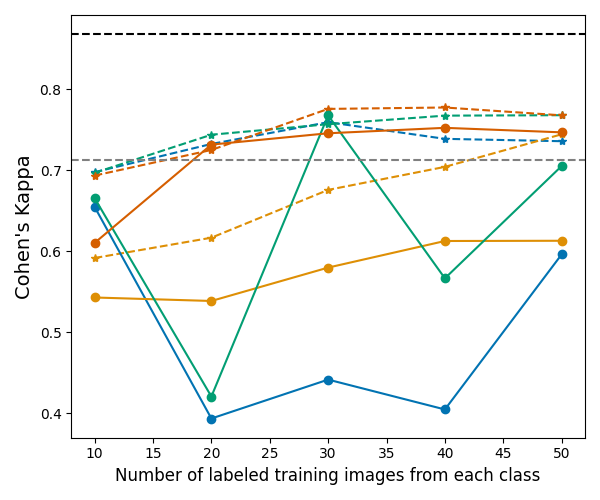}&
        \includegraphics[width=0.6\columnwidth]{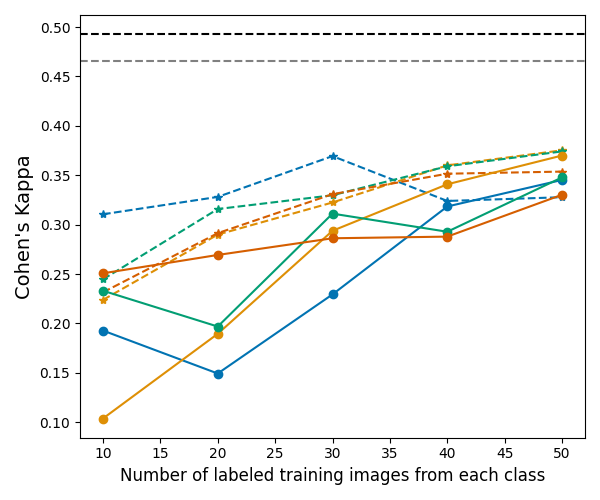}&
        \includegraphics[width=0.6\columnwidth]{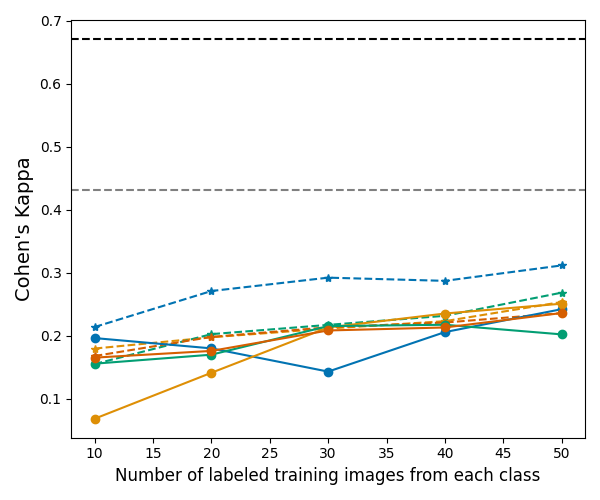}\\
        \small{(g) Cohen's Kappa on PneumoniaMNIST}  & \small{(h) Cohen's Kappa on RetinaMNIST} & \small{(i) Cohen's Kappa on TissueMNIST} \\
\end{tabular}
\caption{Comparing Cohen's Kappa for SSL using DenseNet-121 on 9 datasets. \rC{Learning rates were selected on validation accuracy; protocol as in Fig.~\ref{fig:semi_densenet_acc}.}}
\label{fig:semi_densenet_cohen}
\end{figure*}

\begin{figure*}[h]
    \centering 
    \begin{tabular}{ccc}
    \multicolumn{3}{c}{\includegraphics[width=1.4\columnwidth,height=0.9cm,keepaspectratio]{legend_up_rev.png}}\\
        \includegraphics[width=0.6\columnwidth]{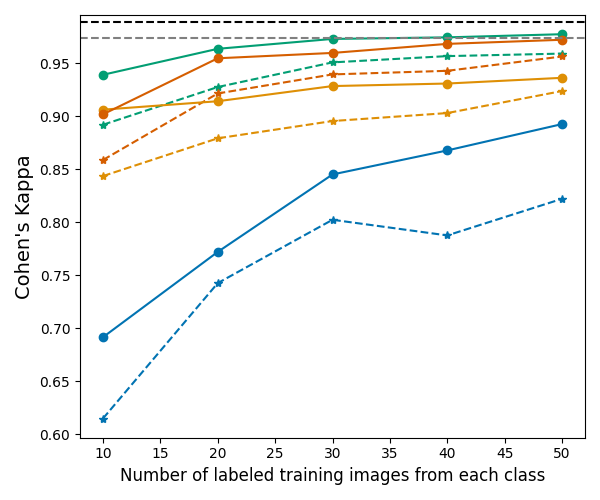}&
        \includegraphics[width=0.6\columnwidth]{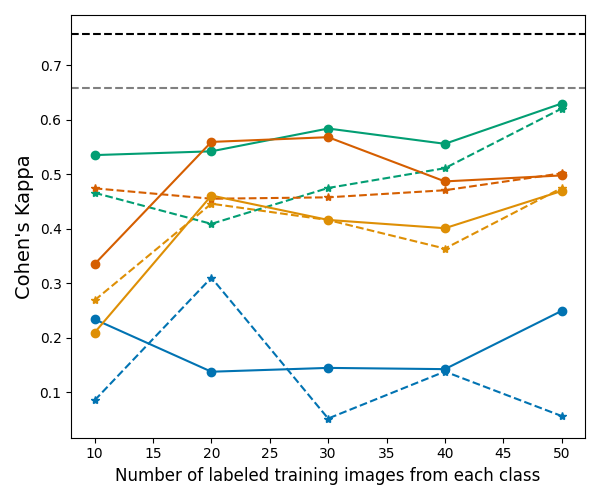}&\includegraphics[width=0.6\columnwidth]{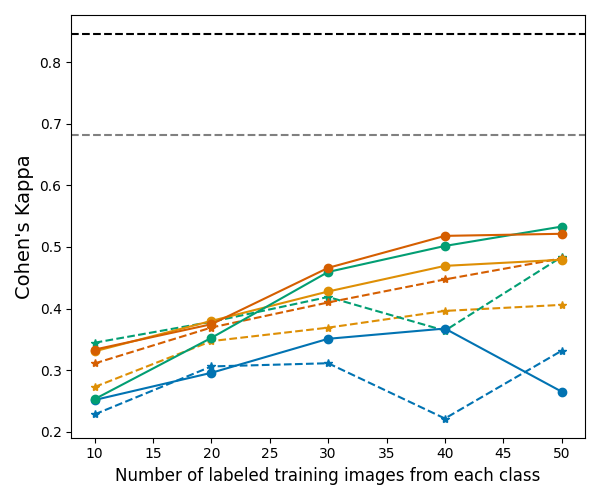}\\
        \small{(a) Cohen's Kappa on BloodMNIST}  & \small{(b) Cohen's Kappa on BreastMNIST} & \small{(c) Cohen's Kappa on DermaMNIST} \\
        \includegraphics[width=0.6\columnwidth]{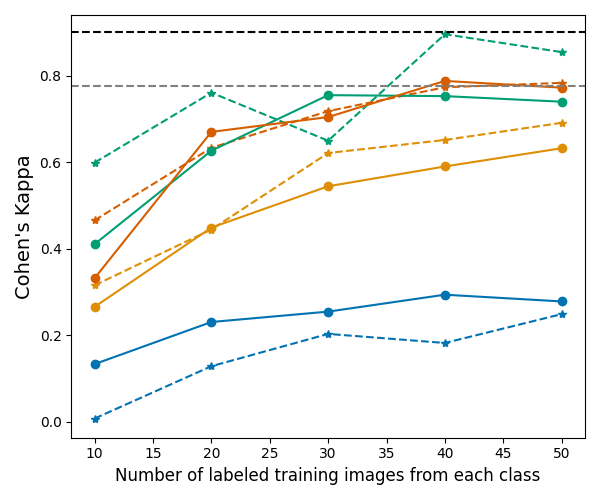}&
        \includegraphics[width=0.6\columnwidth]{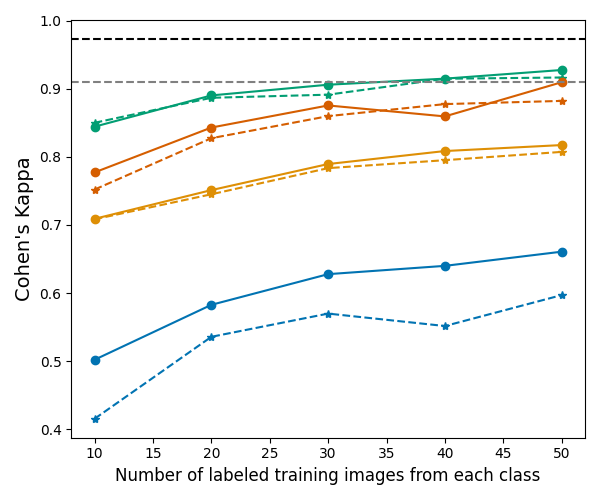}&
        \includegraphics[width=0.6\columnwidth]{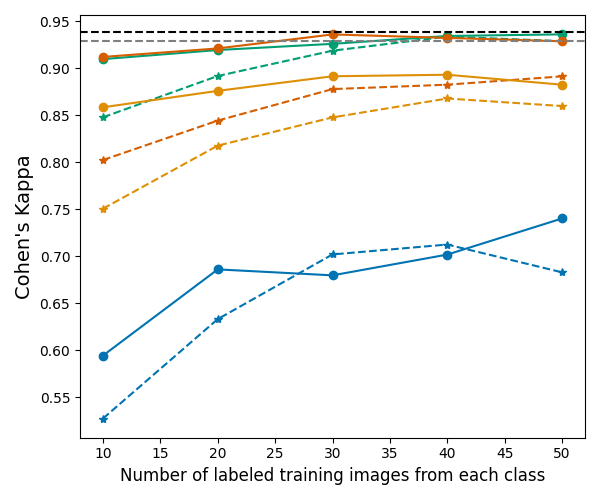}\\
        \small{(d) Cohen's Kappa on OCTMNIST}  & \small{(e) Cohen's Kappa on OrganAMNIST} & \small{(f) Cohen's Kappa on PathMNIST} \\
        \includegraphics[width=0.6\columnwidth]{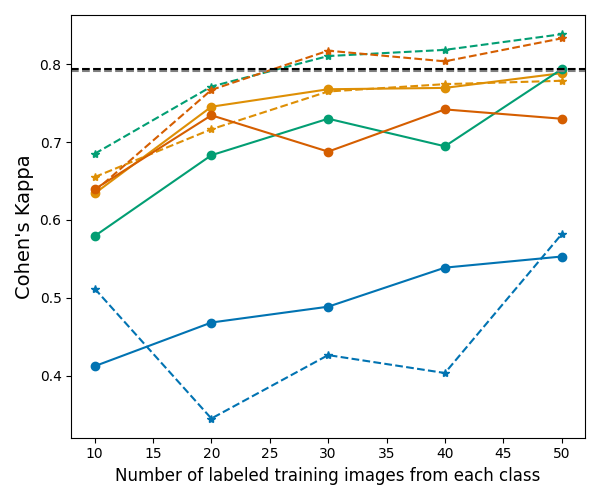}&
        \includegraphics[width=0.6\columnwidth]{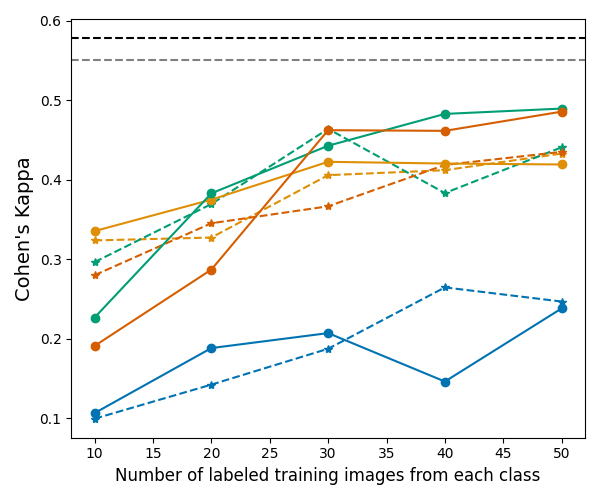}&
        \includegraphics[width=0.6\columnwidth]{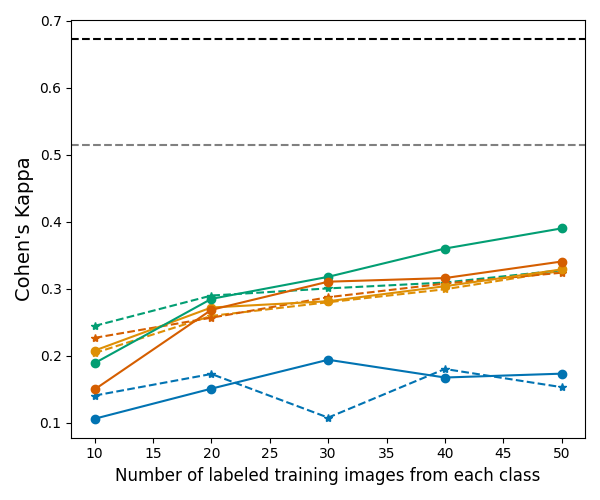}\\
        \small{(g) Cohen's Kappa on PneumoniaMNIST}  & \small{(h) Cohen's Kappa on RetinaMNIST} & \small{(i) Cohen's Kappa on TissueMNIST} \\
\end{tabular}
\caption{Comparing Cohen's Kappa for SSL using DINOv2 ViT-B/14 on 9 datasets. \rC{Learning rates were selected on validation accuracy; protocol as in Fig.~\ref{fig:semi_densenet_acc}.}}
\label{fig:semi_dinov2_cohen}
\end{figure*}

\rE{Fig.~\ref{fig:semi_densenet_acc} shows the accuracy of DenseNet-121 under the eight learning strategies and Fig.~\ref{fig:semi_dinov2_acc} that of DINOv2 ViT-B/14, and} Figs. \ref{fig:semi_densenet_auc}-\ref{fig:semi_dinov2_cohen} illustrate the AUC, F1 and Cohen's Kappa of DenseNet-121 and DINOv2 ViT-B/14 on 9 datasets using semi-supervised learning, respectively.

\newpage

\rA{Table~\ref{tab:pseudo} relates the changes from SFT to PL$_{\mathrm{SFT}}$ to the pseudo-labels. For this analysis, PL$_{\mathrm{SFT}}$ was trained in separate runs with one seed, at 10 and 50 labeled samples per class and at the selected learning rate. In every iteration of these runs, we recorded how many images of the unlabeled batch exceeded the confidence threshold of $0.9$ (coverage) and how many of the resulting pseudo-labels were correct (precision). Both quantities are counted from iteration 2,000 onwards, i.e., after the weight of the pseudo-label loss has been raised linearly from 0 to its final value of 1 (Section~3.2.2 of the main text).}

\rA{Coverage was high (median $96\%$; at least $90\%$ in 29 of the 36 settings), whereas precision ranged from $27\%$ to $98\%$ (median $85\%$). Neither was significantly associated with the change in accuracy across the 36 settings (Spearman $\rho=-0.14$, $p=0.41$, for precision; $\rho=-0.22$, $p=0.19$, for coverage). For example, for DINOv2 ViT-B/14 with 50 labels per class, accuracy rose by $8.2$ points on TissueMNIST with a precision of $54\%$ and fell by $8.6$ points on OCTMNIST with a precision of $93\%$.}

\rA{The per-class test predictions of the three-seed runs show what changed instead: pseudo-labeling shifted the predictions toward the frequent classes of the unlabeled data, whose class distribution is that of the training set. Over the 45 dataset--budget combinations, the recall of the largest training class rose in 35 (DenseNet-121) and 37 (DINOv2 ViT-B/14), by $7.7$ and $8.4$ points on average, whereas the mean recall of the other classes fell by $7.1$ and $6.3$ points. Balanced accuracy (the macro-averaged recall) rose in only 21 and 20 combinations (mean change $-3.0$ and $-2.5$ points), against 32 and 34 for accuracy. Macro-F1 rose in 22 and 24 combinations, Cohen's Kappa in 23 and 29, and the AUC in 14 and 8 (Figs.~\ref{fig:semi_densenet_auc}--\ref{fig:semi_dinov2_cohen}). In no combination did accuracy fall while balanced accuracy rose. Averaged over the five label budgets, balanced accuracy rose for both backbones only on BloodMNIST, OrganAMNIST and PathMNIST, the three datasets in which no class holds more than $20\%$ of the training images, and fell for both on DermaMNIST, PneumoniaMNIST, RetinaMNIST and TissueMNIST. Across the nine datasets, its mean change decreased with the ratio between the largest and the smallest class of the training set (Spearman $\rho=-0.77$, $p=0.016$, for DINOv2 ViT-B/14; $\rho=-0.58$, $p=0.10$, for DenseNet-121).}

\rA{The effect on accuracy depends on the test set. On DermaMNIST and RetinaMNIST, whose test sets share the class imbalance of the training sets, accuracy rose on average over the five label budgets while balanced accuracy fell, for both backbones. For example, for DenseNet-121 on DermaMNIST with 10 labels per class, PL$_{\mathrm{SFT}}$ assigned $95\%$ of the test images to the largest class, which holds $67\%$ of the test set; accuracy rose by $22.0$ points and balanced accuracy fell by $13.8$. The test sets of OCTMNIST (four classes of equal size, against $8$--$47\%$ per class in the training set) and PneumoniaMNIST ($62.5\%$ against $74.2\%$ of pneumonia) are more balanced than their training sets. On these two datasets accuracy fell as well, except for DenseNet-121 on OCTMNIST, for which it did not change on average.}

\rA{Consistently, the precision of the pseudo-labels was associated with the change in balanced accuracy ($\rho=0.48$, $p=0.003$, across the 36 settings; $0.53$ and $0.50$ for DINOv2 ViT-B/14 and DenseNet-121 separately), although not with the change in accuracy. Because the validation sets follow the class distribution of the training sets, selecting the checkpoint and the learning rate by validation accuracy does not detect this shift. For example, in the run of DINOv2 ViT-B/14 on OCTMNIST with 10 labels per class in which the pseudo-labels were recorded, the validation accuracy rose from $64.0\%$ at iteration 1,000 to $81.7\%$, whereas the test accuracy ($60.1\%$) was $12.3$ points below that of the SFT run with the same seed. The same shift occurred for PL$_{\mathrm{LoRA}}$ relative to LoRA (accuracy higher in 33 and 34 of the 45 combinations, balanced accuracy in 19 and 22).}

\begin{table*}[h!]
\centering
\caption{\rA{Pseudo-label analysis for PL$_{\mathrm{SFT}}$ at 10 and 50 labeled samples per class. Cov. (\%) is the fraction of the unlabeled images drawn during training whose maximum predicted probability exceeded the confidence threshold of 0.9, and Prec. (\%) is the precision of these pseudo-labels against the ground truth. Both are counted from iteration 2,000 onwards, when the weight of the pseudo-label loss has reached its final value, in one run with seed 0. $\Delta$Acc and $\Delta$BAcc are the changes in accuracy and in balanced accuracy (macro-averaged recall) from SFT to PL$_{\mathrm{SFT}}$ (points, mean over three seeds). The test set of OCTMNIST is class-balanced, so the two changes coincide.}}\label{tab:pseudo}
{\setlength{\tabcolsep}{3.5pt}\scalebox{0.74}{
\begin{tabular}{lcccccccccccccccc}
\toprule
 & \multicolumn{8}{c}{DINOv2 ViT-B/14} & \multicolumn{8}{c}{DenseNet-121} \\
\cmidrule(lr){2-9}\cmidrule(lr){10-17}
 & \multicolumn{4}{c}{10 labels/class} & \multicolumn{4}{c}{50 labels/class} & \multicolumn{4}{c}{10 labels/class} & \multicolumn{4}{c}{50 labels/class} \\
\cmidrule(lr){2-5}\cmidrule(lr){6-9}\cmidrule(lr){10-13}\cmidrule(lr){14-17}
Dataset & Cov. & Prec. & $\Delta$Acc & $\Delta$BAcc & Cov. & Prec. & $\Delta$Acc & $\Delta$BAcc & Cov. & Prec. & $\Delta$Acc & $\Delta$BAcc & Cov. & Prec. & $\Delta$Acc & $\Delta$BAcc \\
\midrule
BloodMNIST & 97.4 & 94.8 & $+4.1$ & $+3.4$ & 98.3 & 98.2 & $+1.6$ & $+1.5$ & 95.5 & 78.5 & $+2.6$ & $+2.0$ & 97.1 & 96.9 & $+3.2$ & $+3.5$ \\
BreastMNIST & 99.7 & 76.4 & $+1.7$ & $+4.2$ & 100.0 & 84.8 & $+0.9$ & $-0.4$ & 96.2 & 79.5 & $-0.6$ & $-4.9$ & 97.6 & 88.1 & $+3.8$ & $-3.6$ \\
DermaMNIST & 91.9 & 55.6 & $+6.3$ & $-15.3$ & 92.2 & 71.3 & $+6.0$ & $-5.8$ & 80.2 & 69.4 & $+22.0$ & $-13.8$ & 68.4 & 80.8 & $+6.7$ & $-14.0$ \\
OCTMNIST & 96.6 & 78.4 & $-14.1$ & $-14.1$ & 97.0 & 92.6 & $-8.6$ & $-8.6$ & 89.7 & 82.3 & $+0.7$ & $+0.7$ & 94.4 & 90.6 & $+0.8$ & $+0.8$ \\
OrganAMNIST & 94.2 & 87.9 & $-0.5$ & $-0.6$ & 96.6 & 96.0 & $+1.0$ & $+0.7$ & 96.7 & 84.5 & $+3.9$ & $+4.1$ & 96.4 & 95.4 & $+5.5$ & $+4.3$ \\
PathMNIST & 96.2 & 94.5 & $+5.4$ & $+5.1$ & 96.8 & 97.4 & $+0.6$ & $+0.5$ & 94.7 & 87.1 & $+4.6$ & $+3.4$ & 95.9 & 97.7 & $+1.6$ & $+1.6$ \\
PneumoniaMNIST & 99.2 & 85.5 & $-3.0$ & $-6.9$ & 99.0 & 92.8 & $-1.8$ & $-3.3$ & 88.1 & 88.1 & $-0.2$ & $-3.5$ & 95.9 & 92.0 & $-2.3$ & $-4.5$ \\
RetinaMNIST & 96.0 & 50.1 & $+1.8$ & $-12.3$ & 98.7 & 64.3 & $+4.2$ & $+3.1$ & 92.1 & 47.4 & $+1.1$ & $-2.3$ & 98.7 & 61.8 & $-0.1$ & $-6.2$ \\
TissueMNIST & 97.5 & 33.4 & $+2.2$ & $-10.1$ & 82.5 & 54.2 & $+8.2$ & $-0.8$ & 62.2 & 27.4 & $+1.7$ & $+0.2$ & 54.0 & 45.3 & $-3.9$ & $-6.1$ \\
\bottomrule
\end{tabular}}}
\end{table*}

\clearpage
\section{Performance of DINOv3 on Retinal Images from UKBB}
Table \ref{tab:UKBB_SM} presents the performance of DINOv3 \rE{(ViT-B/16, LVD-1689M)} \rC{at $224\times224$} under linear probing, supervised fine-tuning and LoRA independently, and simultaneously (multi-task learning)\rC{, with the protocol of Section~3.3.2 of the main text}. \rB{\rC{In all these settings,} DINOv3 \cite{simeoni2025dinov3} \rC{was less accurate than DINOv2 ViT-B/14, which used $518\times518$ input images (Table~3 of the main text): on the left-eye images, its sex accuracy was $2.2$ to $9.5$ points lower and its SBP MAE $0.6$ to $1.3$ mmHg higher. Because the two models were run at different input sizes, this comparison does not separate the effect of the pre-training from that of the input size.}}

\begin{table*}[t]
\centering
  \caption{Prediction results of multiple indices on retinal images from UKBB using DINOv3 as the backbone.}\label{tab:UKBB_SM}%
  {\scalebox{0.72}{
  \begin{tabular}{lccccccccccccccc}
  \hline
  \multirow{3}{*}{Backbones } & \multirow{3}{*}{Algorithms } &\multicolumn{7}{c}{Left Eyes} & \multicolumn{7}{c}{\rC{Right Eyes}} \\
  \cmidrule(r){3-9}
  \cmidrule(r){10-16}
& & \multicolumn{2}{c}{Genetic Sex}& Age & HbA1c & BMI & glucose & SBP & \multicolumn{2}{c}{Genetic Sex}& Age & HbA1c & BMI & glucose & SBP \\
\cmidrule(r){3-4}

\cmidrule(r){5-5}
\cmidrule(r){6-6}
\cmidrule(r){7-7}
\cmidrule(r){8-8}
\cmidrule(r){9-9}
\cmidrule(r){10-11}

\cmidrule(r){12-12}
\cmidrule(r){13-13}
\cmidrule(r){14-14}
\cmidrule(r){15-15}
\cmidrule(r){16-16}
& & \tabincell{l}{Acc \\(\%)($\uparrow$)} & \tabincell{l}{F1 \\($\uparrow$)} & \tabincell{l}{MAE \\($\downarrow$)}& \tabincell{l}{MAE \\($\downarrow$)}& \tabincell{l}{MAE \\($\downarrow$)}& \tabincell{l}{MAE \\($\downarrow$)}& \tabincell{l}{MAE \\($\downarrow$)}& \tabincell{l}{Acc \\(\%)($\uparrow$)} & \tabincell{l}{F1 \\($\uparrow$)} & \tabincell{l}{MAE \\($\downarrow$)}& \tabincell{l}{MAE \\($\downarrow$)}& \tabincell{l}{MAE \\($\downarrow$)}& \tabincell{l}{MAE \\($\downarrow$)}&\tabincell{l}{MAE \\($\downarrow$)}\\
\hline
   \multicolumn{16}{c}{Linear Probing for Independent Learning}\\
   \hline
    DINOv3  & - & 67.13 & \rC{0.67} & 5.06 & 3.61 & 3.43 & 0.49 & 15.62 & 67.69 & 0.67 & 5.01 & 3.61 & 3.42 & 0.49 & 15.66 \\
   \hline
   \multicolumn{16}{c}{Supervised Fine-tuning for Independent Learning}\\
   \hline
    DINOv3  & - & \rC{83.12} & \rC{0.83} & \rC{3.21} & \rC{3.54} & \rC{3.34} & \rC{0.48} & \rC{13.51} & \rC{81.94} & \rC{0.82} & \rC{3.31} & \rC{3.54} & \rC{3.34} & \rC{0.48} & \rC{13.57} \\
   \hline
   \multicolumn{16}{c}{Training with \rC{LoRA} for Independent Learning}\\
   \hline
    DINOv3  & - & 83.78 & 0.84 & 3.24 & 3.52 & \rC{3.32} & \rC{0.49} & \rC{13.93} & 82.40 & 0.82 & 3.35 & 3.52 & \rC{3.32} & \rC{0.49} & \rC{13.98} \\
   \hline
   \hline
   \multicolumn{16}{c}{Multi-task Supervised Fine-tuning}\\
   \hline
    DINOv3  & CAGrad & 75.42 & 0.75 & 3.52 & 3.52 & 3.34 & 0.49 & 13.33 & 74.64 & 0.75 & 3.47 & 3.54 & 3.35 & 0.49 & 13.45 \\
    DINOv3  & PCGrad & 75.25 & 0.75 & 3.42 & 3.52 & 3.34 & 0.49 & 13.48 & 73.39 & 0.73 & 3.46 & 3.53 & 3.34 & 0.49 & 13.51 \\
   \hline
   \multicolumn{16}{c}{Multi-task Learning with \rC{LoRA}}\\
   \hline
    DINOv3  & CAGrad & \rC{69.61} & \rC{0.69} & \rC{3.64} & \rC{3.54} & \rC{3.39} & \rC{0.48} & \rC{13.85} & \rC{68.44} & \rC{0.68} & \rC{3.66} & \rC{3.53} & \rC{3.40} & \rC{0.48} & \rC{14.00} \\
    DINOv3  & PCGrad & \rC{72.63} & \rC{0.72} & \rC{3.54} & \rC{3.53} & \rC{3.36} & \rC{0.48} & \rC{13.49} & \rC{71.89} & \rC{0.72} & \rC{3.55} & \rC{3.53} & \rC{3.36} & \rC{0.49} & \rC{13.55} \\
   \hline
  \end{tabular}
  }
  }
\end{table*}

\clearpage
\rC{\section{Medical FMs Evaluated under the Same Pipeline}\label{appendix:medfm_same}
To compare medical and non-medical FMs under identical conditions, the image encoders of BiomedCLIP \cite{zhang2023biomedclip} (ViT-B/16, PubMed image--text pre-training) and MedSAM \cite{MedSAM} (ViT-B/16, SAM encoder fine-tuned on medical segmentation data) were adapted with exactly the protocol of Section~3.1.3 of the main text (LP and SFT on all 20 datasets with the ViT learning-rate grid; three seeds). Table~\ref{tab:medfm_same} reports the results next to the best non-medical VFM.}

\begin{table*}[h!]
\centering
\caption{\rC{Medical FMs under our pipeline ($224\times224$ input, same protocol as Table~1 of the main text; \%, mean over three seeds). Acc / Kappa: overall means over the 20 datasets; right: mean accuracy under LP / SFT over the 12 MedMNIST and the 8 MedIMeta datasets.}}\label{tab:medfm_same}
{\scalebox{0.75}{
\begin{tabular}{lcccc}
\toprule
 & LP (20 datasets) & SFT (20 datasets) & MedMNIST (12) & MedIMeta (8) \\
\cmidrule(lr){2-2}\cmidrule(lr){3-3}\cmidrule(lr){4-4}\cmidrule(lr){5-5}
Model & Acc / Kappa & Acc / Kappa & Acc, LP / SFT & Acc, LP / SFT \\
\midrule
BiomedCLIP ViT-B/16 & 78.1 / 58.0 & 80.2 / 61.1 & 83.6 / 87.4 & 69.7 / 69.3 \\
MedSAM ViT-B/16 & 61.9 / 25.4 & 79.2 / 59.6 & 64.3 / 86.5 & 58.5 / 68.3 \\
OpenAI ViT-B/16 (same architecture as BiomedCLIP) & 76.5 / 54.9 & 81.6 / 63.3 & 81.1 / 88.6 & 69.7 / 71.1 \\
SAM ViT-B/16 (initialization of MedSAM) & 59.9 / 21.4 & 78.5 / 58.3 & 62.1 / 86.6 & 56.4 / 66.3 \\
DINOv2 ViT-B/14 (best non-medical VFM) & 80.6 / 62.1 & 82.6 / 65.6 & 84.9 / 89.4 & 74.2 / 72.5 \\
\bottomrule
\end{tabular}}}
\end{table*}

\clearpage
\rC{\section{Iteration Budget of the Supervised Benchmark}\label{appendix:budget}
All models were trained for $5,000$ iterations on the 15 smaller datasets and for $15,000$ iterations on the five largest. Table~\ref{tab:budget} gives the number of epochs that $5,000$ iterations represent on each dataset.}

\begin{table*}[h!]
\centering
\caption{\rC{Iteration budget of the supervised benchmark. Epochs: number of passes over the training set in $5,000$ iterations at batch size 64.}}\label{tab:budget}
{\scalebox{0.8}{
\begin{tabular}{lrrr}
\toprule
Dataset & \#Train & Epochs at $5,000$ & Budget \\
\midrule
TissueMNIST & 165,466 & 1.9 & 15,000 \\
OCTMNIST & 97,477 & 3.3 & 15,000 \\
PathMNIST & 89,996 & 3.6 & 15,000 \\
ChestMNIST & 78,468 & 4.1 & 15,000 \\
OrganAMNIST & 34,561 & 9.3 & 15,000 \\
OrganSMNIST & 13,932 & 23.0 & 5,000 \\
OrganCMNIST & 12,975 & 24.7 & 5,000 \\
aml & 12,855 & 24.9 & 5,000 \\
BloodMNIST & 11,959 & 26.8 & 5,000 \\
DermaMNIST & 7,007 & 45.7 & 5,000 \\
PneumoniaMNIST & 4,708 & 68.0 & 5,000 \\
fundus & 1,920 & 166.7 & 5,000 \\
mammo\_calc & 1,332 & 240.2 & 5,000 \\
mammo\_mass & 1,126 & 284.2 & 5,000 \\
RetinaMNIST & 1,080 & 296.3 & 5,000 \\
glaucoma & 857 & 373.4 & 5,000 \\
BreastMNIST & 546 & 586.1 & 5,000 \\
skinl\_derm & 413 & 774.8 & 5,000 \\
skinl\_photo & 413 & 774.8 & 5,000 \\
dr\_uwf & 150 & 2133.3 & 5,000 \\
\bottomrule
\end{tabular}}}
\end{table*}

\newpage
% \section{Acknowledgement}  
%  The authors would like to acknowledge the funding from Novo Nordisk to support this work.

% \section{Conflict of Interest}  
% JMMH, THD and MF are full time employees and share holder in Novo Nordisk.  

\end{document}